\documentclass{colt2026}
\usepackage{times}
\usepackage{amsmath,amssymb}
\usepackage{booktabs}
\usepackage{xcolor}

\jmlrvolume{}\jmlryear{}\jmlrworkshop{}\editor{}
\jmlrproceedings{}{}
\title[Narrowing the Sequential Calibration Gap]{Narrowing the Sequential Calibration Gap from Both Sides}
\coltauthor{\Name{Ethan Chen} \Email{echen347@gatech.edu}\\
 \addr Georgia Institute of Technology}
\hypersetup{pdftitle={Narrowing the Sequential Calibration Gap from Both Sides}, pdfauthor={Ethan Chen}}

\newif\ifdraftnotes
\draftnotestrue   %

\newcommand{\E}{\mathbb{E}}
\newcommand{\Prob}{\mathbb{P}}

\newcommand{\R}{\mathbb{R}}
\newcommand{\ind}{\mathbf{1}}
\newcommand{\CE}{\mathrm{CE}}
\newcommand{\eps}{\varepsilon}
\newcommand{\cP}{\mathcal{P}}
\newcommand{\cR}{\mathcal{R}}
\newcommand{\cE}{\mathcal{E}}
\newcommand{\Sim}{\textup{\textsc{Sim}}}
\newcommand{\midpt}{\mathrm{mid}}
\newcommand{\val}{\mathrm{val}}
\newcommand{\Elow}{E_{\mathrm{low}}}
\newcommand{\Eup}{E_{\mathrm{up}}}
\newcommand{\Pp}{P^{+}}
\newcommand{\Pm}{P^{-}}
\newcommand{\floor}[1]{\lfloor #1\rfloor}
\newcommand{\ceil}[1]{\lceil #1\rceil}
\newcommand{\dstar}{d_\ast}
\newcommand{\Ob}{\mathrm{Ob}}          %
\newcommand{\CDF}{C_{\mathrm{DF}}}     %

\newcommand{\Ty}{\mathrm{Ty}}         %
\newcommand{\cD}{\mathcal{D}}          %
\newcommand{\ancfiles}{supplementary material}%
\newcommand{\fadapt}{0.5548}%
\newcommand{\fadapta}{0.5826}%
\newcommand{\fadaptb}{0.43282648}%
\newcommand{\fadaptend}{0.7429222}%
\newcommand{\fadaptstretches}{123}%
\newcommand{\fobVbar}{1.00002}%
\newcommand{\fobmin}{1.000022392}%
\newcommand{\fobTbar}{2.5}%
\newcommand{\fobTmax}{2.450018}%
\newcommand{\fobomega}{10^{-6}}%
\newcommand{\fadaptgainD}{0.0109}%
\newcommand{\fadaptdiag}{0.6230}%
\newcommand{\fmaj}{0.5511}%
\newcommand{\fmajlam}{0.1022}%
\newcommand{\fmajsum}{0.6533}%
\newcommand{\fmajxiM}{0.27}%
\newcommand{\fmajxiW}{0.365}%
\newcommand{\fmajthW}{0.73}%
\newcommand{\fmajpM}{0.4251184}
\newcommand{\fmajpW}{0.7584789}%
\newcommand{\fmajval}{1.00025955}
\newcommand{\fmajlo}{1.000259552448}
\newcommand{\fmajhi}{1.000259552449}
\newcommand{\fmajhand}{$\ln\fmajxiM=-1.30933332$, $\ln\fmajxiW=-1.00785793$ and $\ln\fmajthW=-0.31471074$, so $L_M=e^{-0.85538746}$, $L_W=e^{-0.10300308-0.17343709}$, $L_M/2=0.212559$ and $\sqrt{L_M^2/4+L_W^2}=\sqrt{0.620472}=0.787700$}

\draftnotesfalse
\renewcommand{\ancfiles}{ancillary files}

\begin{document}
\maketitle
\thispagestyle{empty}

\begin{abstract}
In sequential calibration a forecaster announces a probability for each bit of an adversarial binary sequence, and its $\ell_1$ calibration error after $T$ rounds should be small. The optimal expected error has been known to lie between $\Omega(T^{0.54389})$ and $O(T^{0.66295})$, with both bounds proved through the sign preservation game with reuse, whose value on $n$ cells with $m$ requests we write $S(n,m)$. We narrow this gap from both sides, to $\Omega(T^{\fadapt})$ and $O(T^{0.65574})$, and we find a barrier to closing it.
For the upper bound, a new reduction lets the forecaster track \emph{observed} rather than expected residuals; the noise then costs one logarithmic allowance per counter, where earlier reductions paid a global square-root term. Any game bound $S(n,m)\le C(nm)^{d/2}$ for $m\le n$, with $d<1$, then yields error $O(T^{2/(4-d)}\log^2T)$, where the best previous reduction gave $T^{(3-d)/(5-2d)}$ from the diagonal case of the same bound. With the game bound of Dai and Fishelson this gives $O(T^{0.65914})$, and a labeler that extends theirs improves their exponent from $d\approx0.9657$ to $d=0.95$.
For the lower bound, our pointers insure the signs of a block before they commit to them, and an oblivious pointer plays each block in a mode hidden from the labeler. A frontier principle and a variant of the potential argument of Dagan et al.\ turn these pointers into $\Omega(T^{\fadapt})$ against oblivious adversaries, and hence against adaptive ones.
As a second main result, we show that whatever the value of the game, the exponents that our upper-bound reduction and the lower-bound reduction of Dagan et al.\ extract from it differ by at least $5.8\cdot10^{-4}$, so computing the game exactly cannot settle the calibration exponent through these reductions. We also find the exact request count of the zigzag pointer, and show $S(n,n)\ge c\,n^{0.5699}$.

\end{abstract}


\section{Introduction}\label{sec:intro}

A forecaster observes a binary sequence $y_1,y_2,\dots$ one bit at a time, and before each bit it announces a probability $p_t\in[0,1]$. It is \emph{calibrated} if, among the rounds on which it announced $p$, the fraction of ones is close to $p$. The standard measure is the $\ell_1$ calibration error
\[
\CE_T=\sum_{p}\Big|\sum_{t\le T:\,p_t=p}(y_t-p)\Big|,
\]
and $V_T$ denotes the smallest expected error that a forecaster can guarantee against every adaptive adversary (Section~\ref{sec:model}).

\citet{dawid1982} studied calibration as a requirement for sequential forecasts. \citet{foster1998} showed that a randomized forecaster keeps $\E\,\CE_T=O(T^{2/3})$ against every adaptive adversary, while a fair coin forces $\Omega(\sqrt T)$; \citet{hart2025} obtains the $O(T^{2/3})$ bound through the minimax theorem, the route that we also take. \citet{qiao2021} proved the first lower bound beyond $\sqrt T$, $\Omega(T^{0.528})$ against adaptive adversaries, through a finite \emph{sign preservation game}. \citet{dagan2025} introduced a variant of the game with reuse, related it to calibration in both directions, and obtained the first upper bound $O(T^{2/3-\eps})$, with $\eps>0$ unspecified, together with the lower bound $\Omega(T^{0.54389})$ against oblivious adversaries. \citet{dai2026} gave an explicit bound on the game and a sharper reduction, which together give $O(T^{0.662942288})$. So $V_T$ lies between $T^{0.54389}$ and $T^{0.6629423}$ up to constant factors, and every bound beyond $T^{1/2}$ and $T^{2/3}$ goes through a sign preservation game.

\begin{table}[t]
\centering\footnotesize\renewcommand{\arraystretch}{1.15}
\begin{tabular}{@{}lll@{}}
\toprule
& upper bound & lower bound\\
\midrule
\citet{foster1998}, \citet{hart2025}; a fair coin & $T^{2/3}$ & $T^{1/2}$\\
\citet{qiao2021} & & $T^{0.528}$ (adaptive adversary)\\
\citet{dagan2025} & $T^{2/3-\eps}$, $\eps>0$ unspecified & $T^{0.54389}$\\
\citet{dai2026} & $T^{0.6629423}$ & \\
Our reduction, game bound of \citet{dai2026} & $T^{0.6591338}$ (Sec.~\ref{sec:upper}) & \\
\textbf{This paper} & $\mathbf{T^{0.655738}}$ (Cor.~\ref{cor:headline}) & $\mathbf{T^{\fadapt}}$ (Thm.~\ref{thm:oblivious})\\
\bottomrule
\end{tabular}
\caption{Bounds on the expected $\ell_1$ calibration error. Upper bounds hold against adaptive adversaries. Lower bounds hold against oblivious adversaries, and hence against adaptive ones, except the one marked as needing an adaptive adversary. Every bound after the first row goes through a sign preservation game; our upper bound uses our game bound (Theorem~\ref{thm:labeler}).}
\label{tab:history}
\end{table}

\paragraph{Main results.} We narrow this interval from both sides, and we show that the two reductions behind it cannot meet. Write $S(n,m)$ for the value of the game on $n$ cells with $m$ requests.
\begin{enumerate}
\item \emph{New bounds} (Table~\ref{tab:history}). A forecaster can keep $\E\,\CE_T=O(T^{0.655738})$ against every adaptive adversary (Corollary~\ref{cor:headline}), and some oblivious adversary forces $\E\,\CE_T=\Omega(T^{\fadapt})$ on every forecaster (Theorem~\ref{thm:oblivious}). The upper exponent drops by $0.0072$, which nearly triples its distance below $2/3$, from $0.0037$ to $0.0109$. The lower exponent rises by $\fadaptgainD$ over the exponent $0.54389$ that \citet{dagan2025} prove for oblivious adversaries, which was also the best published bound against adaptive ones.
The upper bound (Section~\ref{sec:upper}) combines a new reduction with a new game bound. The reduction (Theorem~\ref{thm:A}): if $0<d<1$ and $S(n,m)\le C(nm)^{d/2}$ whenever $m\le n$, then $V_T=O(T^{2/(4-d)}\log^2T)$. From the diagonal case $S(n,n)\le Cn^d$ of this hypothesis, up to logarithmic factors, the reductions of \citet{dagan2025} and \citet{dai2026} give $T^{(3+d)/(5+d)}$ and $T^{(3-d)/(5-2d)}$, and our forecaster gives $T^{(1+d)/(2+d)}$ (Corollary~\ref{cor:transfer}(c)), which is smaller for every $d<1$. The game bound of \citet[Thm.~4.1 and Prop.~6.1]{dai2026} has our form with $d=0.9657144359$, so already $V_T=O(T^{0.6591338})$. Our game bound (Theorem~\ref{thm:labeler}) has $d=0.95$. Its labeler extends the recursive labeler of \citet[Section~4]{dai2026}: the trigger, the phase length and the bias shifts depend on the state, and the second phase restarts both halves. The proof follows their architecture but does not rely on their proof: it reduces by hand to finitely many inequalities, which we certify in interval arithmetic. Like theirs, our gain is asymptotic.
The lower bound (Section~\ref{sec:lower}) comes from pointers that go beyond majority composition, whose analysis by sign counts gives the exponent $0.54389$ up to rounding, and from a version of the potential lemma of \citet{dagan2025} for runs of different lengths.
\item \emph{A barrier} (Section~\ref{sec:limits}). Whatever the value of the game, the exponents that the lower-bound reduction of \citet{dagan2025} and our upper-bound reduction extract from it differ by at least $5.8\cdot10^{-4}$ (Theorem~\ref{thm:never-meet}). So computing $S$ exactly would not settle the calibration exponent through these reductions: one of them must be sharpened.
\end{enumerate}
\paragraph{Further results.} We find the exact number of requests, $k(k+1)/2+1$, that the pointer needs to reach the largest possible value $k+1$ on $2k+1$ cells (Theorem~\ref{thm:zigzag}), and we show $S(n,n)\ge c\,n^{0.5699}$ (Theorem~\ref{thm:diag}), beyond the exponent $\log_5\frac52=0.56932\ldots$ that majority compositions counted by signs cannot exceed; so no game bound takes our reduction below $T^{0.5830}$.

\paragraph{Techniques.}
\emph{Observed residuals.} The forecasters of \citet{dagan2025} and \citet{dai2026} count \emph{expected} residuals $q_t-p_t$, where $q_t$ is the probability of a one that the adversary has committed to, and pay separately, through a term of order $\sqrt{TN}$ with $N$ the number of cells, for the martingale between these and the realized residuals. Our forecaster counts the \emph{observed} residuals $y_t-p_t$, and when it places a sign away from $0$ and $1$ it reports outside the cell of width $w$ that contains $q_t$, at distance at least $w/3$ from that cell. Every such update has a drift of at least $w/3$ in the direction the forecaster wants, so by Hoeffding's lemma and Ville's inequality, with probability at least $1-3/T^2$, every counter stays above $-O(\log T/w)$, and the noise costs only this allowance per counter. Because the allowance grows as the width shrinks, thresholds cannot shrink at finer scales, so the finer games are lopsided, with many more cells than requests, and the hypothesis must cover them.
\emph{Insurance.} Recursive majority composition, whose analysis by sign counts gives the exponent $0.5438957\ldots$, plays a block, keeps its majority signs, and from then on plays only on their safe side. Our pointer postpones that commitment. After a block $M$ with many pluses it plays up to three insurance blocks right of $M$, all of which keep the pluses of $M$. If the insurance comes out badly, the pointer gives up the pluses of $M$ and keeps the minuses of the first and the last insurance block played by playing its final block on the whole left side of $M$, which is still empty. A \emph{frontier principle} (Theorem~\ref{thm:frontier}) turns such composition rules into lower bounds on $S$, and one certified inequality moves the exponent past $0.5477$ when blocks are credited with sign counts. For the oblivious adversary we prune requests at a dyadic cutoff of preservation probability.
\emph{Hidden modes.} A sign count credits a block with one number, although its pluses and its minuses can be worth different amounts to what follows. Our oblivious pointer draws a line of its tree in advance and plays each block on it in a \emph{mode}, the outcome that an adaptive pointer would have had to observe to follow that line; the labeler sees the cells, not the modes. A block is then credited with a function of two weights $x,y$, close to $2L\sqrt{xy}$ with $L$ a constant of the block unless $x/y$ is extreme, and for majority composition the constants combine as $\frac{L_M}2+\sqrt{L_M^2/4+L_W^2}$ instead of $\frac{L_M}2+L_W$. Majority trees reach the exponent $\fmaj$ by hand, and insurance trees, checked by $\fadaptstretches$ inequalities, reach $\fadapt$.

\paragraph{Related work.} The architecture of our forecaster is that of \citet[Section~5]{dai2026}, which sharpens the reduction of \citet{dagan2025}, and our labeler extends theirs \citep[Section~4]{dai2026}; our lower bound adapts the potential argument of \citet{dagan2025}; and the sign preservation game goes back to \citet{qiao2021}. \citet{zhang2026} gives a forecaster with error $T^{2/3-\eps}$, for some $\eps>0$, that runs in polynomial time; ours, like those of \citet{dagan2025} and \citet{dai2026}, comes from a minimax argument and is not computationally efficient. The distance from calibration of \citet{blasiok2023}, a weaker measure, can be kept at $O(\sqrt T)$ \citep{qiao2024,arunachaleswaran2025}, which is optimal \citep{ji2026}, and smooth calibration, also weaker, is achievable by deterministic forecasters \citep{foster2018}.

\section{Model and known reductions}\label{sec:model}

\paragraph{Calibration.} Fix a horizon $T\ge1$. The forecaster chooses a finite set $G\subset[0,1]$ of forecast values, which may depend on $T$. In round $t=1,\dots,T$ both players know the public history $((p_s,y_s))_{s<t}$; the forecaster draws $p_t\in G$ using private coins, and simultaneously the adversary chooses $y_t\in\{0,1\}$, possibly at random. An \emph{adaptive} adversary knows the forecaster's policy and the public history but not the current draw; an \emph{oblivious} adversary draws the whole sequence $y_1,\dots,y_T$ in advance from a distribution of its choice. With the residuals $r_t(p)=\sum_{s\le t}\ind\{p_s=p\}(y_s-p)$,
\[
\CE_T=\sum_{p\in G}|r_T(p)|,\qquad V_T=\inf_{G,\ \text{forecaster}}\ \sup_{\text{adaptive adversary}}\ \E\,\CE_T .
\]
Residuals are kept separately for distinct forecast values, however close they are. Our lower bound (Theorem~\ref{thm:oblivious}) holds for arbitrary forecast values in $[0,1]$.

\paragraph{The sign preservation game with reuse \citep[Section 2.2]{dagan2025}.} A row of $n$ cells is initially empty, and the pointer has a budget of $m$ requests. In each step the pointer either stops or selects an empty cell $j$; the labeler may then erase any subset of the minus signs strictly left of $j$ and of the plus signs strictly right of $j$, and it writes $+$ or $-$ in cell $j$. Erased cells may be requested again. The game ends when the pointer stops, after $m$ requests, or when the board is full, and the payoff to the pointer is the number of signs on the board. We write $S(n,m)$ for the value (the quantity $\mathrm{opt}(n,m)$ of \citet{dagan2025} and \citet{dai2026}), with $S(n,0)=0$. We use three facts, proved in Appendix~\ref{app:game-facts}.
\begin{itemize}
\item[(F1)] $S$ is nondecreasing in $n$ and in $m$: the pointer may ignore extra cells and may stop early.
\item[(F2)] $1\le S(n,m)\le\min\{m,\ceil{n/2}\}$ for $n,m\ge1$. (The labeler that writes $-$ in odd cells and $+$ in even cells keeps at most one sign in each pair of cells $\{2i-1,2i\}$.)
\item[(F3)] The value does not change if the labeler must erase every sign it is allowed to erase. Under such \emph{full erasure} every plus lies left of every minus, and a later request erases a sign exactly when it lies outside the sign's \emph{safe side}, which is the right of a plus and the left of a minus.
\end{itemize}

\paragraph{Known bounds and reductions.} The best published bound on the game is due to \citet{dai2026}; we improve it in Theorem~\ref{thm:labeler}.

\begin{theorem}[{\citealp[Thm.~4.1 and Prop.~6.1]{dai2026}}]\label{thm:DF}
Let $\alpha=0.0082540892$ and $\beta=0.9574603467$. There is a constant $\CDF$ such that $S(n,m)\le\CDF\,n^{\alpha}m^{\beta}$ for all integers $n\ge1$ and $m\ge0$. We write $\dstar=\alpha+\beta=0.9657144359$.
\end{theorem}

A diagonal bound $S(n,n)\le Cn^{d}$ with $d<1$ gives $V_T=\widetilde O(T^{(3+d)/(5+d)})$ by the reduction of \citet{dagan2025} and $V_T=O(T^{(3-d)/(5-2d)})$ by the sharper reduction of \citet[Lemma 5.2]{dai2026}; with $d=\dstar$ the latter is $T^{0.6629423}$. In the other direction:

\begin{theorem}[{\citealp[Theorem 4.2]{dagan2025}}]\label{thm:dagan-lower}
If $a,b>0$, $c>0$ and $S(n,\floor{n^{a}})\ge c\,n^{b}$ for all $n\ge1$, then some adaptive adversary forces every forecaster to $\E\,\CE_T=\widetilde\Omega\big(T^{(1+b)/(2+a)}\big)$.
\end{theorem}

For oblivious adversaries, \citet[Theorem 1.4]{dagan2025} prove $\Omega(T^{0.54389})$ through a related class of randomized pointer strategies, whose requests all have preservation probability at least one common $\eps$ and whose runs all have the same length. Our lower bound (Theorem~\ref{thm:oblivious}) needs neither restriction and does not use Theorem~\ref{thm:dagan-lower}; only Section~\ref{sec:limits} uses it.

\paragraph{Hypotheses on the game.} For $0<d<1$ we consider
\[
\text{(H2)}\qquad S(n,m)\le C\,(nm)^{d/2}\quad\text{for all integers }1\le m\le n,
\]
and the \emph{product bound} $S(n,m)\le C\,n^{\alpha}m^{\beta}$ for all $n\ge1$, $m\ge0$. A product bound with $\alpha\le\beta$ implies (H2) with $d=\alpha+\beta$, because $n^{\alpha}m^{\beta}=(nm)^{d/2}(m/n)^{(\beta-\alpha)/2}\le(nm)^{d/2}$ for $m\le n$. In particular Theorem~\ref{thm:DF} gives (H2) with $d=\dstar$, and Theorem~\ref{thm:labeler} gives it with $d=0.95$.

\section{Upper bound: forecasting with observed residuals}\label{sec:upper}

Throughout this section $L=\ln T$. The main result bounds $V_T$ by values of the game.

\begin{theorem}\label{thm:A}
Let $T\ge16$, let $N\ge4$ be a power of $2$, let $H\ge1$ and $K\ge0$ be integers, let $\Theta>0$, and put
\[
\theta_j=2^{j-H}\Theta\ \ (1\le j\le H),\qquad w_k=2^{-k}/N\ \ (0\le k\le K).
\]
If $\theta_1\ge3NL$ and $\Theta w_K\ge3L$, then
\begin{align*}
V_T\ \le\ & N\theta_1
+4\sum_{j=2}^{H}\theta_j\,S\Big(\frac N4,\Big\lfloor\frac{8T}{\theta_jN}\Big\rfloor\Big)
+4\Theta\sum_{k=1}^{K}S\Big(\frac{2^{k}N}4,\Big\lfloor\frac{2^{3-k}T}{\Theta N}\Big\rfloor\Big)\\
&+3HN^2L+\frac{44KTL}{\Theta}+\frac{Tw_K}2+T\sqrt{w_K/\Theta}+1 .
\end{align*}
\end{theorem}

The first three terms are thresholds times the signs left on the boards, the next two are noise allowances of order $L/w$ for every counter ever used, and the last ones come from forecasts at the finest scale. Choosing the parameters (Appendix~\ref{app:corollaries}) gives:

\begin{corollary}\label{cor:transfer}
Let $0<d<1$ and $C\ge1$. There is $c=c(C,d)$ such that for all $T\ge3$:
\begin{enumerate}
\item[(a)] under (H2), $V_T\le c\,T^{2/(4-d)}(\ln T)^2$;
\item[(b)] under a product bound $S(n,m)\le Cn^{\alpha}m^{\beta}$ with $0<\alpha<\beta$ and $\alpha+\beta=d$, $V_T\le c\,T^{2/(4-d)}(\ln T)^{(4-2d)/(4-d)}$, where $c$ may also depend on $\alpha,\beta$;
\item[(c)] under the diagonal bound $S(n,n)\le Cn^{d}$ alone, $V_T\le c\,T^{(1+d)/(2+d)}(\ln T)^2$.
\end{enumerate}
\end{corollary}

The exponent in (c) is below the exponent $(3-d)/(5-2d)$ of \citet{dai2026} for every $d<1$, since $(3-d)(2+d)-(1+d)(5-2d)=(1-d)^2$. With Theorem~\ref{thm:DF}, part (a) applies with $d=\dstar$ (Section~\ref{sec:model}), and $2/(4-\dstar)=0.65913374\ldots<0.6591338$, so rounding the exponent up absorbs the logarithm and $V_T=O(T^{0.6591338})$. A better game bound moves the exponent further, and we prove one (Section~\ref{sec:labeler}).

\begin{theorem}\label{thm:labeler}
There is a constant $K$ such that $S(n,m)\le K\,n^{0.015}\,m^{0.935}$ for all integers $n\ge1$ and $m\ge0$. The two exponents sum to $0.95$.
\end{theorem}

The exponent of $n$ is the smaller one, so Theorem~\ref{thm:labeler} gives (H2) with $d=0.95$ (Section~\ref{sec:model}), and $2/(4-0.95)=0.65573770\ldots<0.655738$:

\begin{corollary}\label{cor:headline}
$V_T=O(T^{0.655738})$, against adaptive adversaries.
\end{corollary}

Through the reduction of \citet{dai2026}, Theorem~\ref{thm:labeler} would give $T^{0.661291}$. Rounding an exponent up by $\eps$ hides the factor $\sup_T(\ln T)^2T^{-\eps}=(2/(e\eps))^2$, about $2\cdot10^{14}$ for $T^{0.6591338}$ and $6\cdot10^{12}$ for Corollary~\ref{cor:headline}. Theorem~\ref{thm:labeler} holds with $K=2\cdot10^{26}$, and the constant of Corollary~\ref{cor:transfer} is not tracked, so these gains are asymptotic, like that of \citet{dai2026} over $T^{2/3}$.

\subsection{The forecaster}

By the minimax theorem, as in the proof of \citet{hart2025}, it suffices to play the \emph{announced-mean game}, in which the adversary first names the probability $q_t$ of a one and the forecaster then reports $p_t$ (Lemma~\ref{lem:announced}). The architecture of our forecaster (levels, a chain of thresholds, removal before placement, and a rewound transcript of the sign game) is that of \citet[Section 5]{dai2026}. Unlike in their forecaster, every counter records \emph{observed} residuals, unclipped placement reports sit outside their cells, and each stage plays four games instead of two; the thresholds and widths also differ. Appendix~\ref{app:forecaster} gives the full definition.

Level $k\le K$ partitions $[0,1]$ into cells of width $w_k$. A cell $I=[iw,(i+1)w)$ has a plus report $\Pp(I)=(i-\frac13)w$, a minus report $\Pm(I)=(i+\frac32)w$ (both clipped to $[0,1]$) and a midpoint $(i+\frac12)w$. There are $H$ stages at level $0$ with the thresholds $\theta_1<\dots<\theta_H=\Theta$, and one stage at each level $k\ge1$ with threshold $\Theta$. A \emph{slot} is a stage with one cell of its level; it may hold a sign $\sigma\in\{+,-\}$, and it has two counters $z(\cdot,\pm)$ of observed residuals. Within a stage, the slots whose cell indices agree modulo $4$ form a \emph{game}. On each date, given $q$:
\begin{itemize}
\item[(R)] if some active counter of sign $\sigma$ exceeds $1$ and $q$ lies on the side of its report where reporting it lowers the counter by at least $w/3$ in expectation, report there;
\item[(P)] otherwise, at the least stage whose slot containing $q$ is not \emph{saturated} (holding a sign whose counter has reached the threshold), report $P^{\sigma}$ of that slot, after giving it a sign if it is empty;
\item[(F)] if all slots containing $q$ are saturated, report the midpoint of the finest cell.
\end{itemize}
A slot of a game gets its sign from an optimal labeler of the sign game on the slots of that game, run on a rewound transcript of the requests: before placing a new sign at slot $c$, the signs that a request at $c$ would erase are removed from the real board, and the transcript is popped while the sign written by its last request could be erased by a request at $c$. The real board never holds more signs than the labeler's board, so a game of $n_g$ slots holds at most $S(n_g,r_g)$ signs while its transcript stays within its request budget $r_g$.

\subsection{Proof outline}

Each date adds $y_t-p_t$, up to sign, to exactly one counter or finest residual, so $\CE_T$ is at most the sum of their absolute values (Lemma~\ref{lem:decomp}). In step (P) an unclipped report lies at least $w/3$ outside the cell containing $q$, so the update has conditional drift in $[\frac w3,\frac{3w}2]$ in the direction the forecaster wants; in step (R) the selection rule gives drift at most $-\frac w3$; a clipped report has drift in $[0,w]$, and its counter never becomes negative (Lemma~\ref{lem:drift}). Hoeffding's lemma and Ville's inequality then keep every counter in $[-J(w),\,\theta+1+J(w)]$ with $J(w)=\frac{9L}{8w}$, on one event of probability at least $1-3/T^2$, and force a counter to make more than $(\theta-1)/(3w)$ updates to climb from $1$ to $\theta$ (Lemma~\ref{lem:floor}). The removal step and the four residue classes guarantee that a sign lost from the real board left its counter at most $1$ (Lemma~\ref{lem:sim}), and that, on that event, every repeated request on the transcript of a game is preceded by a fresh climb of its prerequisite's counter, which keeps the transcript of each game of stage $s\ge2$ within $T/(m(s-1)+1)$ requests, $m(s)\approx\theta(s)/(3w(s))$ (Lemma~\ref{lem:budget}). Summing thresholds times signs, one noise allowance per counter ever used, and the finest residuals gives Theorem~\ref{thm:A} (Appendix~\ref{app:proofA}).

\subsection{Choice of parameters}

With $N$ cells at the coarsest scale, the reduction of \citet{dai2026} pays $\sqrt{TN}$ for noise and $TN^{d-2}$ for signs; balancing gives $N=T^{1/(5-2d)}$ and the exponent $(3-d)/(5-2d)$. In Theorem~\ref{thm:A} the noise costs $O(N^2\log^2T)$ in total, and with $\Theta=T/N^2$ the signs again cost $TN^{d-2}$ up to a logarithmic factor; balancing gives $N=T^{1/(4-d)}$ and the exponent $2/(4-d)$. The finer levels explain the hypothesis. A counter is under control only above its noise floor $L/w$, which doubles at each finer level, so the threshold cannot halve with the width as in \citet{dai2026}; we keep it equal to $\Theta$. Then the game at level $k$ has $2^{k-2}N$ cells but only about $2^{3-k}N$ requests: every finer game has cells times requests at most about $2N^2$. For $k\ge3$, (H2) gives $S=O(N^d)$ directly; for $k=1,2$, (F1) and the diagonal bound do.

\subsection{A better labeler}\label{sec:labeler}

The labeler of \citet[Section~4]{dai2026} is recursive. A copy on a dyadic interval $I$ carries a \emph{bias} $b$, which gives the sign $\sigma\in\{+1,-1\}$ the budget $e^{b\sigma}$; on one cell it writes the sign of $b$. On a longer interval it works in epochs. Fresh copies on the two halves answer until the less requested half has $r^*(z)$ times as many requests in this epoch as the other, which has $t_h$, where $z$ is the ratio of earlier requests to $t_h$; then a fresh copy on $I$ answers the next $\floor{\kappa t_h}$ requests, with its bias shifted by $\ln\Lambda$ toward the sign that the triggering request erased in the other half. \citet{dai2026} take $r^*(z)=\max\{\rho,z/\delta\}$ and constant $\kappa,\Lambda$. We make three changes. The copy on the half visited first in an epoch has its bias shifted by $\ln\mu$ toward the sign that the other half cannot erase there, as the first request erased the old signs of this type in the other half. Phase~2 runs fresh copies on both halves, with bias factors $A$ (heavier half) and $B$ (lighter half) toward the erased sign, so no copy restarts on its own interval; the trigger is tested before the light request, which then opens phase~2. Finally $r^*$, $\kappa$, $A$ and $B$ are piecewise linear in $z$, in two versions ($72$ and $68$ pieces) for a trigger in the half visited second or first; for small $z$ the curve may dip below a line $\hat\rho z$, and a trigger from this wedge blends two triples $(\kappa,A,B)$. As in \citet{dai2026}, a copy with bias $b$ on $n$ cells holds at most $Ce^{b\sigma}n^{\alpha}t^{\beta}$ signs $\sigma$ after $t$ requests, and the induction step reduces to inequalities in two real variables on each piece, which we certify in interval arithmetic (Appendix~\ref{app:labeler}).

\section{Lower bounds: insurance and hidden modes}\label{sec:lower}

Our lower bounds come from strategies of the pointer. As in \citet{dagan2025}, the adversary simulates the pointer and turns a requested cell $k\in[n]$ into a long batch of rounds with probability $q=\frac14+\frac{k}{2n}$ of a one; a sign that stays on the board until the end of the game forces calibration error. An oblivious adversary cannot see the forecasts, so its pointer cannot see the labeler.

\subsection{Oblivious pointers and composition rules}

\begin{definition}\label{def:oblivious}
An \emph{oblivious pointer} on $n$ cells with budget $m$ is a random sequence of distinct cells $k_1,\dots,k_N\in[n]$, with $N\le m$ random, drawn with private coins; $H_i=(k_1,\dots,k_i)$ is the \emph{history} of the first $i$ requests. Request $i$ has \emph{preservation probability}
\[
\eps_i=\min\big\{\Prob(k_j>k_i\ \text{for all}\ j>i\mid H_i),\ \Prob(k_j<k_i\ \text{for all}\ j>i\mid H_i)\big\}.
\]
The \emph{count} of the pointer is $\E\sum_i\eps_i$, and $\Ob(n,m)$ is the supremum of the counts of oblivious pointers on $n$ cells with budget $m$; $\Ob(n,0)=\Ob(0,m)=0$.
\end{definition}

Under full erasure a plus at $k_i$ stays on the board exactly when every later request lies right of it, and a minus when every later request lies left of it. The labeler sees the cells requested so far, not the coins, so $\eps_i$ is the preservation probability of the sign at $k_i$ when the labeler writes the sign less likely to be preserved, and $\Ob\le S$ (Appendix~\ref{app:oblivious-rules}). The function $\Ob$ is nondecreasing in both arguments, since a pointer may ignore cells and requests, and $\Ob(n,m)\ge1$ for $n,m\ge1$, since a pointer that requests a single cell has $\eps_1=1$.

A \emph{rule} is a finite list of triples $(c_j,\xi_j,\theta_j)$ with $c_j>0$, $\xi_j,\theta_j\in(0,1]$ and $(\xi_j,\theta_j)\ne(1,1)$. A function $X$ on pairs of nonnegative integers \emph{satisfies} the rule if
\begin{equation}\label{eq:rule}
X(n,m)\ \ge\ \sum_j c_j\,X\big(\floor{\xi_jn},\floor{\theta_jm}\big)\qquad\text{for all }n,m\ge1 .
\end{equation}
The \emph{value} of the rule at $\pi=(\lambda',\mu')\in\R^2$ is $\val(\pi)=\sum_jc_j\,\xi_j^{\lambda'}\theta_j^{\mu'}$: if $X(n,m)$ were $n^{\lambda'}m^{\mu'}$, the right side of \eqref{eq:rule} would be $\val(\pi)\,X(n,m)$ up to the floors. Three kinds of rules are satisfied by $\Ob$ (and by $S$).
\begin{itemize}
\item \emph{Halvings}: $(1,\frac12,1)$ and $(1,1,\frac12)$, of values $2^{-\lambda'}$ and $2^{-\mu'}$.
\item \emph{Majority composition}: $(\frac12,\xi_1,\theta_1),(1,\xi_2,\theta_2)$ with $\xi_1+2\xi_2=1$ and $\theta_1+\theta_2=1$. The pointer plays a block of $\xi_1n$ cells with $\theta_1m$ requests, then a block of $\xi_2n$ cells with the remaining requests on a side chosen by a fair coin; each request of the first block keeps half of its preservation probability. (The adaptive pointer goes to the side where the majority sign of the first block is safe.)
\item \emph{The insurance rule}, below.
\end{itemize}

\begin{theorem}[frontier principle]\label{thm:frontier}
Let $\cR$ be a set of rules that contains the two halvings, such that every rule of $\cR$ has value at most $1$ at $(1,0)$ and at $(0,1)$. Call $\pi$ \emph{admissible} if some rule of $\cR$ has $\val(\pi)>1$, and put $\beta(a)=\inf\{\lambda'+a\mu':(\lambda',\mu')\text{ not admissible}\}$ for $a>0$. Let $X\ge0$ be nondecreasing in both arguments, with $X(n,m)\ge1$ for $n,m\ge1$, and let $X$ satisfy every rule of $\cR$. Then for all $a_1>0$ and $0<b_1<\beta(a_1)$ there is $c>0$ with $X(n,m)\ge c\,n^{b_1}$ for all $n\ge1$ and $m\ge n^{a_1}$.
\end{theorem}

The proof (Appendix~\ref{app:frontier}) is an induction on $n+m$ with the potential $c\,n^{\tilde b(a)}$, $a=\ln m/\ln n$, where $\tilde b$ is a downward parabola below $\beta$ near $a_1$; at the shape $a$ the pair tangent to $\tilde b$ is admissible, and the curvature of $\tilde b$ absorbs the change of shape of the blocks. The exponent $(1+b)/(2+a)$ of the reduction of \citet{dagan2025} exceeds $f$ exactly when $b>(2f-1)+af$. Accordingly:

\begin{corollary}\label{cor:admissible}
In the setting of Theorem~\ref{thm:frontier}, if $\frac12<f<1$ and $(2f-1,f)$ is admissible, then there are $a,b,c>0$ with $(1+b)/(2+a)>f$ and $X(n,\floor{n^a})\ge c\,n^b$ for all $n\ge1$.
\end{corollary}

With the halvings and majority composition alone, $(2f-1,f)$ is admissible exactly for $f<0.5438957\ldots$ (Appendix~\ref{app:frontier}), so Corollary~\ref{cor:admissible} recovers every exponent below that of \citet{dagan2025}, and no more; hidden modes (Section~\ref{sec:modes}) get more from the same trees.

\subsection{The insurance rule}

The layout is $W^-\,|\,A^-\,|\,C^-\,|\,B^-\,|\,M\,|\,B^+\,|\,C^+\,|\,A^+\,|\,W^+$, from left to right, symmetric about $M$; the \emph{left side} is $W^-\cup A^-\cup C^-\cup B^-$, and the \emph{right side} is its mirror image. In its adaptive form the pointer plays $M$; say $M$ has many pluses (the other case is the mirror image). It plays $A^+$, which keeps the pluses of $M$, and if $A^+$ has many pluses it plays $W^+$. Otherwise it plays $B^+$, between $M$ and $A^+$, which keeps the pluses of $M$ and the minuses of $A^+$. If $B^+$ has many minuses, the pointer gives up the pluses of $M$ and plays the whole left side, which is still empty; this keeps the minuses of $B^+$ and $A^+$. Otherwise it plays $C^+$, between $B^+$ and $A^+$, and then either $W^+$, keeping the pluses of $M$, $B^+$ and $C^+$, or the whole left side, keeping the minuses of $C^+$ and $A^+$. Majority composition would keep the pluses of $M$ for the rest of the game; here the blocks $A^+,B^+,C^+$ insure them, and a line that gives them up recycles the side not taken. Each of the eight lines ends with a final block that gets all the requests the line has left. Equalizing the eight outcomes and eliminating the seven thresholds gives a linear inequality for $S$; an oblivious pointer replaces the thresholds by coins with the weights of that inequality (Appendix~\ref{app:oblivious-rules}).

\begin{lemma}[insurance rule]\label{lem:insurance}
Let $\xi_M,\xi_A,\xi_B,\xi_C,\xi_W>0$ with $\xi_M+2(\xi_A+\xi_B+\xi_C+\xi_W)=1$, and put $h=\frac12(1-\xi_M)$. Let $\theta_M,\theta_A,\theta_B,\theta_C>0$ have sum less than $1$, and put $R_A=1-\theta_M-\theta_A$, $R_{AB}=R_A-\theta_B$ and $R_{ABC}=R_{AB}-\theta_C$. Then $\Ob$ and $S$ satisfy the rule with the eight triples
\[
\begin{gathered}
(\tfrac3{10},\xi_M,\theta_M),\ (\tfrac25,\xi_A,\theta_A),\ (\tfrac15,\xi_B,\theta_B),\ (\tfrac15,\xi_C,\theta_C),\\
(\tfrac25,\xi_W,R_A),\ (\tfrac15,\xi_W,R_{ABC}),\ (\tfrac15,h,R_{AB}),\ (\tfrac15,h,R_{ABC}).
\end{gathered}
\]
\end{lemma}

For $\Ob$ the pointer plays $M$, chooses a side by a fair coin, and replaces the thresholds by coins: on the right, after $A^+$ it plays $W^+$ and stops with probability $\frac25$, after $B^+$ it plays the left side and stops with probability $\frac13$, and after $C^+$ it plays $W^+$ or the left side with probability $\frac12$ each. Each block then counts with the smaller of the probabilities that the line keeps its pluses and that it keeps its minuses, which gives the coefficients (Lemma~\ref{lem:Y-oblivious}, proved with the tools of Section~\ref{sec:modes}).

\begin{lemma}\label{lem:N}
At $\pi=(0.0954,\,0.5477)$, the insurance rule with the cell fractions $\xi_M=0.0343$, $\xi_A=0.0544$, $\xi_B=0.0164$, $\xi_C=0.0299$, $\xi_W=0.38215$ and the time fractions $\theta_M=0.0343$, $\theta_A=0.0714$, $\theta_B=0.0349$, $\theta_C=0.0942$, so that $h=0.48285$, $R_A=0.8943$, $R_{AB}=0.8594$ and $R_{ABC}=0.7652$, has $\val(\pi)>1$. Indeed
\begin{equation}\label{eq:N}
\begin{split}
10\,\val(\pi)={}&3\xi_M^{\lambda'}\theta_M^{\mu'}+4\xi_A^{\lambda'}\theta_A^{\mu'}+2\xi_B^{\lambda'}\theta_B^{\mu'}+2\xi_C^{\lambda'}\theta_C^{\mu'}\\
&+\xi_W^{\lambda'}\big(4R_A^{\mu'}+2R_{ABC}^{\mu'}\big)+2h^{\lambda'}\big(R_{AB}^{\mu'}+R_{ABC}^{\mu'}\big)=10.00139\ldots
\end{split}
\end{equation}
\end{lemma}

Appendix~\ref{app:N} checks \eqref{eq:N} by hand to within $2\cdot10^{-5}$, and two independent evaluations in interval arithmetic give the lower end $10.0013900$.

\begin{corollary}\label{cor:game}
There are $a,b,c>0$ with $(1+b)/(2+a)>0.5477$ such that $S(n,\floor{n^a})\ge\Ob(n,\floor{n^a})\ge c\,n^b$ for all $n\ge1$.
\end{corollary}

\begin{proof}
Let $\cR$ consist of the halvings, all majority compositions and all insurance rules. At $(1,0)$ the values are $\frac12$, $1$, $\frac12$ and $\frac1{10}(3+2\xi_A+4\xi_W)<\frac12$; at $(0,1)$ they are $1$, $\frac12$, $\frac{\theta_1}2+\theta_2<1$ and $1-\frac1{10}(7\theta_M+6\theta_A+4\theta_B+2\theta_C)<1$. Apply Corollary~\ref{cor:admissible} to $X=\Ob$ with $f=0.5477$, using Lemma~\ref{lem:N}.
\end{proof}

\subsection{Hidden modes}\label{sec:modes}

A count credits a block with one number, although its pluses and its minuses can be worth different amounts to the blocks that follow. A \emph{typed pointer} is a pair $(G_R,G_L)$ of oblivious pointers on the same cells, its \emph{modes}: in mode R only pluses will count, in mode L only minuses. Its value at weights $x,y\ge0$ is $\sum_h\min\{x\,r_{G_R}(h),y\,l_{G_L}(h)\}$, where $r_G(h)$ and $l_G(h)$ are the probabilities that $G$ begins with $h$ and that a plus, respectively a minus, written at the last cell of $h$ is preserved; $\Ty_{n,m}(x,y)$ is the supremum, and $\Ob\ge\Ty(\frac12,\frac12)$ (Lemma~\ref{lem:typed}). A pointer that follows a tree of blocks draws a \emph{line}, a path from the root to a leaf, and plays each block on it in the mode that an adaptive pointer would have had to observe to follow that line; the labeler sees the cells, not the modes. Then $\Ty_{n,m}(x,y)\ge\sum_b\Ty_{n_b,m_b}(x\varphi(b),y\psi(b))$, where $\varphi(b)$ and $\psi(b)$ are the probabilities that the line drawn in mode R keeps the pluses of $b$ and that the line drawn in mode L keeps its minuses (Theorem~\ref{thm:hidden}). A log-normal family of typed values, close to $2L\sqrt{xy}$ unless $x/y$ is extreme, is closed under these compositions up to a factor near $1$ (Lemma~\ref{lem:closure}), and the frontier principle holds for typed values (Theorem~\ref{thm:frontier-typed}).

\begin{theorem}\label{thm:modes}
There are $a,b,c>0$ with $(1+b)/(2+a)>\fadapt$ and $S(n,\floor{n^a})\ge\Ob(n,\floor{n^a})\ge c\,n^b$ for all $n\ge1$.
\end{theorem}

The pointer uses only the insurance rule, and the proof checks $\fadaptstretches$ inequalities in interval arithmetic (Appendix~\ref{app:modes}); majority trees alone give $\fmaj$ by hand (Corollary~\ref{cor:majority-modes}).

\subsection{From oblivious pointers to an oblivious adversary}

\begin{theorem}\label{thm:oblivious}
There is $c>0$ such that for every $T\ge1$ some oblivious adversary forces every forecaster to $\E\,\CE_T\ge c\,T^{\fadapt}$. In particular $V_T\ge c\,T^{\fadapt}$.
\end{theorem}

This is $\fadaptgainD$ above the exponent $0.54389$ of \citet{dagan2025}, the best published bound against oblivious and against adaptive adversaries. Their oblivious reduction \citep[Definition 6.1 and Theorem 6.1]{dagan2025} needs one lower bound on the preservation probability of all requests and runs of one length; ours has neither. We prune the requests at a dyadic cutoff of preservation probability, losing a logarithmic factor (Lemma~\ref{lem:prune}); the adversary turns the $j$-th cell of the pruned pointer into a batch of $\ell\ge16n^2$ rounds with $q_t=\frac14+\frac{k_j}{2n}$, and repeats the last value once the pointer stops. For these idle rounds we prove a version of the potential lemma of \citet{dagan2025} (Lemma~B.1 of their first arXiv version) with their crowding hypothesis replaced by a cap on the near-hit counter (Lemma~\ref{lem:potential}). In general $\Ob(n,\floor{n^a})\ge c\,n^b$ gives $\E\,\CE_T\ge c'\,T^{(1+b)/(2+a)}/(1+\ln T)$ (Appendix~\ref{app:oblivious-proof}). No published theorem is used, but we owe to \citet{dagan2025} the potential, the batch adversary, and the conditioning on the cells requested so far.

\section{Limits of the two reductions}\label{sec:limits}

\subsection{The reductions never meet}

The two reductions, Theorem~\ref{thm:dagan-lower} and Corollary~\ref{cor:transfer}(a), turn information about $S$ into exponents. Let $\sigma^*$ be the infimum of the $\sigma\in(0,\frac12)$ for which some $C$ gives $S(n,m)\le C(nm)^{\sigma}$ for all $n\ge1$ and $1\le m\le n$; this is (H2) with $d=2\sigma$, so Corollary~\ref{cor:transfer}(a) proves $V_T=O(T^{1/(2-\sigma)}\log^2T)$ for every $\sigma\in(\sigma^*,\frac12)$. Call $(a,b)$ with $a,b>0$ \emph{attainable} if $S(n,\floor{n^a})\ge c\,n^b$ for all $n\ge1$ and some $c>0$; Theorem~\ref{thm:dagan-lower} then proves $\widetilde\Omega(T^{(1+b)/(2+a)})$, and our own game bounds have this form too (Corollary~\ref{cor:game} and Theorem~\ref{thm:modes}). Put
\[
\Elow=\sup_{(a,b)\ \text{attainable}}\frac{1+b}{2+a},\qquad \Eup=\frac{1}{2-\sigma^*},\qquad \delta^+=\limsup_{m\to\infty}\frac{\log S(m,m)}{\log m}.
\]
Applied to the exact value of the game, the two reductions prove every exponent below $\Elow$ and every exponent above $\Eup$. Since $S(m,m)\le C(m^2)^{\sigma}$ for every $\sigma>\sigma^*$, $\delta^+\le2\sigma^*$. The zigzag bound $S(n,n)>\sqrt{2n}-1$ (Theorem~\ref{thm:zigzag} below) gives $\sigma^*\ge\frac14$, and Theorem~\ref{thm:labeler}, whose exponents we write $\bar\alpha<\bar\beta$, gives $\sigma^*\le\frac{\bar\alpha+\bar\beta}2=0.475$, since $n^{\bar\alpha}m^{\bar\beta}=(nm)^{\bar\alpha}m^{\bar\beta-\bar\alpha}$ is largest on the hyperbola $nm=P$, $m\le n$, at $m=\sqrt P$. Put $\sigma_c=\bar\beta/(2-2\bar\alpha)=0.47461\ldots$.

\begin{theorem}\label{thm:never-meet}
With $g_R(\sigma)=\dfrac{(1-2\sigma)^2}{(2-\sigma)(4\sigma+1)}$ and $g_L(\sigma)=\dfrac{1}{2-\sigma}-\dfrac{\bar\beta-\sigma+\sigma(\bar\beta-\bar\alpha)}{2\bar\beta-\bar\alpha-\sigma}$,
\[
\Eup-\Elow\ \ge\ \min\{g_L(\sigma^*),\,g_R(\min\{\sigma^*,\sigma_c\})\}\ \ge\ 5.8\cdot10^{-4}.
\]
\end{theorem}

The proof (Appendix~\ref{app:never-meet}) splits the attainable pairs. If $a\ge1$, (F1), (F2) and Theorem~\ref{thm:labeler} give $c\,n^b\le S(n,m)\le\min\{n,S(m,m),Kn^{\bar\alpha}m^{\bar\beta}\}$ with $m=\floor{n^a}$, so $b\le\min\{1,a\delta^+,\bar\alpha+\bar\beta a\}$, and then $\frac{1+b}{2+a}\le\frac{4\sigma'}{4\sigma'+1}\le\Eup-g_R(\sigma')$ with $\sigma'=\min\{\sigma^*,\sigma_c\}$. If $a\le1$, then $b\le\min\{a,\ \bar\alpha+\bar\beta a,\ \sigma(1+a)\}$ for every $\sigma>\sigma^*$, and maximizing $(1+b)/(2+a)$ over this region gives $\Eup-g_L(\sigma^*)$. As $g_L$ increases and $g_R$ decreases on $[\frac14,0.475]$, the minimum is at least $\min\{g_L(\frac14),g_R(\sigma_c)\}=\min\{0.00133\ldots,\,0.000582\ldots\}$. Theorem~\ref{thm:DF} in place of Theorem~\ref{thm:labeler} gives $2.6\cdot10^{-4}$.

So no improvement of the bounds on $S$, on either side, determines the calibration exponent through these two reductions; one of the reductions itself must be sharpened. The game of \citet{dagan2025} allows more requests than cells, and Theorem~\ref{thm:dagan-lower} applies for every $a>0$; the case $a\ge1$ above caps this regime by the diagonal exponent, and any gain there would first improve the diagonal lower bound: an attainable pair with $a\ge1$ and $(1+b)/(2+a)>E_0>\frac12$ gives $S(m,m)\ge c\,m^{E_0/(2(1-E_0))}$ for all $m$, so beating $\fadapt$ in this regime requires $S(m,m)\ge c\,m^{\fadaptdiag}$.

\subsection{The game near the diagonal}

Let $\tau_k=k(k+1)/2+1$. The \emph{zigzag} pointer on $2k+1$ cells requests cell $k+1$; after a plus at $x$ it requests the nearest empty cell right of $x$, after a minus at $x$ the nearest empty cell left of $x$, and it stops when the board holds $k+1$ signs.

\begin{theorem}\label{thm:zigzag}
Against every labeler that erases fully, the zigzag pointer stops within $\tau_k$ requests. By (F3), for $n\in\{2k+1,2k+2\}$, $S(n,m)=k+1=\ceil{n/2}$ for $m\ge\tau_k$, and $S(n,\tau_k-1)=k$. In particular $S(n,m)=\ceil{n/2}$ for all large $m$, and $S(n,n)>\sqrt{2n}-1$ for $n\ge7$.
\end{theorem}

The bound $\tau_k$ is a bijective count: each sign gets a \emph{mark}, the number of signs of the other type on the board when it is written; the marks form a staircase diagram that never loses a cell, gains one cell per erased sign, and has at most $k(k-1)/2$ cells. The matching lower bound comes from a labeler that answers with a threshold in the gap between the pluses and the minuses and builds a ladder of $k-1$ pluses that the pointer must abandon (Appendix~\ref{app:zigzag}).

Majority compositions play a block, keep its majority signs, and continue on their safe side, either once (as in Section~\ref{sec:lower}) or along a zigzag of blocks, $S((2K+1)n_0,\tau_Km_0)\ge K\ceil{s_0/2}+s_0$ whenever $S(n_0,m_0)\ge s_0$.

\begin{proposition}\label{prop:majority-limit}
Let $\lambda=\log_5\frac54$ and $\mu=\log_52$, so $\lambda+\mu=\gamma=\log_5\frac52=0.56932\ldots$. Every bound $S(n,m)\ge s$ with an integer $s$ derived from $S(n,1)\ge1$ by monotonicity, majority composition and zigzags of blocks satisfies $s+1\le2n^{\lambda}m^{\mu}$; on the diagonal, $s<2n^{\gamma}$. These rules attain $S(n,n)\ge n^{\gamma}/(171\log_5n)$ for $n\ge28125$.
\end{proposition}

Insurance passes this limit on the diagonal as well. A two-sided version of the insurance rule, with seven blocks $W^-,A^-,B^-,M,B^+,A^+,W^+$ and equal budgets on all lines, gives a diagonal exponent above $\gamma$ (Appendix~\ref{app:diag}).

\begin{theorem}\label{thm:diag}
For $\frac25\le b<\frac12$ let $\Gamma(b)=3^{-1/b}+8\cdot6^{-1/b}+4\cdot2^{-1/b}$. If $\Gamma(b)>1$, there is $c>0$ with $S(n,m)\ge c\,n^{1-2b}m^{b}$ whenever $n\le m\le n^2$. Since $\Gamma(0.4301)=1.000145\ldots$, $S(n,n)\ge c\,n^{0.5699}$.
\end{theorem}

Hence every diagonal bound $S(n,n)\le Cn^d$, and in particular every bound (H2), has $d\ge0.5699$: through Corollary~\ref{cor:transfer} no bound on the game gives an exponent below $2/(4-0.5699)=0.58307\ldots$, and through the reduction of \citet{dai2026} none below $0.6295$. In particular $S(n,m)\le Cn^{\lambda}m^{\mu}$, the bound that majority compositions suggest, is false; through Corollary~\ref{cor:transfer} it would have given $T^{0.58298}$.

\paragraph{The labeler side.} Simple labelers, whose answer depends only on the requested cell or only on the two counts on the board, allow at least $\ceil{n/2}-1$ signs within $n$ requests for $n\ge6$ (Appendix~\ref{app:labelers}), far from the bound of Theorem~\ref{thm:labeler}. A \emph{balance bound} $M(n,m)\le\eta\,S(n,m)+c_0\sqrt m$ for $n\ge C_0\sqrt m$, where $M(n,m)$ is the largest number of signs of one type that the pointer can force, would give a diagonal exponent below $0.95$ for any $\eta<0.7224$, since $S(kn,m)\le(k+1)M(n,m)$; a pointer bound $S(n,n)\ge c\,n^{0.95}$ would refute all of these (Proposition~\ref{prop:balance}). Whether some balance bound holds is open.

\section{Open problems}\label{sec:discussion}

\emph{A sharper reduction.} By Theorem~\ref{thm:never-meet}, at least one of the two reductions must be sharpened.

\emph{The game off the diagonal.} Corollary~\ref{cor:transfer} turns any improvement of the exponent in (H2) into a better upper bound, so games with many more cells than requests matter as much as the diagonal. With more requests than cells, we do not know whether $S(n,m)\le(\frac12-\eps)n$ for some $\eps>0$ throughout $C\sqrt m\le n\le m$: Theorem~\ref{thm:labeler} gives this for $m\le n^{a}$ with any $a<1.053$ and large $n$, and Theorem~\ref{thm:zigzag} shows that it fails for $n\le\sqrt{8m-7}$.

\emph{Better pointers.} By the frontier principle each composition rule gives an exponent once its value is computed. For sign counts, a local search over rules like ours with up to eight blocks found nothing above $f\approx0.5479$ (an estimate). With hidden modes the limit of our insurance rule is about $0.55483$ (an estimate). Larger trees with hidden modes are open, and so is whether adaptive adversaries can force a larger exponent than oblivious ones.

\emph{Efficiency.} Our forecaster comes from a minimax argument. An efficient forecaster with error $O(T^{2/(4-d)+o(1)})$, in the spirit of \citet{zhang2026}, is open.

\acks{This work was carried out with the help of AI. The author takes full responsibility for the content. The author thanks Wei Guo for helpful comments.}

\appendix
\section{Proofs for the upper bound}\label{app:upper}

Throughout, $L=\ln T$, and $S$ satisfies (F1) and (F2). Dates are $t=1,\dots,T$.

\subsection{Announced means}\label{app:announced}

In the \emph{announced-mean game} on a finite set $G\subset[0,1]$, at each date the adversary names $q_t\in[0,1]$, the forecaster then names $p_t\in G$, and $y_t$ is drawn with conditional probability $q_t$ of a one, given everything before it and $p_t$. Both players may use the whole past, including past announcements.

\begin{lemma}\label{lem:announced}
If some forecaster in the announced-mean game on $G$ has $\E\,\CE_T\le B$ against every adversary, then $V_T\le B$.
\end{lemma}

\begin{proof}
For a residual vector $r\in\R^G$ let $\Phi_0(r)=\|r\|_1$ and
\[
\Phi_h(r)=\min_{\pi\in\Delta(G)}\ \max_{y\in\{0,1\}}\ \sum_{p\in G}\pi_p\,\Phi_{h-1}\big(r+(y-p)e_p\big).
\]
The final score depends only on the final residual vector. A forecaster on $G$ that plays a minimizing mixture at the current residual vector therefore guarantees, by induction on the number of remaining dates, that the conditional expectation of $\Phi_{h-1}$ of the next residual vector is at most $\Phi_h$ of the current one, whatever the adaptive adversary does; so it has $\E\,\CE_T\le \Phi_T(0)$, and $V_T\le \Phi_T(0)$. The maximum over $y\in\{0,1\}$ equals the maximum over the probability $q\in[0,1]$ of a one, and the payoff is bilinear in $(\pi,q)$ on a simplex times an interval, so by the minimax theorem \citep{vonneumann1928}
\[
\Phi_h(r)=\max_{q\in[0,1]}\ \min_{p\in G}\ \Big[(1-q)\,\Phi_{h-1}(r-p\,e_p)+q\,\Phi_{h-1}\big(r+(1-p)e_p\big)\Big].
\]
The function of $q$ is a minimum of affine functions, so the maximum is attained. Let the adversary of the announced-mean game name such a maximizer at the current residual vector. By induction on the number $h$ of remaining dates, the conditional expected final score is at least $\Phi_h(r)$ at every history, whatever the forecaster does with past announcements. So every forecaster of the announced-mean game has worst-case expected score at least $\Phi_T(0)$, and $V_T\le \Phi_T(0)\le B$.
\end{proof}

From now on the game is the announced-mean game, and the forecaster is deterministic given the past and $q_t$.

\subsection{The forecaster}\label{app:forecaster}

Fix $T,N,H,K,\Theta$ as in Theorem~\ref{thm:A}.

\emph{Cells and reports.} Level $k\in\{0,\dots,K\}$ has width $w_k$ and cells $I_{k,i}=[iw_k,(i+1)w_k)$, $0\le i<2^kN$, the last one closed at $1$. For a cell $I=I_{k,i}$ of width $w$ put
\[
\Pp(I)=\max\{0,(i-\tfrac13)w\},\qquad \Pm(I)=\min\{1,(i+\tfrac32)w\},\qquad \midpt(I)=(i+\tfrac12)w .
\]
$\Pp$ is clipped only for $i=0$ and $\Pm$ only for the last cell. $G$ is the finite set of all these values.

\emph{Stages, slots and games.} There are $H+K$ stages. Stage $s\le H$ uses level $0$ and threshold $\theta_s$; stage $H+k$ uses level $k$ and threshold $\Theta$. Write $w(s)$ and $\theta(s)$ for the width and threshold of stage $s$. A \emph{slot} is a stage together with a cell of its level. The \emph{game} of a slot is the set of slots of the same stage whose cell indices are congruent to its index modulo $4$, ordered from left to right; so each stage has four games, and a game at level $k$ has $2^{k-2}N$ slots. The \emph{prerequisite} of a slot of stage $s\ge2$ is the slot of stage $s-1$ whose cell contains its cell (the same interval if $s\le H$, the parent interval if $s>H$).

\emph{State.} Each slot is empty or holds a sign $\sigma\in\{+,-\}$, and has two counters $z(\cdot,+)$ and $z(\cdot,-)$, initially $0$. A counter is \emph{active} while its slot holds its sign. A slot is \emph{saturated} when it holds a sign and its active counter is at least the threshold of its stage. Each finest cell $I$ has a residual $\rho(I)$, initially $0$. Each game carries the simulation module described below.

\emph{One date.} The adversary names $q$.
\begin{itemize}
\item[(R)] \emph{Removal.} If some active counter $(\text{slot},\sigma)$ with cell $I$ of width $w$ has $z>1$ and $\sigma\,(q-P^{\sigma}(I))\le-w/3$, take the first such counter in a fixed order, report $p=P^{\sigma}(I)$, observe $y$, and add $\sigma(y-p)$ to it.
\item[(P)] \emph{Placement.} Otherwise take the least stage $s$ whose slot containing $q$ is not saturated. If that slot is empty, call $\Sim$ on it, which gives it a sign. With $\sigma$ its sign and $I$ its cell, report $p=P^{\sigma}(I)$, observe $y$, and add $\sigma(y-p)$ to $z(\text{slot},\sigma)$.
\item[(F)] \emph{Finest scale.} If every slot containing $q$ is saturated, report $p=\midpt(I)$ for the level-$K$ cell $I\ni q$, observe $y$, and add $y-p$ to $\rho(I)$.
\end{itemize}

\emph{The labelers.} For a game $g$ with $n_g$ slots and a budget $r_g$ (fixed in Appendix~\ref{app:budget}) let $\Lambda_g$ be a deterministic labeler of the sign game on $n_g$ cells such that after every legal request sequence of length at most $r_g$ its board holds at most $S(n_g,r_g)$ signs. One exists: with the recursion $U_h$ of Appendix~\ref{app:game-facts}, the labeler that answers the $j$-th request with full erasure and a sign minimizing $U_{r_g-j}$ of the resulting board keeps $U_{r_g-j}(\text{board})\le U_{r_g}(\emptyset)=S(n_g,r_g)$ for $j\le r_g$, and a board holds at most its $U$-value in signs. Its answer depends on the number of requests made, which is a function of the sequence. On longer sequences let $\Lambda_g$ write $+$ and erase nothing.

\emph{The simulation module.} The module of $g$ keeps a stack $c_1,\dots,c_M$ of slots of $g$ that is a legal request sequence for $\Lambda_g$, and the \emph{restored board} $R_g$ that $\Lambda_g$ produces on it. The \emph{real board} $B_g$ is the set of signs held by the slots of $g$. For an empty slot $c$ of $g$, $\Sim(g,c)$ runs four steps.
\begin{enumerate}
\item On $B_g$, empty every slot left of $c$ that holds $-$ and every slot right of $c$ that holds $+$.
\item While the stack is not empty and the sign that $\Lambda_g$ wrote at the top move $c_M$ could be erased by a request at $c$ (a $+$ with $c$ left of $c_M$, or a $-$ with $c$ right of $c_M$), pop the top move; $R_g$ becomes the board of the shorter sequence.
\item If $c$ holds a sign on $R_g$, let $\sigma$ be that sign. Otherwise push $c$, and let $\sigma$ be the sign that $\Lambda_g$ writes.
\item Give slot $c$ the sign $\sigma$ on $B_g$.
\end{enumerate}

An update made in step (R) is an \emph{R-update}, one made in step (P) a \emph{P-update}; a date is an R-, P- or F-date accordingly.

\subsection{Decomposition, geometry and drift}

\begin{lemma}[decomposition]\label{lem:decomp}
$\CE_T\le\sum_{\text{counters}}|z_T|+\sum_{I}|\rho_T(I)|$.
\end{lemma}

\begin{proof}
Each date adds $y_t-p_t$, multiplied by a sign, to exactly one counter or finest residual, and each of these collects only dates with one report value. So for each $p\in G$, $r_T(p)$ is a signed sum of the counters and residuals whose report is $p$. Apply the triangle inequality.
\end{proof}

\begin{lemma}[geometry]\label{lem:geometry}
Let two different slots of one game have cells $I=I_{k,i}$ and $I'=I_{k,i'}$, let $q\in I'$, and let $\Pi$ be $I$ or the cell of the prerequisite of the slot of $I$, of width $w_\Pi$. If $i'<i$, then $\Pp(\Pi)$ is unclipped and $q-\Pp(\Pi)\le-w_\Pi/3$. If $i'>i$, then $\Pm(\Pi)$ is unclipped and $\Pm(\Pi)-q\le-w_\Pi/3$.
\end{lemma}

\begin{proof}
Here $|i-i'|\ge4$; write $w=w_k$. If $\Pi=I$ (this covers prerequisites at stages up to $H$, which have the same interval): if $i'<i$ then $i\ge4$ and $q<(i'+1)w\le(i-3)w$, so $q-\Pp(I)<-\frac83w$; if $i'>i$ then $I$ is not the last cell and $q\ge(i+4)w$, so $\Pm(I)-q\le-\frac52w$. If $\Pi$ is the parent cell, of width $2w$, then $\Pi=[2uw,(2u+2)w)$ with $u=\floor{i/2}$, so $2u\in\{i-1,i\}$. If $i'<i$ then $u\ge2$, $\Pp(\Pi)=(2u-\frac23)w\ge(i-\frac53)w$ and $q<(i-3)w$, so $q-\Pp(\Pi)<-\frac43w$. If $i'>i$ then $(2u+3)w\le(i+3)w\le q-w<1$, so $\Pm(\Pi)=(2u+3)w$ is unclipped and $\Pm(\Pi)-q\le-w$. In all cases the bound is at most $-w_\Pi/3$.
\end{proof}

With two residue classes the parent case fails, because a cell of the same class can touch the parent; with three classes it fails for a left child on the minus side and a right child on the plus side.

\begin{lemma}[path facts and drift]\label{lem:drift}
\begin{enumerate}
\item[(1)] An R-update is applied to a value above $1$ and leaves a value above $0$. A P-update is applied to a value below the threshold $\theta$ of its stage and leaves a value below $\theta+1$; applied to a value above $1$, it leaves a value above $0$.
\item[(2)] A counter whose report is clipped receives only P-updates, with increments in $[0,1]$.
\item[(3)] Let $\xi=\sigma(y-p)$ be the increment of an update of a counter of width $w$. Given the past and $q$, $\xi$ is supported on two points one apart, and its conditional mean $\sigma(q-p)$ is at most $-w/3$ for an R-update, lies in $[\frac w3,\frac{3w}2]$ for a P-update with an unclipped report, and lies in $[0,w]$ for a P-update with a clipped report.
\end{enumerate}
\end{lemma}

\begin{proof}
(1) Increments have absolute value at most $1$, and step (R) requires $z>1$. Step (P) acts on an unsaturated slot, so its active counter is below $\theta$; if the slot was empty, the counter that becomes active has value at most $1$ by Lemma~\ref{lem:sim}(f) below, whose proof does not use this lemma. (2) For $\Pp=0$ the condition of step (R) reads $q\le-w/3$, and for $\Pm=1$ it reads $q\ge1+w/3$; neither can hold. The increments are $y$ and $1-y$. (3) In a P-update $q\in[iw,(i+1)w]$. For an unclipped plus report, $q-(i-\frac13)w\in[\frac w3,\frac{4w}3]$; for an unclipped minus report, $(i+\frac32)w-q\in[\frac w2,\frac{3w}2]$; for clipped reports the means are $q\le w$ (for $i=0$) and $1-q\le w$ (last cell). The R-case is the condition of step (R).
\end{proof}

\subsection{The simulation module}\label{app:sim}

\begin{lemma}[simulation]\label{lem:sim}
For every game $g$, at all times:
\begin{enumerate}
\item[(a)] every sign on $B_g$ is on $R_g$, so $|B_g|\le|R_g|$;
\item[(b)] the stack is a legal request sequence for $\Lambda_g$, and if $(c_i,\sigma_i)$ and $c_{i+1}$ are consecutive entries, then $c_{i+1}$ lies right of $c_i$ if $\sigma_i=+$ and left of $c_i$ if $\sigma_i=-$;
\item[(c)] if two stack entries $i<i'$ are at the same slot $c$, with no entry at $c$ between them, then some entry between them lies left of $c$ and some lies right of $c$;
\item[(d)] each entry was pushed on a P-date at the stage of $g$, with $q$ in its cell, and higher entries were pushed later;
\item[(e)] a slot $c'$ of $g$ loses its sign $\sigma'$ only in step 1 of a call $\Sim(g,c)$ on a P-date with $q$ in the cell of $c\ne c'$, where $c$ lies left of $c'$ if $\sigma'=+$ and right of $c'$ if $\sigma'=-$;
\item[(f)] an inactive counter has value at most $1$.
\end{enumerate}
\end{lemma}

\begin{proof}
(d) and (e) are read off the definitions.
(b) A push happens only after the loop of step 2 has stopped, so the top sign cannot be erased by a request at $c$, and only when $c$ is empty on $R_g$. The top slot $c_M$ is not empty on $R_g$, since its sign was written by the top move and nothing was played after it. So $c\ne c_M$, $c$ lies on the stated side, and the longer sequence is legal. Pops preserve both properties.
(c) After entry $i$ the board holds $\sigma_i$ at $c$. Entry $i'$ is legal, so $c$ is empty before it; since no entry between them is at $c$, the labeler erased that sign at some entry between them, which needs a request left of $c$ if $\sigma_i=+$ and right of $c$ if $\sigma_i=-$. By (b), entry $i+1$ lies on the other side, and $i+1<i'$ because $c_{i+1}\ne c$.
(a) Induct over calls. Before a call, $B_g\subseteq R_g$. After step 1, $B_g$ holds no sign that a request at $c$ could erase. A sign of $R_g$ was written by the last move at its cell; if that move is not popped, the sign is on the shortened board, and a popped move wrote a sign that a request at $c$ could erase, which is not on $B_g$. So $B_g$ lies inside the shortened board. (A request at $c$ never pops an entry at $c$, because the loop stops there.) In step 3, either $c$ already holds $\sigma$ on $R_g$, or $\Lambda_g$ erases only signs that a request at $c$ can erase, none of which is on $B_g$, and writes $\sigma$ at $c$. Either way the inclusion holds after step 4.
(f) Counters change only by updates, and only active counters are updated. By (e), a counter of a slot $c'$ with sign $\sigma'$ becomes inactive only on a P-date with $q$ in the cell of another slot of the same game, on the erasing side of $c'$. Lemma~\ref{lem:geometry} with the cell of $c'$ as $I$ and $\Pi=I$ shows that the report of this counter is unclipped and $\sigma'(q-P^{\sigma'})\le-w/3$ on that date. The date is not an R-date, so the condition of step (R) fails for this counter, which is still active before the call; hence its value is at most $1$. It is not updated while it is inactive.
\end{proof}

\subsection{The noise floor}\label{app:floor}

\begin{lemma}\label{lem:martingale}
Let $\xi_1,\xi_2,\dots$ be adapted, each conditionally supported in an interval of length one, and let $S_k=\xi_1+\dots+\xi_k$.
\begin{enumerate}
\item[(V)] If the conditional means are at least $\mu>0$, then $\Prob(S_k\le-x\text{ for some }k)\le e^{-8\mu x}$ for $x>0$.
\item[(A)] If the conditional means are at most $\nu\ge0$, $x>0$ and $m\nu\le x/2$, then $\Prob(\max_{k\le m}S_k\ge x)\le e^{-x^2/(2m)}$.
\end{enumerate}
Both hold for the updates of one counter counted from a fixed date, with $k$ and $m$ counting updates of that counter.
\end{lemma}

\begin{proof}
(V) By Hoeffding's lemma \citep{hoeffding1963}, the conditional expectation of $e^{-\lambda\xi_k}$ is at most $e^{-\lambda\mu+\lambda^2/8}$, which is at most $1$ at $\lambda=8\mu$; so $e^{-8\mu S_k}$ is a nonnegative supermartingale, and Ville's inequality \citep{ville1939} bounds the probability that it ever reaches $e^{8\mu x}$ by $e^{-8\mu x}$. (A) Let $M_k$ be $S_k$ minus the sum of the conditional means. For $k\le m$, $S_k\ge x$ implies $M_k\ge x/2$. By Hoeffding's lemma $e^{\lambda M_k-\lambda^2k/8}$ is a supermartingale, and Ville's inequality at $\lambda=2x/m$ gives $\Prob(\max_{k\le m}M_k\ge x/2)\le e^{-\lambda x/2+\lambda^2m/8}=e^{-x^2/(2m)}$, the maximal Azuma--Hoeffding inequality \citep{azuma1967}. For a counter, which counter a date updates is decided before $y$ is drawn, so a date that does not update it contributes the increment $0$; then $e^{-8\mu S}$, and $e^{\lambda M-\lambda^2V/8}$ with $V$ the number of updates so far, are supermartingales over dates, and the same bounds hold.
\end{proof}

Put
\begin{equation}\label{eq:Jm}
J(w)=\frac{9L}{8w},\qquad m(s)=\Big\lfloor\frac{\theta(s)-1}{3w(s)}\Big\rfloor .
\end{equation}
For a date $t$ let $\kappa_t$ be the counter updated on it (none on an F-date), of width $w$, threshold $\theta$ and stage $\mathrm{st}$, and let $t=u_1<u_2<\cdots$ be its update dates from $t$ on. The failure events are:
\begin{itemize}
\item[$F^1_t$:] the report of $\kappa_t$ is unclipped, its value before $t$ is at most $1$, and the increments at $u_1,u_2,\dots$, taken while the values before these dates stay at most $1$, have some partial sum at most $-J(w)$;
\item[$F^2_t$:] the value of $\kappa_t$ before $t$ is at least $\theta$, and the increments at $u_1,u_2,\dots$, taken while the values before these dates stay at least $\theta$, have some partial sum at least $J(w)$;
\item[$F^3_t$:] the value of $\kappa_t$ before $t$ is at most $1$, and the increments at the first $m(\mathrm{st})$ of the dates $u_1,u_2,\dots$ (at all of them, if there are fewer) have some partial sum at least $\theta-1$.
\end{itemize}
Let $\cE$ be the event that no $F^i_t$ occurs.

\begin{lemma}[good event]\label{lem:good}
If $(\theta(s)-1)\,w(s)\ge2L$ for every stage $s$, then $\Prob(\cE^c)\le3/T^2$ against every adversary.
\end{lemma}

\begin{proof}
Fix a date $t$ and condition on the past and $q_t$; this fixes $\kappa_t$ and its value before $t$. An update applied to a value at most $1$ is a P-update (Lemma~\ref{lem:drift}(1)), so its conditional mean is at least $w/3$ when the report is unclipped, and (V) bounds $\Prob(F^1_t)$ by $e^{-8(w/3)J(w)}=T^{-3}$. An update applied to a value at least $\theta$ is an R-update, with conditional mean at most $-w/3$, and (V) for $-\xi$ gives $T^{-3}$ for $F^2_t$. Every update has conditional mean at most $\nu=3w/2$, and $m(\mathrm{st})\,\nu\le(\theta-1)/2$, so (A) with $x=\theta-1$ bounds $\Prob(F^3_t)$ by $e^{-(\theta-1)^2/(2m)}\le e^{-3w(\theta-1)/2}\le T^{-3}$. Sum over the $T$ dates and the three events.
\end{proof}

\begin{lemma}[noise floor]\label{lem:floor}
On $\cE$, for every counter of width $w$ and threshold $\theta$ at stage $s$:
\begin{enumerate}
\item[(a)] its value is always at least $-J(w)$, and at least $0$ if its report is clipped;
\item[(b)] its value is always at most $\theta+1+J(w)$;
\item[(c)] if its value is at most $1$ before some date $t_0$ and at least $\theta$ after a date $u\ge t_0$, then it is updated on more than $m(s)$ dates of $[t_0,u]$.
\end{enumerate}
\end{lemma}

\begin{proof}
Let $Z_0=0,Z_1,Z_2,\dots$ be its successive values. (a) The clipped case is Lemma~\ref{lem:drift}(2). Otherwise suppose $Z_n<-J(w)$, and let $i_0<n$ be the last index with $Z_{i_0}\ge0$. The update from $Z_{i_0}$ leads to a negative value, so $Z_{i_0}\le1$ by Lemma~\ref{lem:drift}(1), and the later updates up to $n$ start from negative values. So updates $i_0+1,\dots,n$ all start from values at most $1$ and sum to $Z_n-Z_{i_0}<-J(w)$: this is $F^1$ at the date of update $i_0+1$. (b) Suppose $Z_n>\theta+1+J(w)$, and let $i_0<n$ be the last index with $Z_{i_0}<\theta$; then $i_0\le n-2$, because $Z_{i_0+1}<\theta+1$ by Lemma~\ref{lem:drift}(1). Updates $i_0+2,\dots,n$ start from values at least $\theta$ and sum to more than $J(w)$: this is $F^2$ at the date of update $i_0+2$. (c) The value changes on $[t_0,u]$, so the counter is updated there, and its first update in $[t_0,u]$ starts from a value at most $1$. Let $t'$ be the last update date in $[t_0,u]$ that starts from a value at most $1$. From $t'$ through $u$ the increments sum to at least $\theta-1$; since $F^3_{t'}$ fails, this takes more than $m(s)$ updates.
\end{proof}

\subsection{Budgets and saturation}\label{app:budget}

Give every game of stage $1$ the budget $r_g=T$, and every game of a stage $s\ge2$ the budget $r_g=r(s)=\floor{T/(m(s-1)+1)}$.

\begin{lemma}[budget]\label{lem:budget}
On $\cE$, the stack of every game of a stage $s\ge2$ never has more than $r(s)$ entries. Hence $|B_g|\le S(n_g,r(s))$ at all times.
\end{lemma}

\begin{proof}
Fix a time and a game $g$ of stage $s$, with stack $c_1,\dots,c_M$ pushed on dates $t_1<\dots<t_M$. Fix an entry $i$. On date $t_i$ step (P) acted at stage $s$ with $q$ in the cell of $c_i$, so the prerequisite slot of $c_i$ was saturated; let $\kappa_i$ be its active counter then, with sign $\sigma^*$. Its value before $t_i$ is at least $\theta(s-1)$.

\emph{Claim.} There is a date $t'_i$ such that the value of $\kappa_i$ before $t'_i$ is at most $1$, with $t'_i=1$ if no earlier entry is at $c_i$, and $t_{i^-}<t'_i<t_i$ otherwise, where $i^-$ is the last earlier entry at $c_i$. If no earlier entry is at $c_i$, take $t'_i=1$. Otherwise Lemma~\ref{lem:sim}(c) gives entries between $i^-$ and $i$ on both sides of $c_i$, pushed on P-dates in $(t_{i^-},t_i)$ with $q$ in their cells (Lemma~\ref{lem:sim}(d)). Let $t'_i$ be the push date of the one left of $c_i$ if $\sigma^*=+$, and of the one right of $c_i$ if $\sigma^*=-$. Lemma~\ref{lem:geometry}, with $\Pi$ the prerequisite cell, gives $\sigma^*(q-P^{\sigma^*}(\Pi))\le-w_\Pi/3$ on that date, which is a P-date; so step (R) did not apply, and if $\kappa_i$ was active before $t'_i$ its value was at most $1$. If it was inactive, its value was at most $1$ by Lemma~\ref{lem:sim}(f).

Lemma~\ref{lem:floor}(c), applied with $t_0=t'_i$ and $u=t_i-1$, shows that $\kappa_i$ is updated on more than $m(s-1)$ dates of $[t'_i,t_i)$; call this set $U_i$. The sets $U_i$ are disjoint. Entries at different slots of $g$ have different prerequisite slots (at stages up to $H$ the cells are the same intervals; above $H$, indices in one class differ by at least $4$, so the parents differ), so their counters differ, and a date updates one counter. Two entries $i'<i$ at the same slot have $U_{i'}\subseteq[t'_{i'},t_{i'})$ and $U_i\subseteq[t'_i,t_i)$ with $t'_i>t_{i^-}\ge t_{i'}$. So $M\,(m(s-1)+1)\le T$, for each game separately. The second claim follows from Lemma~\ref{lem:sim}(a),(b) and the choice of $\Lambda_g$.
\end{proof}

\begin{lemma}[saturation]\label{lem:saturation}
On $\cE$, at most $T/(m(s)+1)$ slots of stage $s$ are ever saturated.
\end{lemma}

\begin{proof}
A saturated slot has a counter that rose from $0$ to at least $\theta(s)$, which by Lemma~\ref{lem:floor}(c), applied from date $1$, takes more than $m(s)$ updates. Different slots have different counters, and each date updates one counter.
\end{proof}

\subsection{Proof of Theorem~\ref{thm:A}}\label{app:proofA}

The hypothesis of Lemma~\ref{lem:good} holds: at stages up to $H$, $(\theta_s-1)w_0\ge(3NL-1)/N\ge2L$; at stage $H+k$, $(\Theta-1)w_k\ge\Theta w_K-w_K\ge3L-1\ge2L$. Every threshold is at least $3NL\ge12$.

On $\cE$, by Lemmas~\ref{lem:floor}(a),(b) and~\ref{lem:sim}(f), an active counter has $|z|\le\theta+1+J(w)$, an inactive counter that was ever updated has $|z|\le1+J(w)$, and the others are $0$. An active counter has been updated, so
\[
\sum_{\text{counters}}|z_T|\ \le\ \sum_{\text{games }g}\theta_g\,|B_g|\ +\sum_{\text{counters ever updated}}\big(1+J(w)\big).
\]
\emph{Signs.} Stage $1$ contributes at most $4\theta_1\cdot\frac N4=N\theta_1$. For $2\le s\le H$, $m(s-1)+1>(\theta_{s-1}-1)N/3\ge\theta_{s-1}N/4$, so $r(s)<4T/(\theta_{s-1}N)=8T/(\theta_sN)$. For $s=H+k$, $m(s-1)+1>(\Theta-1)/(3w_{k-1})\ge\Theta/(4w_{k-1})$, so $r(s)<4Tw_{k-1}/\Theta=2^{3-k}T/(\Theta N)$. With Lemma~\ref{lem:budget} and (F1), the four games of each stage give the second and third terms of Theorem~\ref{thm:A}.

\emph{Floors at level $0$.} There are $2NH$ counters, each with $1+J(w_0)=1+9LN/8$; the total is at most $2NH+\frac94HN^2L\le3HN^2L$.

\emph{Floors at level $k\ge1$.} A counter of stage $H+k$ is first updated on a P-date, when the prerequisite of its slot is saturated. By Lemma~\ref{lem:saturation} at most $T/(m(H+k-1)+1)<4Tw_{k-1}/\Theta$ slots of stage $H+k-1$ are ever saturated, each with two children with two counters each. So at most $16Tw_{k-1}/\Theta=32Tw_k/\Theta$ counters of level $k$ are ever updated, each with $1+9L/(8w_k)$; the total is at most $32Tw_k/\Theta+36TL/\Theta\le44TL/\Theta$ per level.

\emph{Finest reports.} Write $\rho_T(I)=D_I+M_I$, where $D_I$ and $M_I$ are the sums of $q_t-\midpt(I)$ and of $y_t-q_t$ over the F-dates in $I$. Then $\sum_I|D_I|\le Tw_K/2$. An F-date in $I$ needs the slot of $I$ at stage $H+K$ to be saturated, so on $\cE$ at most $R=T/(m(H+K)+1)<4Tw_K/\Theta$ cells are used. The $M_I$ are sums of martingale differences over disjoint sets of dates, so $\E\sum_IM_I^2\le T/4$, and by Cauchy--Schwarz $\E[\ind_\cE\sum_I|M_I|]\le\sqrt{RT/4}<T\sqrt{w_K/\Theta}$.

\emph{Off $\cE$.} $\CE_T\le T$ always, so this part contributes at most $T\Prob(\cE^c)\le3/T<1$.

Adding up and applying Lemmas~\ref{lem:decomp} and~\ref{lem:announced} proves Theorem~\ref{thm:A}.\hfill\BlackBox

\subsection{Proof of Corollary~\ref{cor:transfer}}\label{app:corollaries}

For small $T$ use $V_T\le T$; let $T$ be large. All three parts use, for $\nu\in\{0,2\}$ and an exponent $e$ fixed below,
\[
\begin{gathered}N=2^{\floor{e\log_2(T/L^{\nu})}},\qquad \Theta=\frac T{N^2},\qquad X=\frac{\Theta}{3NL}=\frac{T}{3N^3L},\\ H=\floor{\log_2X}+1,\qquad K=H-1 .\end{gathered}
\]
In each part $N^3=O(T^{1-\epsilon})$ for some $\epsilon>0$, so $X\ge2$ for large $T$, and $N\ge4$. From $2^{H-1}\le X<2^H$: $3NL\le\theta_1=2^{1-H}\Theta<6NL$, and $\Theta w_K=\theta_1/N\in[3L,6L)$. So Theorem~\ref{thm:A} applies, with $H,K\le\log_2T$. Its terms without $S$ are $N\theta_1<6N^2L$, $3HN^2L\le3N^2L\log_2T$, $44KTL/\Theta=44KN^2L$, $Tw_K/2<3N^2L$ and $T\sqrt{w_K/\Theta}=(T/\Theta)\sqrt{\Theta w_K}<\sqrt{6L}\,N^2$; their sum is $O(N^2L^2)$. Since $T/(\Theta N)=N$, the game of level $k\ge1$ has $2^{k-2}N$ slots and budget at most $2^{3-k}N$, and at level $0$ every budget $\floor{8T/(\theta_jN)}$ is at least $8N>N/4$.

\emph{(a)} Take $\nu=0$, $e=1/(4-d)$. At level $0$, (F1) and the diagonal case of (H2) give $S(N/4,r)\le S(r,r)\le Cr^d$ for $r=\floor{8T/(\theta_jN)}$, so
\[
4\sum_{j=2}^H\theta_jS(\cdot)\le4C\Big(\frac{8T}N\Big)^{d}\sum_{j\le H}\theta_j^{1-d}\le\frac{4C\,8^d}{1-2^{d-1}}\Big(\frac TN\Big)^{d}\Theta^{1-d}=\frac{4C\,8^d}{1-2^{d-1}}\,TN^{d-2}.
\]
At level $k\ge3$ the budget is at most the number of slots, and (H2) gives $S\le C(2N^2)^{d/2}$; at $k=1,2$ the budgets $4N,2N$ exceed the numbers of slots, and $S\le C(4N)^d$. So the finer terms are at most $4^{1+d}CK\,\Theta N^d=4^{1+d}CK\,TN^{d-2}$. Hence $V_T\le c\,(N^2L^2+TN^{d-2}L)$, and with $T^{1/(4-d)}/2<N\le T^{1/(4-d)}$ both terms are $O(T^{2/(4-d)}L^2)$.

\emph{(b)} Take $\nu=2$, $e=1/(4-d)$, so $(T/L^2)^{1/(4-d)}/2<N\le(T/L^2)^{1/(4-d)}$. At level $0$, $S(N/4,r)\le C(N/4)^{\alpha}r^{\beta}$ gives
\[
4\sum_{j=2}^H\theta_jS(\cdot)\le4C\,8^{\beta}N^{\alpha-\beta}T^{\beta}\sum_{j\le H}\theta_j^{1-\beta}\le\frac{4C\,8^{\beta}}{1-2^{-(1-\beta)}}\,N^{\alpha-\beta}T^{\beta}\Theta^{1-\beta}=\frac{4C\,8^{\beta}}{1-2^{-(1-\beta)}}\,TN^{d-2}.
\]
At level $k\ge1$, $S\le C(2^{k-2}N)^{\alpha}(2^{3-k}N)^{\beta}\le C\,8^{\beta}N^{d}2^{-k(\beta-\alpha)}$, and since $\alpha<\beta$ the sum over $k$ converges:
\[
4\Theta\sum_{k\ge1}S(\cdot)\le\frac{4C\,8^{\beta}}{2^{\beta-\alpha}-1}\,\Theta N^{d}=\frac{4C\,8^{\beta}}{2^{\beta-\alpha}-1}\,TN^{d-2}.
\]
So $V_T\le c\,(N^2L^2+TN^{d-2})$, and
\[
N^2L^2\le T^{\frac2{4-d}}L^{2-\frac4{4-d}}=T^{\frac2{4-d}}L^{\frac{4-2d}{4-d}},\qquad TN^{d-2}<2^{2-d}\,T\Big(\frac T{L^2}\Big)^{-\frac{2-d}{4-d}}=2^{2-d}\,T^{\frac2{4-d}}L^{\frac{4-2d}{4-d}}.
\]
For the parameters of Theorem~\ref{thm:DF} the two constants are $1/(1-2^{-(1-\beta)})\approx34.4$ and $1/(2^{\beta-\alpha}-1)\approx1.07$.

\emph{(c)} Now only $S(n,m)\le\min\{m,\,C\max(n,m)^d\}$ is available, by (F1) and (F2). Take $\nu=0$ and $e=(1+d)/(4+2d)$; then $3e<1$, so $X\ge2$ for large $T$. The level-$0$ terms are $O(TN^{d-2})$ as in (a), since (a) used only the diagonal there. The game of level $k$ has at most $2^{3-k}N$ requests, and both its numbers of slots and of requests are at most $2^{k+1}N$, so its value is at most $\min\{2^{3-k}N,\ C(2^{k+1}N)^d\}$. The first sequence decreases geometrically in $k$ and the second increases geometrically, so their minimum sums to at most a constant, depending on $C$ and $d$, times their value where they cross, which is of order $N^{2d/(1+d)}$. So the finer terms are $O(\Theta N^{2d/(1+d)})=O(TN^{-2/(1+d)})$, which dominates $TN^{d-2}$ because $(2-d)(1+d)\ge2$. Hence $V_T\le c\,(N^2L^2+TN^{-2/(1+d)})$, and with $N$ within a factor $2$ of $T^{(1+d)/(4+2d)}$ both terms are $O(T^{(1+d)/(2+d)}L^2)$.\hfill\BlackBox

\section{Proofs for the lower bound}\label{app:lower}
\providecommand{\sg}{\mathrm{sg}}

Throughout, a \emph{block} is a set of consecutive cells, blocks are placed from left to right in the order written, and a pointer for a block is translated into it. A block may be empty, and $S(0,m)=\Ob(0,m)=0$. By (F3) we may assume full erasure, so a request at cell $j$ erases the pluses right of $j$ and the minuses left of $j$. For an oblivious pointer $G$ we write $P^{\mathrm R}_i=\Prob(k_j>k_i\ \forall j>i\mid H_i)$ and $P^{\mathrm L}_i=\Prob(k_j<k_i\ \forall j>i\mid H_i)$, so that $\eps_i=\min\{P^{\mathrm R}_i,P^{\mathrm L}_i\}$. For a sequence $h=(h_1,\dots,h_i)$ of distinct cells, $r_G(h)$ and $l_G(h)$ are the probabilities of the events $\{N\ge i,\ H_i=h,\ k_j>h_i\ \forall j>i\}$ and $\{N\ge i,\ H_i=h,\ k_j<h_i\ \forall j>i\}$. The count of $G$ is then $\mathrm{count}(G)=\E\sum_i\eps_i=\sum_h\min\{r_G(h),l_G(h)\}$, a function of the law of $(k_1,\dots,k_N)$ alone.

\subsection{Composition rules}\label{app:oblivious-rules}

\begin{lemma}\label{lem:O-le-S}
Let $G$ be an oblivious pointer on $n$ cells with budget $m$. Against every labeler, the expected number of signs on the board at the end is at least $\E\sum_i\eps_i$. Hence $\Ob(n,m)\le S(n,m)$.
\end{lemma}

\begin{proof}
The cells of $G$ are distinct, so every requested cell is empty and $G$ is a legal randomized pointer. A request erases only signs whose safe side it is not on, so the sign written at request $i$ stays on the board if all later requests lie on its safe side. Fix a deterministic labeler; it sees $H_i$ and writes a sign that is a function of $H_i$. If it writes $+$, the conditional probability given $H_i$ that all later requests lie right of $k_i$ is $P^{\mathrm R}_i\ge\eps_i$, and likewise for $-$ with $P^{\mathrm L}_i$. Summing over $i$ (the event $\{i\le N\}$ is known at request $i$) gives the first claim; randomized labelers are mixtures of deterministic ones. The game has perfect information, so some pure labeler keeps the payoff at most $S(n,m)$ against every pointer, randomized or not; against it, $\E\sum_i\eps_i\le S(n,m)$.
\end{proof}

\begin{lemma}[majority composition]\label{lem:majority-rule}
For all $n_M,n_W,m_1,m_2\ge0$, $S(n_M+2n_W,m_1+m_2)\ge\ceil{S(n_M,m_1)/2}+S(n_W,m_2)$ and $\Ob(n_M+2n_W,m_1+m_2)\ge\frac12\Ob(n_M,m_1)+\Ob(n_W,m_2)$. Consequently $\Ob$ and $S$ satisfy the rule $(\frac12,\xi_1,\theta_1),(1,\xi_2,\theta_2)$ whenever $\xi_1+2\xi_2=1$ and $\theta_1+\theta_2=1$.
\end{lemma}

\begin{proof}
Use the layout $W^-\,|\,M\,|\,W^+$ with $n_W,n_M,n_W$ cells. The adaptive pointer plays an optimal pointer on $M$ with $m_1$ requests; if at least half of the signs of $M$ are pluses it plays an optimal pointer on $W^+$ with $m_2$ requests, and otherwise on $W^-$. These requests lie on the safe side of the majority signs of $M$. For $\Ob$, take oblivious pointers $G_M,G_W$ with counts within $\delta$ of $\Ob(n_M,m_1)$ and $\Ob(n_W,m_2)$; play $G_M$, then flip a fresh fair coin and play $G_W$ in $W^+$ or in $W^-$. For a request $i$ of $G_M$, $H_i$ is a history of $G_M$, and the coin and the run of $G_W$ are independent of the run of $G_M$, so $P^{\mathrm R}_i(G)\ge\frac12P^{\mathrm R}_i(G_M)$ and $P^{\mathrm L}_i(G)\ge\frac12P^{\mathrm L}_i(G_M)$, hence $\eps_i(G)\ge\frac12\eps_i(G_M)$. For a request in $W^\pm$, $H_i$ shows the side and every later request lies in the same block, so $\eps_i(G)$ is the preservation probability of that request in $G_W$. So the count of $G$ is at least $\frac12\Ob(n_M,m_1)+\Ob(n_W,m_2)-2\delta$. For the rule, put $n_M=\floor{\xi_1n}$, $n_W=\floor{\xi_2n}$, $m_j=\floor{\theta_jm}$ and use monotonicity.
\end{proof}

In the insurance rule the layout is $W^-\,|\,A^-\,|\,C^-\,|\,B^-\,|\,M\,|\,B^+\,|\,C^+\,|\,A^+\,|\,W^+$. The block $M$ has $n_M$ cells, each of $\bullet^-$ and $\bullet^+$ has $n_\bullet$ cells for $\bullet\in\{A,B,C,W\}$, and each side has $n_h=n_A+n_B+n_C+n_W$ cells; the left side is $W^-\cup A^-\cup C^-\cup B^-$ and the right side is $B^+\cup C^+\cup A^+\cup W^+$. The budgets satisfy $m\ge m_M+m_A+m_B+m_C$, and we put $r_A=m-m_M-m_A$, $r_{AB}=r_A-m_B$ and $r_{ABC}=r_{AB}-m_C$.

\begin{lemma}[insurance, adaptive form]\label{lem:Y-adaptive}
Put $s_\bullet=S(n_\bullet,m_\bullet)$ for $\bullet\in\{M,A,B,C\}$. For all integers $z_M,z_A,z_B,z_C,z'_A,z'_B,z'_C$, the value $S(n_M+2n_h,m)$ is at least the minimum of the four numbers
\[
\begin{gathered}
z_M+z_A+S(n_W,r_A),\qquad s_A-z_A+1+z_B+S(n_h,r_{AB}),\\
z_M+s_B-z_B+1+z_C+S(n_W,r_{ABC}),\qquad s_A-z_A+s_C-z_C+2+S(n_h,r_{ABC})
\end{gathered}
\]
and of the four numbers obtained from these by replacing $z_M$ with $s_M-z_M+1$ and $z_A,z_B,z_C$ with $z'_A,z'_B,z'_C$.
\end{lemma}

\begin{proof}
Play an optimal pointer on $M$; it ends with $x$ pluses and $y$ minuses, $x+y\ge s_M$. Suppose that $x\ge z_M$. Play $A^+$, whose requests lie right of $M$ and keep the pluses of $M$; it ends with $x_A$ pluses and $y_A$ minuses. If $x_A\ge z_A$, play $W^+$ with all remaining requests; it lies right of $M$ and $A^+$, so their pluses stay: first number. Otherwise $y_A\ge s_A-z_A+1$; play $B^+$, which lies right of $M$ and left of $A^+$, so the pluses of $M$ and the minuses of $A^+$ stay. If $B^+$ ends with at least $z_B$ minuses, play an optimal pointer with all remaining requests on the left side, which is empty because no block left of $M$ has been played; it lies left of $B^+$ and $A^+$, so their minuses stay: second number. Otherwise $B^+$ has at least $s_B-z_B+1$ pluses; play $C^+$, which lies right of $M$ and $B^+$ and left of $A^+$, so the pluses of $M$ and $B^+$ and the minuses of $A^+$ stay. If $C^+$ ends with at least $z_C$ pluses, play $W^+$, and the pluses of $M$, $B^+$ and $C^+$ stay: third number. Otherwise $C^+$ has at least $s_C-z_C+1$ minuses; play the left side, and the minuses of $C^+$ and $A^+$ stay: fourth number. If $x\le z_M-1$, then $y\ge s_M-z_M+1$, and the pointer plays the mirror image with the thresholds $z'_A,z'_B,z'_C$: the blocks $A^-,B^-,C^-$ keep minuses where $A^+,B^+,C^+$ kept pluses, and conversely, and the right side takes the place of the left side; this gives the other four numbers. Every block is empty when its play starts, every line uses at most $m$ requests, and the argument does not use the size or sign of the thresholds.
\end{proof}

\begin{corollary}[linear form]\label{cor:Y-linear}
In the setting of Lemma~\ref{lem:Y-adaptive},
\[
\begin{split}
10\,S(n_M+2n_h,m)\ge{}&3s_M+4s_A+2s_B+2s_C\\
&+4S(n_W,r_A)+2S(n_W,r_{ABC})+2S(n_h,r_{AB})+2S(n_h,r_{ABC}).
\end{split}
\]
\end{corollary}

\begin{proof}
Replace the seven thresholds by real numbers and drop the added constants $1$ and $2$; write $E_1,\dots,E_8$ for the resulting affine functions, in the order of Lemma~\ref{lem:Y-adaptive}. If $\sum_ip_iE_i$ contains no threshold, then the coefficients of $z_B$, $z_C$ and $z_A$ give $p_2=p_3$, $p_3=p_4$ and $p_1=p_2+p_4$, the primed thresholds give the same relations among $p_5,\dots,p_8$, and $z_M$ gives $p_1+p_3=p_5+p_7$; so $p$ is a multiple of $w=(2,1,1,1,2,1,1,1)$. Hence the linear system $E_1=\dots=E_8=V$, in the seven thresholds and $V$, is nonsingular: a vector that annihilates its matrix is such a $p$ with $\sum_ip_i=0$, hence $0$. At its solution $10V=\sum_iw_iE_i$, which is the displayed sum. Rounding each threshold up makes every number of Lemma~\ref{lem:Y-adaptive} at least the corresponding $E_i$, so $S(n_M+2n_h,m)\ge V$.
\end{proof}

\paragraph{Typed pointers.} A \emph{typed pointer} on $n$ cells with budget $m$ is a pair $\mathbb G=(G_R,G_L)$ of oblivious pointers on these cells with budget $m$, its \emph{modes}. Its value at weights $x,y\ge0$ is
\[
\Ty(\mathbb G;x,y)=\sum_h\min\big\{x\,r_{G_R}(h),\ y\,l_{G_L}(h)\big\},
\]
and $\Ty_{n,m}(x,y)$ is the supremum of $\Ty(\mathbb G;x,y)$ over typed pointers on $n$ cells with budget $m$; $\Ty_{n,0}=\Ty_{0,m}=0$. In mode R only the pluses of the block will count, and in mode L only its minuses; the labeler sees the requests, not the mode.

\begin{lemma}\label{lem:typed}
\textup{(Ty1)} $\Ty_{n,m}(x,y)$ is nondecreasing in $n$, $m$, $x$ and $y$, $1$-homogeneous in $(x,y)$, and symmetric: $\Ty_{n,m}(x,y)=\Ty_{n,m}(y,x)$. \textup{(Ty2)} $\Ty_{n,m}(x,y)\ge\min\{x,y\}$ for $n,m\ge1$. \textup{(Ty3)} $\Ob(n,m)\ge\Ty_{n,m}(\frac12,\frac12)$.
\end{lemma}

\begin{proof}
(Ty1) A pointer may ignore cells and requests. For the symmetry, reflect the board and exchange the modes: later requests lie right of the reflection of a cell exactly when the original ones lie left of the cell, so the reflections $(\bar G_L,\bar G_R)$ have at $(x,y)$ the value of $(G_R,G_L)$ at $(y,x)$. (Ty2) Let both modes request one cell and stop; the only history has $r=l=1$. (Ty3) Let $G$ play $G_R$ or $G_L$ according to a fair coin. Then $r_G(h)\ge\frac12r_{G_R}(h)$ and $l_G(h)\ge\frac12l_{G_L}(h)$, so the count of $G$ is at least $\Ty((G_R,G_L);\frac12,\frac12)$.
\end{proof}

\paragraph{Line trees.} A \emph{line tree} on $(n,m)$ is a finite rooted tree whose internal nodes are \emph{blocks}. A block $b$ is a set of $n_b$ consecutive cells among the $n$ cells, with a budget $m_b$, and has two outgoing edges, labelled X and Y, each leading to a block or to a leaf; a leaf at the end of an X-edge is an \emph{x-leaf}, and one at the end of a Y-edge a \emph{y-leaf}. A path from the root to a leaf is a \emph{line}. We require:
\begin{itemize}
\item[(L1)] the blocks of each line are pairwise disjoint, and their budgets add up to at most $m$;
\item[(L2)] each x-leaf carries a set of blocks of its line, each of which the line leaves along its X-edge and which lies left of every later block of the line; each y-leaf carries a set of blocks of its line, each of which the line leaves along its Y-edge and which lies right of every later block of the line.
\end{itemize}
We write $b\in S$ if the leaf $S$ carries $b$. For probability distributions $\varphi$ on the x-leaves and $\psi$ on the y-leaves put $\varphi(b)=\sum_{\text{x-leaves }S\ni b}\varphi_S$ and $\psi(b)=\sum_{\text{y-leaves }S\ni b}\psi_S$.

\begin{theorem}[hidden modes]\label{thm:hidden}
Take a line tree on $(n,m)$, a typed pointer $\mathbb G^b=(G^b_R,G^b_L)$ on the cells of each block $b$ with budget $m_b$, and distributions $\varphi,\psi$ as above. Let $G_R$ draw an x-leaf from $\varphi$ and walk its line, running at each block $b$ of the line $G^b_R$ if the line leaves $b$ along its X-edge and $G^b_L$ if along its Y-edge, with fresh coins; let $G_L$ do the same with a y-leaf drawn from $\psi$. Then $(G_R,G_L)$ is a typed pointer on $n$ cells with budget $m$, and for all $x,y\ge0$
\[
\Ty\big((G_R,G_L);x,y\big)\ \ge\ \sum_b\Ty\big(\mathbb G^b;x\varphi(b),y\psi(b)\big).
\]
Hence $\Ty_{n,m}(x,y)\ge\sum_b\Ty_{n_b,m_b}(x\varphi(b),y\psi(b))$.
\end{theorem}

\begin{proof}
By (L1), $G_R$ and $G_L$ are oblivious pointers on the $n$ cells with budget $m$. Two facts. (i) If an x-leaf $S$ carries $b$, then on the line of $S$ the block $b$ is run in mode R, and every later block of the line lies right of $b$; if a y-leaf carries $b$, then $b$ is run in mode L on its line and every later block lies left of $b$. (ii) All lines through $b$ share the path from the root to $b$, with the same edges, so before $b$ they run the same blocks in the same modes, whichever leaf was drawn, in $G_R$ as in $G_L$.

Fix a history $h$. For a block $b$ and a split $h=(g,h')$ with $h'$ nonempty and inside the cells of $b$, let $\Pi_b(g)$ be the probability that the blocks before $b$ on the path to $b$, run in the modes of that path, make exactly the requests $g$. By (i), (ii) and the independence of the coins, the event that the leaf drawn is an x-leaf $S\ni b$, the blocks before $b$ make the requests $g$, the block $b$ starts with the requests $h'$, and its later requests lie right of the last cell of $h'$, has probability $\varphi_S\,\Pi_b(g)\,r_{G^b_R}(h')$; on this event $G_R$ starts with $h$ and makes every later request right of the last cell of $h$. These events are disjoint for different $(b,g,h',S)$: different $S$ are different draws of the leaf, and on the line of one $S$ the blocks are disjoint by (L1), so the block that holds the last cell of $h$ is determined, $h'$ is the part of $h$ in its cells, and $g$ is the rest. Summing over the x-leaves $S\ni b$, and in the same way for $G_L$,
\[
r_{G_R}(h)\ge\sum_{(b,g,h')}\varphi(b)\,\Pi_b(g)\,r_{G^b_R}(h'),\qquad l_{G_L}(h)\ge\sum_{(b,g,h')}\psi(b)\,\Pi_b(g)\,l_{G^b_L}(h'),
\]
where both sums run over the same set of triples, all blocks $b$ and all splits $h=(g,h')$ with $h'$ nonempty in the cells of $b$, with the same factor $\Pi_b(g)$ by (ii). (Blocks on different lines may both have a split of the same $h$; the labeler cannot tell them apart, and the next step absorbs this.) Since $\min\{\sum_kA_k,\sum_kB_k\}\ge\sum_k\min\{A_k,B_k\}$, summing over $h$ gives
\begin{align*}
\Ty\big((G_R,G_L);x,y\big)&\ge\sum_b\sum_g\Pi_b(g)\sum_{h'}\min\big\{x\varphi(b)\,r_{G^b_R}(h'),\ y\psi(b)\,l_{G^b_L}(h')\big\}\\
&=\sum_b\Ty\big(\mathbb G^b;x\varphi(b),y\psi(b)\big),
\end{align*}
because $(h,b,g,h')\mapsto(b,g,h')$ is a bijection onto all such triples and $\sum_g\Pi_b(g)=1$. Taking suprema over the $\mathbb G^b$ gives the last claim.
\end{proof}

The modes on a line are the outcomes that an adaptive pointer would have had to observe to follow it. A block that no leaf of a line carries is still played on that line, in the mode of the line, so that it gives nothing away. If $G^b_R=G^b_L$ for every block, then $G_R$ and $G_L$ draw a line and play it with independent coins.

\paragraph{Two line trees.} The \emph{majority tree} has the layout $W^-\,|\,M\,|\,W^+$ and the budgets $m_1$ on $M$ and $m_2$ on $W^\pm$ of Lemma~\ref{lem:majority-rule}; its root is $M$, whose X-edge leads to $W^+$ and whose Y-edge leads to $W^-$, and its four leaves carry $\{M,W^+\}$ and $\{W^-\}$ (the x-leaves after $W^+$ and $W^-$) and $\{W^+\}$ and $\{M,W^-\}$ (the y-leaves). The \emph{insurance tree} has the layout, block sizes and budgets of Lemma~\ref{lem:Y-adaptive}, and fifteen blocks: $M$, $A^\pm$, $B^\pm$, $C^\pm$ and the final blocks $F^\pm_1,\dots,F^\pm_4$, where $F^+_1$ and $F^+_3$ are $W^+$ with budgets $r_A$ and $r_{ABC}$, $F^+_2$ and $F^+_4$ are the left side with budgets $r_{AB}$ and $r_{ABC}$, and $F^-_i$ is the mirror image of $F^+_i$. The X-edge of $M$ leads to $A^+$; the X- and Y-edges of $A^+$ lead to $F^+_1$ and $B^+$, those of $B^+$ to $C^+$ and $F^+_2$, and those of $C^+$ to $F^+_3$ and $F^+_4$. The Y-edge of $M$ leads to the mirror image, with $A^-,B^-,C^-,F^-_i$ and with X and Y exchanged. Each final block has two leaves, and after the X-edge of $M$ they carry
\begin{center}\small\renewcommand{\arraystretch}{1.2}
\begin{tabular}{llll}
\toprule
final block & edges before it & x-leaf & y-leaf\\
\midrule
$F^+_1$ & $M$:X, $A^+$:X & $\{M,A^+,F^+_1\}$ & $\{F^+_1\}$\\
$F^+_2$ & $M$:X, $A^+$:Y, $B^+$:Y & $\{F^+_2\}$ & $\{A^+,B^+,F^+_2\}$\\
$F^+_3$ & $M$:X, $A^+$:Y, $B^+$:X, $C^+$:X & $\{M,B^+,C^+,F^+_3\}$ & $\{F^+_3\}$\\
$F^+_4$ & $M$:X, $A^+$:Y, $B^+$:X, $C^+$:Y & $\{F^+_4\}$ & $\{A^+,C^+,F^+_4\}$\\
\bottomrule
\end{tabular}
\end{center}
and after the Y-edge of $M$ the mirror images: exchange $+$ and $-$, X and Y, and the two columns of sets.

\begin{lemma}\label{lem:trees}
The majority tree is a line tree on $(n_M+2n_W,m_1+m_2)$, and the insurance tree is a line tree on $(n_M+2n_h,m)$.
\end{lemma}

\begin{proof}
(L1): the blocks of each line are disjoint; the budgets of a line add up to $m_1+m_2$ for majority, and to $m$ for insurance (for instance $m_M+m_A+m_B+r_{AB}=m$ on the line through $F^+_2$). (L2) for majority: $W^+$ lies right of $M$, and $W^-$ left of it. For insurance, after the X-edge of $M$: on the line through $F^+_1$, $A^+$ and $W^+$ lie right of $M$, and $W^+$ right of $A^+$; on the line through $F^+_2$, $B^+$ and the left side lie left of $A^+$, and the left side left of $B^+$; on the line through $F^+_3$, $A^+$, $B^+$, $C^+$ and $W^+$ lie right of $M$, $C^+$ and $W^+$ right of $B^+$, and $W^+$ right of $C^+$; on the line through $F^+_4$, $B^+$, $C^+$ and the left side lie left of $A^+$, and the left side left of $C^+$. The table lists the edge by which the line leaves each carried block, and after the Y-edge of $M$ everything is mirrored.
\end{proof}

\begin{lemma}[insurance, oblivious form]\label{lem:Y-oblivious}
For $\bullet\in\{M,A,B,C\}$ let $G_\bullet$ be an oblivious pointer on $n_\bullet$ cells with budget $m_\bullet$. Let $G_{W1}$ and $G_{W3}$ be oblivious pointers on $n_W$ cells with budgets $r_A$ and $r_{ABC}$, and $G_{h2}$ and $G_{h4}$ oblivious pointers on $n_h$ cells with budgets $r_{AB}$ and $r_{ABC}$. The pointer $G$ plays $G_M$ in $M$ and flips a fair coin for a side. On the right it plays $G_A$ in $A^+$; then with probability $\frac25$ it plays $G_{W1}$ in $W^+$ and stops, and otherwise it plays $G_B$ in $B^+$; then with probability $\frac13$ it plays $G_{h2}$ on the left side and stops, and otherwise it plays $G_C$ in $C^+$; then it plays $G_{W3}$ in $W^+$ or $G_{h4}$ on the left side with probability $\frac12$ each. On the left it plays the mirror image, with the same sub-pointers translated into $A^-,B^-,C^-,W^-$ and the right side. All coins are fresh. Then $G$ is an oblivious pointer on $n_M+2n_h$ cells with budget $m$, and its count is at least
\[
\tfrac3{10}c_M+\tfrac25c_A+\tfrac15c_B+\tfrac15c_C+\tfrac25c_{W1}+\tfrac15c_{W3}+\tfrac15c_{h2}+\tfrac15c_{h4},
\]
where $c_\bullet$ is the count of $G_\bullet$.
\end{lemma}

\begin{proof}
On each side the four lines play, after $M$ and $A^\pm$, the final block $F^\pm_1$; $B^\pm$ and $F^\pm_2$; $B^\pm$, $C^\pm$ and $F^\pm_3$; and $B^\pm$, $C^\pm$ and $F^\pm_4$; their probabilities are $\frac15,\frac1{10},\frac1{10},\frac1{10}$. In the insurance tree (Lemma~\ref{lem:trees}) give both leaves of each final block the probability of the line of $G$ that ends with this block, and let $\mathbb G^b=(G_b,G_b)$, where $G_b$ is the sub-pointer that $G$ plays in $b$. Then the pointers $G_R$ and $G_L$ of Theorem~\ref{thm:hidden} both have the law of $G$, since each draws a line with the law of the line of $G$ and plays its sub-pointers with fresh coins. The count depends only on this law, so by Theorem~\ref{thm:hidden}
\[
\mathrm{count}(G)=\Ty\big((G_R,G_L);1,1\big)\ \ge\ \sum_b\Ty\big(\mathbb G^b;\varphi(b),\psi(b)\big)\ \ge\ \sum_b\min\{\varphi(b),\psi(b)\}\,c_b ,
\]
with $c_b$ the count of $G_b$. From the table, $\varphi(M)=\psi(M)=\frac15+\frac1{10}$, $\varphi(A^+)=\frac15$, $\psi(A^+)=\frac1{10}+\frac1{10}$, $\varphi(B^+)=\psi(B^+)=\varphi(C^+)=\psi(C^+)=\frac1{10}$, and $\varphi=\psi$ is the probability of its line for each final block; the left side is symmetric. Adding the two sides gives the coefficients.
\end{proof}

The count depends only on the law of the requests, so it does not matter whether the coins of $G$ are flipped in advance or when they are needed. The gain over counts in Appendix~\ref{app:modes} comes from playing the blocks of the same trees in different modes on different lines.

\begin{proof}\textbf{of Lemma~\ref{lem:insurance}}
Take $n_\bullet=\floor{\xi_\bullet n}$ and $m_\bullet=\floor{\theta_\bullet m}$ for $\bullet\in\{M,A,B,C\}$, $n_h=\floor{hn}$ and $n_W=n_h-n_A-n_B-n_C$. Then $n_W\ge\floor{\xi_Wn}$, since $hn=(\xi_A+\xi_B+\xi_C+\xi_W)n$, and $n_M+2n_h\le n$; moreover $r_A\ge\floor{R_Am}$, $r_{AB}\ge\floor{R_{AB}m}$ and $r_{ABC}\ge\floor{R_{ABC}m}$. For $S$ use Corollary~\ref{cor:Y-linear} and (F1). For $\Ob$ use Lemma~\ref{lem:Y-oblivious} with sub-pointers whose counts are within $\delta$ of the corresponding values of $\Ob$, let $\delta\to0$, and use the monotonicity of $\Ob$.
\end{proof}

\subsection{The frontier principle}\label{app:frontier}

Let $\cR$ be as in Theorem~\ref{thm:frontier} and let $\cP$ be the set of admissible pairs. (a) $\cP$ is open, since each value is continuous. (b) Each value is a positive combination of exponentials of linear functions of $\pi$, hence convex, so $\cP^c=\bigcap_{\text{rules}}\{\val\le1\}$ is closed and convex. (c) Each value is nonincreasing in $\lambda'$ and in $\mu'$, since $\xi_j,\theta_j\le1$, so $\cP^c$ is an upper set. (d) $\cP^c$ lies in the quadrant $\lambda',\mu'\ge0$, by the halvings. (e) $(1,0),(0,1)\in\cP^c$ by hypothesis. By (d) and (e), $0\le\beta(a)\le\min\{a,1\}$; as an infimum of affine functions of $a$, $\beta$ is concave, hence continuous on $(0,\infty)$.

\begin{proof}\textbf{of Theorem~\ref{thm:frontier}}
\emph{Potential.} Fix $b_2$ with $b_1<b_2<\beta(a_1)$, and by continuity choose $0<\rho<a_1/2$ with $\beta>b_2$ on $I=[a_1-\rho,a_1+\rho]$. Put $K=b_2/\rho^2$, $\tilde b(a)=b_2-K(a-a_1)^2$, and $F(n,m)=c\,n^{\tilde b(a)}$ with $a=\ln m/\ln n$ for $n\ge2$, $m\ge1$, and $F(1,m)=c$. Then $\tilde b\le0$ outside the interior of $I$, and $\tilde b\le b_2$.

\emph{Tangent pairs.} For $a\in I$ let $\mu'(a)=\tilde b'(a)$ and $\lambda'(a)=\tilde b(a)-a\tilde b'(a)$, so that $\lambda'(a)+a\mu'(a)=\tilde b(a)<\beta(a)$. By the definition of $\beta$, $\pi(a)=(\lambda'(a),\mu'(a))\notin\cP^c$, so $\pi(a)$ is admissible.

\emph{Uniformity.} For each $a\in I$ some rule has $\val(\pi(a))>1$, and by continuity the same rule has $\val(\pi(a'))>1$ for $a'$ near $a$. By compactness finitely many rules suffice, and there is $\eta>0$ such that each $a\in I$ has one of them, the rule \emph{chosen for} $a$, with $\val(\pi(a))\ge1+\eta$. Let $\xi_{\min},\theta_{\min}>0$ be the smallest fractions in these rules and $\bar\lambda$ a bound for $|\lambda'|$ and $|\mu'|$ on $I$.

\emph{An identity.} Since $\tilde b$ is quadratic, $\tilde b(a')=\lambda'(a)+\mu'(a)a'-K(a'-a)^2$ for all $a'$. Hence, if $(n,m)$ has shape $a\in I$, so that $\ln m=a\ln n$, and $n'\ge2$, $m'\ge1$, then
\[
\ln F(n',m')-\ln F(n,m)=\lambda'\ln\tfrac{n'}{n}+\mu'\ln\tfrac{m'}{m}-K\,\frac{\big(\ln\frac{m'}{m}-a\ln\frac{n'}{n}\big)^2}{\ln n'} .
\]

\emph{Claim: $X(n,m)\ge F(n,m)$ for all $n,m\ge1$, if $n_0$ is large and $c=1/n_0$.} Induction on $n+m$. If $n=1$, or the shape of $(n,m)$ is not in the interior of $I$, then $F(n,m)\le c\le1\le X(n,m)$. If $n<n_0$, then $F(n,m)\le c\,n_0^{b_2}\le1$ because $b_2<1$. Otherwise $n\ge n_0$, the shape $a$ lies in the interior of $I$, and $m=n^a\ge n^{a_1/2}$. Take the rule chosen for $a$, with blocks $n_j=\floor{\xi_jn}$ and $m_j=\floor{\theta_jm}$. For $n_0$ large, $n_j\ge2$, $m_j\ge1$, $n_j/n\ge\xi_j(1-1/(\xi_{\min}n))$ and $m_j/m\ge\theta_j(1-1/(\theta_{\min}m))$. As $(\xi_j,\theta_j)\ne(1,1)$, $n_j+m_j<n+m$, so $X(n_j,m_j)\ge F(n_j,m_j)$ by induction. In the identity, the numerator of the last term is at most $D^2$ with $D=(1+2a_1)(2+|\ln\theta_{\min}|+|\ln\xi_{\min}|)$, and $\ln n_j\ge\ln(\xi_{\min}n)-1$. Therefore $F(n_j,m_j)\ge F(n,m)\,\xi_j^{\lambda'}\theta_j^{\mu'}e^{-\eps(n)}$ with
\[
\eps(n)=\bar\lambda\Big(\frac{2}{\xi_{\min}n}+\frac{2}{\theta_{\min}n^{a_1/2}}\Big)+\frac{KD^2}{\ln(\xi_{\min}n)-1}\ \longrightarrow\ 0 .
\]
By the rule, $X(n,m)\ge\sum_jc_jF(n_j,m_j)\ge F(n,m)\,e^{-\eps(n)}\val(\pi(a))\ge F(n,m)\,e^{-\eps(n)}(1+\eta)\ge F(n,m)$, once $n_0$ is so large that $e^{\eps(n)}\le1+\eta$ for $n\ge n_0$.

\emph{End.} For $m\ge n^{a_1}$ let $m_0=\ceil{n^{a_1}}\le m$. Its shape $a$ satisfies $0\le a-a_1\le n^{-a_1}/\ln n$, so $\tilde b(a)\ln n\ge b_2\ln n-Kn^{-2a_1}/\ln n\ge b_1\ln n$ for large $n$, and $X(n,m)\ge X(n,m_0)\ge F(n,m_0)\ge c\,n^{b_1}$. A smaller $c$ covers the remaining $n$, since $X\ge1$.
\end{proof}

\begin{proof}\textbf{of Corollary~\ref{cor:admissible}}
The point $\pi_1=(2f-1,f)$ is not in the closed convex set $\cP^c$, so some $w=(w_1,w_2)\ne0$ has $w\cdot\pi_1<\inf_{\pi\in\cP^c}w\cdot\pi$. As $\cP^c$ is an upper set, $w_1,w_2\ge0$. If $w_1=0$, then $f<\mu'$ on $\cP^c$, which fails at $(1,0)$; if $w_2=0$, then $2f-1<\lambda'$ on $\cP^c$, which fails at $(0,1)$. So $a=w_2/w_1\in(0,\infty)$ and $(2f-1)+af<\beta(a)$. By continuity of $\beta$ choose $a_1<a$ with $(2f-1)+af<\beta(a_1)$, take $b$ strictly between the two, and apply Theorem~\ref{thm:frontier} with $(a_1,b)$: for large $n$, $\floor{n^a}\ge n^{a_1}$, so $X(n,\floor{n^a})\ge c\,n^b$, and a smaller $c$ covers the other $n$. Finally $b+1>2f+af=f(a+2)$.
\end{proof}

\paragraph{Majority composition alone.} At $\pi=(2f-1,f)$ with $\frac12<f<\frac23$ both halvings have value below $1$. For majority composition write $\xi_1=x$ and $2\xi_2=1-x$. With $\nu=1-\lambda'-\mu'=2-3f>0$, H\"older's inequality gives
\[
\tfrac12x^{\lambda'}\theta_1^{\mu'}+2^{-\lambda'}(1-x)^{\lambda'}\theta_2^{\mu'}\le\big(2^{-1/\nu}+2^{-\lambda'/\nu}\big)^{\nu},
\]
with equality for suitable $x$ and $\theta_1$. So $(2f-1,f)$ is admissible for these rules exactly when $2^{-1/\nu}+2^{-(2f-1)/\nu}>1$, that is, for $f<0.5438957\ldots$.

\subsection{The certificate for Lemma~\ref{lem:N}}\label{app:N}

The thirteen powers, rounded to six decimals, are:
\begin{center}\small
\begin{tabular}{lccccccc}
\toprule
$x$ & $0.0343$ & $0.0714$ & $0.0349$ & $0.0942$ & $0.8943$ & $0.8594$ & $0.7652$\\
$x^{0.5477}$ & $0.157681$ & $0.235597$ & $0.159186$ & $0.274213$ & $0.940648$ & $0.920362$ & $0.863661$\\
\midrule
$x$ & $0.0343$ & $0.0544$ & $0.0164$ & $0.0299$ & $0.38215$ & $0.48285$ & \\
$x^{0.0954}$ & $0.724882$ & $0.757489$ & $0.675610$ & $0.715450$ & $0.912316$ & $0.932901$ & \\
\bottomrule
\end{tabular}
\end{center}
The six terms of \eqref{eq:N} are
\begin{center}\small
\begin{tabular}{rll}
$3\xi_M^{\lambda'}\theta_M^{\mu'}$ & $=3(0.724882)(0.157681)$ & $=0.342900$\\
$4\xi_A^{\lambda'}\theta_A^{\mu'}$ & $=4(0.757489)(0.235597)$ & $=0.713849$\\
$2\xi_B^{\lambda'}\theta_B^{\mu'}$ & $=2(0.675610)(0.159186)$ & $=0.215095$\\
$2\xi_C^{\lambda'}\theta_C^{\mu'}$ & $=2(0.715450)(0.274213)$ & $=0.392371$\\
$\xi_W^{\lambda'}(4R_A^{\mu'}+2R_{ABC}^{\mu'})$ & $=(0.912316)(4\cdot0.940648+2\cdot0.863661)$ & $=5.008536$\\
$2h^{\lambda'}(R_{AB}^{\mu'}+R_{ABC}^{\mu'})$ & $=2(0.932901)(0.920362+0.863661)$ & $=3.328634$\\
\end{tabular}
\end{center}
with sum $10.001385$. Each power is off by less than $5\cdot10^{-7}$, and the sum of the absolute partial derivatives of the left side of \eqref{eq:N} with respect to the thirteen powers is less than $29$, so the powers contribute an error below $1.5\cdot10^{-5}$; rounding the six products adds less than $3\cdot10^{-6}$. Hence the left side exceeds $10.00136>10$. Two independent evaluations in interval arithmetic give enclosures with lower end $10.0013900$.

\paragraph{Estimates.} Optimizing the fractions numerically, the insurance rule reaches $f\approx0.54774$; with one insurance block on each side instead of three it reaches $f\approx0.54729$, and with insurance on one side only (layout $W^-|M|B|A|W^+$) $f\approx0.54516$. These are estimates and are not used.

\subsection{Hidden modes: proof of Theorem~\ref{thm:modes}}\label{app:modes}

Fix $\omega\in(0,1]$ and put $U=1/(2\omega)$. For $L>0$ and $x,y>0$ with $u=\ln(x/y)$ let
\[
J_L(x,y)=\begin{cases}2L\sqrt{xy}\,e^{-\omega u^2/2}&\text{if }|u|\le U,\\ 2L\,e^{1/(8\omega)}\min\{x,y\}&\text{if }|u|>U,\end{cases}
\]
and $J_L(x,y)=0$ if $x=0$ or $y=0$. Set $J_0\equiv0$.

\begin{lemma}\label{lem:J}
\textup{(J1)} $J_L$ is continuous and symmetric, $1$-homogeneous in $(x,y)$, and $J_L=L\,J_1$. \textup{(J2)} $J_L$ is nondecreasing in $x$ and in $y$. \textup{(J3)} $J_L(x,y)\le2L\,e^{1/(8\omega)}\min\{x,y\}$; so if $2L\le e^{-1/(8\omega)}$, then $J_L\le\Ty_{n,m}$ for all $n,m\ge1$. \textup{(J4)} $J_L(x,y)\le2L\sqrt{xy}$, and $J_L(\frac12,\frac12)=L$.
\end{lemma}

\begin{proof}
By symmetry let $x\ge y>0$, so $u\ge0$. At $u=U$, $\sqrt{xy}\,e^{-\omega U^2/2}=y\,e^{U/2-U/4}=y\,e^{1/(8\omega)}$, which gives (J1). For $|u|\le U$, $\partial\ln J_L/\partial\ln x=\frac12-\omega u\ge0$ and $\partial\ln J_L/\partial\ln y=\frac12+\omega u\ge0$, which with (J1) gives (J2). For $0\le u\le U$, $\sqrt{xy}\,e^{-\omega u^2/2}=y\,e^{u/2-\omega u^2/2}\le y\,e^{1/(8\omega)}$, since $u/2-\omega u^2/2$ is largest at $u=U$; with (Ty2) this gives (J3). For $u>U$, $e^{1/(8\omega)}=e^{U/4}<e^{u/2}=\sqrt{x/y}$, which gives (J4).
\end{proof}

\paragraph{Mirror symmetry.} A \emph{mirror symmetry} of a line tree is an involution $\sigma$ of its blocks with a bijection $S\mapsto\sigma S$ from the x-leaves onto the y-leaves such that $\sigma S$ carries $\sigma b$ exactly when $S$ carries $b$. The majority and insurance trees have one: $\sigma$ fixes $M$ and exchanges each other block with its mirror image, and $\sigma S$ is the leaf in the mirror image of the position of $S$, which is a y-leaf as X and Y are exchanged. Distributions $\varphi,\psi$ are \emph{symmetric} if $\psi_{\sigma S}=\varphi_S$ for every x-leaf $S$; then $\psi(\sigma b)=\varphi(b)$ and $\varphi(\sigma b)=\psi(b)$ for every block $b$.

\begin{lemma}[closure]\label{lem:closure}
Let $\sigma$ be a mirror symmetry of a line tree, let $L_b=L_{\sigma b}>0$ for every block $b$, let $\varphi,\psi$ be symmetric, and put
\[
V^\circ=\sum_bL_b\sqrt{\varphi(b)\psi(b)},\qquad T_0=\max\big(\{0\}\cup\big\{|\ln(\varphi(b)/\psi(b))|:\varphi(b)\psi(b)>0\big\}\big).
\]
If $6\omega\le e^{-T_0}$ and $2\omega T_0\le1$, then $\sum_bJ_{L_b}(x\varphi(b),y\psi(b))\ge J_\Lambda(x,y)$ for all $x,y\ge0$, where $\Lambda=e^{-\omega T_0^2/2}V^\circ$.
\end{lemma}

\begin{proof}
If $x=0$ or $y=0$ the right side is $0$. The left side does not change if $x$ and $y$ are exchanged and every $b$ is replaced by $\sigma b$, so it is symmetric; it is nondecreasing in $x$ by (J2), and $J_\Lambda(x,y)$ does not depend on $x$ once $\ln(x/y)\ge U$. So it suffices to take $0\le u=\ln(x/y)\le U$. Put $N=2\sqrt{xy}\,e^{-\omega u^2/2}$, so that $J_\Lambda(x,y)=\Lambda N$. Blocks with $\varphi(b)\psi(b)=0$ contribute $0$ to $V^\circ$ and at least $0$ to the left side.

\emph{A block with $\sigma b=b$.} Then $\varphi(b)=\psi(b)$, and its term is $\varphi(b)J_{L_b}(x,y)=NL_b\sqrt{\varphi(b)\psi(b)}$.

\emph{A pair $b\ne\sigma b$.} Let $A=\varphi(b)=\psi(\sigma b)$ and $B=\psi(b)=\varphi(\sigma b)$, named so that $A\ge B>0$, and $\delta=\ln(A/B)\in[0,T_0]$. The two terms are $J_{L_b}(xA,yB)$ and $J_{L_b}(xB,yA)$, with log-ratios $u+\delta$ and $u-\delta$, and $|u-\delta|\le U$ because $T_0\le U$. If $u+\delta\le U$, then, as $\omega(u\pm\delta)^2=\omega u^2\pm2\omega u\delta+\omega\delta^2$, the two terms are $NL_b\sqrt{AB}\,e^{-\omega\delta^2/2}e^{\mp\omega u\delta}$, with sum
\[
2NL_b\sqrt{AB}\,e^{-\omega\delta^2/2}\cosh(\omega u\delta)\ \ge\ 2NL_b\sqrt{AB}\,e^{-\omega T_0^2/2}.
\]
If $u+\delta>U$, the first term is in the cap:
\[
2L_be^{1/(8\omega)}yB=NL_bB\,e^{1/(8\omega)-u/2+\omega u^2/2}=NL_bB\,e^{\omega(U-u)^2/2}\ge NL_bB.
\]
The second term is $NL_b\sqrt{AB}\,e^{\omega u\delta-\omega\delta^2/2}$, and $\omega u\delta>\omega(U-\delta)\delta=\delta/2-\omega\delta^2$, so it is at least $NL_b\sqrt{AB}\,e^{\delta/2}e^{-3\omega\delta^2/2}=NL_bA\,e^{-3\omega\delta^2/2}$. Now $\sqrt A-\sqrt B=\sqrt A(1-e^{-\delta/2})\ge\sqrt A\,\frac\delta2e^{-\delta/2}$, so
\[
B+Ae^{-3\omega\delta^2/2}-2\sqrt{AB}\ \ge\ (\sqrt A-\sqrt B)^2-\tfrac32\omega\delta^2A\ \ge\ A\delta^2\big(\tfrac14e^{-\delta}-\tfrac32\omega\big)\ \ge\ 0
\]
by $6\omega\le e^{-T_0}$, and the sum is at least $2NL_b\sqrt{AB}$.

A pair contributes $2L_b\sqrt{AB}=L_b\sqrt{\varphi(b)\psi(b)}+L_{\sigma b}\sqrt{\varphi(\sigma b)\psi(\sigma b)}$ to $V^\circ$. Adding up, the left side is at least $Ne^{-\omega T_0^2/2}V^\circ=J_\Lambda(x,y)$.
\end{proof}

\paragraph{Typed rules.} A \emph{typed rule} is a finite list of blocks $(\xi_b,\theta_b)$ with $\xi_b,\theta_b\in(0,1]$ and $(\xi_b,\theta_b)\ne(1,1)$, with a set $\cD$ of families $(\varphi(b),\psi(b))_b$ of weights in $[0,1]$, such that for all $n,m$ with $\floor{\xi_bn}\ge1$ and $\floor{\theta_bm}\ge1$ for every $b$, all $x,y\ge0$ and every family in $\cD$,
\begin{equation}\label{eq:typed-rule}
\Ty_{n,m}(x,y)\ \ge\ \sum_b\Ty_{\floor{\xi_bn},\floor{\theta_bm}}\big(x\varphi(b),y\psi(b)\big).
\end{equation}
With $L_b(\pi)=\xi_b^{\lambda'}\theta_b^{\mu'}$ at $\pi=(\lambda',\mu')$ and $L=(L_b)_b$ put
\[
\mathrm{Comb}(L)(x,y)=\sup_{\cD}\sum_bJ_{L_b}\big(x\varphi(b),y\psi(b)\big),
\]
$V_\omega(L)=\sup\{\Lambda\ge0:\mathrm{Comb}(L)\ge J_\Lambda\text{ on }(0,\infty)^2\}$ and $\val_\omega(\pi)=V_\omega(L(\pi))$. The halvings are typed rules with one block, $(\frac12,1)$ or $(1,\frac12)$, and $\varphi=\psi=1$, by (Ty1); their values are $2^{-\lambda'}$ and $2^{-\mu'}$. A \emph{majority composition} has the blocks $(\xi_M,\theta_M)$ and $(\xi_W,\theta_W)$ of the majority tree, with $\xi_M+2\xi_W=1$ and $\theta_M+\theta_W=1$, and an \emph{insurance rule}, with shares as in Lemma~\ref{lem:insurance}, has the blocks of the insurance tree, with shares $(\xi_M,\theta_M)$ for $M$, $(\xi_\bullet,\theta_\bullet)$ for $\bullet^\pm$ with $\bullet\in\{A,B,C\}$, and $(\xi_W,R_A)$, $(h,R_{AB})$, $(\xi_W,R_{ABC})$, $(h,R_{ABC})$ for $F^\pm_1,\dots,F^\pm_4$. In both, $\cD$ is the set of families given by pairs of distributions on the leaves, and \eqref{eq:typed-rule} holds by Theorem~\ref{thm:hidden}, Lemma~\ref{lem:trees} and (Ty1), with the block sizes of the proofs of Lemmas~\ref{lem:majority-rule} and~\ref{lem:insurance}.

\begin{lemma}[values]\label{lem:values}
For the halvings, majority compositions and insurance rules: \textup{(a)} $V_\omega$ is nondecreasing in each $L_b$ and $1$-homogeneous, and $|\ln V_\omega(L)-\ln V_\omega(L')|\le\max_b|\ln L_b-\ln L'_b|$; \textup{(b)} for majority compositions and insurance rules, $L_M\le V_\omega(L)\le\max_S\sum_{b\in S}L_b$, the maximum over all leaves $S$. Hence every value $\val_\omega$ is continuous and nonincreasing in $\lambda'$ and in $\mu'$, and is at most $1$ at $(1,0)$ and at $(0,1)$.
\end{lemma}

\begin{proof}
(a) $J_L$ is nondecreasing and $1$-homogeneous in $L$, so $\mathrm{Comb}$ is nondecreasing in each $L_b$ and $\mathrm{Comb}(sL)=s\,\mathrm{Comb}(L)$ for $s>0$; hence $V_\omega$ is nondecreasing and $1$-homogeneous. If $L'_b\ge e^{-\eps}L_b$ for every $b$, then $V_\omega(L')\ge e^{-\eps}V_\omega(L)$; this gives the bound, as $V_\omega>0$ by (b), or $V_\omega(L)=L$ for a halving. (b) Put all of $\varphi$ on an x-leaf and all of $\psi$ on a y-leaf that carry $M$; then $\varphi(M)=\psi(M)=1$, and the term of $M$ alone is $J_{L_M}(x,y)$. For the upper bound take $x=y=1$, where $J_\Lambda(1,1)=2\Lambda$, while by (J4) and the inequality of arithmetic and geometric means
\[
\sum_bJ_{L_b}(\varphi(b),\psi(b))\le\sum_bL_b\big(\varphi(b)+\psi(b)\big)=\sum_S\varphi_S\sum_{b\in S}L_b+\sum_S\psi_S\sum_{b\in S}L_b\le2\max_S\sum_{b\in S}L_b .
\]
Each $\ln L_b(\pi)$ is linear in $\pi$ and nonincreasing in $\lambda'$ and in $\mu'$, which with (a) gives continuity and monotonicity. At $(1,0)$ and $(0,1)$, $L_b$ is the cell share or the request share of $b$, and the shares of the blocks of one line add up to at most $1$ (for instance $\xi_M+\xi_A+\xi_B+h\le1$ and $\theta_M+\theta_A+\theta_B+R_{AB}=1$ on the line through $F^+_2$); with (b) this gives the last claim, and for the halvings the values there are $\frac12$ and $1$.
\end{proof}

\begin{lemma}\label{lem:hyperbolic}
For a majority composition and $0<t<1$ let $\varphi$ put mass $t$ on the x-leaf that carries $\{M,W^+\}$ and $1-t$ on the other, and let $\psi$ put mass $t$ on the y-leaf that carries $\{M,W^-\}$ and $1-t$ on the other. These are symmetric, with $V^\circ=L_Mt+2L_W\sqrt{t(1-t)}$ and $T_0=|\ln(t/(1-t))|$. The largest value of $V^\circ$ is $H(L_M,L_W)=\frac{L_M}2+\sqrt{L_M^2/4+L_W^2}$, at $t^*=\frac12+L_M/(2\sqrt{L_M^2+4L_W^2})$. The set $\cP_H$ of the $\pi$ at which a halving has value above $1$ or a majority composition has $H(L_M,L_W)>1$ has a complement that is closed, convex and an upper set, and contains $(1,0)$ and $(0,1)$.
\end{lemma}

\begin{proof}
Here $\varphi(M)=\psi(M)=\varphi(W^+)=\psi(W^-)=t$ and $\psi(W^+)=\varphi(W^-)=1-t$. With $t=\frac12(1+\cos\vartheta)$, $0\le\vartheta\le\pi$, we get $V^\circ=\frac{L_M}2+\frac{L_M}2\cos\vartheta+L_W\sin\vartheta$, whose largest value is $H(L_M,L_W)$, at $\cos\vartheta=L_M/\sqrt{L_M^2+4L_W^2}$. Since $\ln H(L_M,L_W)=\ln L_W+\operatorname{asinh}(L_M/(2L_W))$, the logarithms of $L_M$ and $L_W$ are linear in $\pi$, and $s\mapsto\operatorname{asinh}(e^s/2)$ is convex (its derivative $1/\sqrt{1+4e^{-2s}}$ increases), $\ln H$ is convex in $\pi$, and so are the logarithms of the halving values; all are nonincreasing in $\lambda'$ and in $\mu'$. So $\cP_H^c$ is closed, convex and an upper set, and it contains $(1,0)$ and $(0,1)$, because $H(L_M,L_W)\le L_M+L_W$, $\xi_M+\xi_W\le1$ and $\theta_M+\theta_W=1$.
\end{proof}

\paragraph{Admissibility.} Let $\cP_\omega$ be the set of $\pi$ at which a halving, a majority composition or an insurance rule has $\val_\omega(\pi)>1$, and $\beta_\omega(a)=\inf\{\lambda'+a\mu':\pi\notin\cP_\omega\}$ for $a>0$. By Lemma~\ref{lem:values}, facts (a), (c), (d) and (e) of Appendix~\ref{app:frontier} hold for $\cP_\omega$, so $\beta_\omega$ is finite, concave and continuous on $(0,\infty)$. We do not claim fact (b), and the proofs below do not use it.

\begin{theorem}[frontier principle for typed values]\label{thm:frontier-typed}
Fix $\omega\in(0,1]$. If $a_1>0$ and $0<b_1<\beta_\omega(a_1)$, there is $c>0$ with $\Ty_{n,m}(x,y)\ge J_{c\,n^{b_1}}(x,y)$ for all $x,y\ge0$, $n\ge1$ and $m\ge n^{a_1}$. Hence $\Ob(n,m)\ge c\,n^{b_1}$ for these $n$ and $m$.
\end{theorem}

\begin{proof}
Follow the proof of Theorem~\ref{thm:frontier}, with $\cP_\omega$ and $\beta_\omega$ in place of $\cP$ and $\beta$, and with the claim $X(n,m)\ge F(n,m)$ replaced by
\[
\Ty_{n,m}(x,y)\ge J_{F(n,m)}(x,y)\qquad\text{for all }x,y\ge0,
\]
proved by induction on $n+m$ for all $(x,y)$ at once. The potential, the tangent pairs, the uniformity (which uses only the continuity of the values) and the identity are unchanged. Three places change.

\emph{Trivial cases.} Take $c=e^{-1/(8\omega)}/(2n_0)$. If $n=1$, or the shape of $(n,m)$ is not in the interior of $I$, then $F(n,m)\le c$; if $n<n_0$, then $F(n,m)\le c\,n_0$ because $b_2<\beta_\omega(a_1)\le1$. In both cases $2F(n,m)\le e^{-1/(8\omega)}$, so $J_{F(n,m)}\le\Ty_{n,m}$ by (J3).

\emph{Step.} Let $n\ge n_0$ have shape $a$ in the interior of $I$, take the rule chosen for $a$, with blocks $n_b=\floor{\xi_bn}$ and $m_b=\floor{\theta_bm}$, and put $L_b=\xi_b^{\lambda'}\theta_b^{\mu'}$ at $\pi(a)$. As there, $F(n_b,m_b)\ge F(n,m)\,L_b\,e^{-\eps(n)}$, and we take $n_0$ so large that $e^{\eps(n)}<1+\eta$ for $n\ge n_0$ (strictly). If $x=0$ or $y=0$ there is nothing to prove. Fix $x,y>0$ and a family in $\cD$. By \eqref{eq:typed-rule}, the induction hypothesis at the weights $(x\varphi(b),y\psi(b))$, and (J1),
\begin{align*}
\Ty_{n,m}(x,y)&\ge\sum_b\Ty_{n_b,m_b}\big(x\varphi(b),y\psi(b)\big)\ge\sum_bJ_{F(n_b,m_b)}\big(x\varphi(b),y\psi(b)\big)\\
&\ge F(n,m)\,e^{-\eps(n)}\sum_bJ_{L_b}\big(x\varphi(b),y\psi(b)\big).
\end{align*}
The left side does not depend on the family, so $\Ty_{n,m}(x,y)\ge F(n,m)\,e^{-\eps(n)}\,\mathrm{Comb}(L)(x,y)$. The set of $\Lambda$ with $\mathrm{Comb}(L)\ge J_\Lambda$ is closed downward, since $J_\Lambda$ is nondecreasing in $\Lambda$, and its supremum is $\val_\omega(\pi(a))\ge1+\eta>e^{\eps(n)}$; so it contains $e^{\eps(n)}$, and $\mathrm{Comb}(L)\ge J_{e^{\eps(n)}}=e^{\eps(n)}J_1$. Hence $\Ty_{n,m}(x,y)\ge F(n,m)\,J_1(x,y)=J_{F(n,m)}(x,y)$.

\emph{End.} For $m\ge n^{a_1}$ and $n\ge n_1$, with $n_1$ large, the end of that proof and (Ty1) give $\Ty_{n,m}\ge\Ty_{n,m_0}\ge J_{F(n,m_0)}\ge J_{c\,n^{b_1}}$. For $n<n_1$ replace $c$ by $c'=\min\{c,e^{-1/(8\omega)}/(2n_1)\}$: then $2c'n^{b_1}\le e^{-1/(8\omega)}$, and $J_{c'n^{b_1}}\le\Ty_{n,m}$ by (J3). Finally $\Ob(n,m)\ge\Ty_{n,m}(\frac12,\frac12)\ge J_{c\,n^{b_1}}(\frac12,\frac12)=c\,n^{b_1}$ by (Ty3) and (J4).
\end{proof}

\begin{corollary}\label{cor:majority-modes}
If $\frac12<f<1$ and $(2f-1,f)\in\cP_H$, there are $a,b,c>0$ with $(1+b)/(2+a)>f$ and $\Ob(n,\floor{n^a})\ge c\,n^b$ for all $n\ge1$.
\end{corollary}

\begin{proof}
As in the proof of Corollary~\ref{cor:admissible}, separating $(2f-1,f)$ from $\cP_H^c$ (Lemma~\ref{lem:hyperbolic}) gives $a\in(0,\infty)$ with $(2f-1)+af<\beta_H(a)$, where $\beta_H(a)=\inf\{\lambda'+a\mu':\pi\notin\cP_H\}$. Fix $b'$ strictly between the two. Every point of the compact segment $\Sigma=\{(\lambda',\mu'):\lambda',\mu'\ge0,\ \lambda'+a\mu'=b'\}$ lies in $\cP_H$, and the halvings have values at most $1$ on $\Sigma$, so at each point of $\Sigma$ some majority composition has $H(L_M,L_W)>1$. By compactness finitely many majority compositions suffice, and for some $\eta>0$ one of them has $H(L_M,L_W)\ge1+\eta$ at each point of $\Sigma$. On $\Sigma$ their ratios $L_M/L_W$ are bounded, so their values $t^*$ lie in some $[\frac12,\bar t]$ with $\bar t<1$, and $T_0\le\bar T=\ln(\bar t/(1-\bar t))$. Choose $\omega$ with $6\omega\le e^{-\bar T}$, $2\omega\bar T\le1$ and $e^{-\omega\bar T^2/2}(1+\eta)>1$. By Lemmas~\ref{lem:hyperbolic} and~\ref{lem:closure}, at each point of $\Sigma$ one of these compositions has $\val_\omega\ge e^{-\omega\bar T^2/2}(1+\eta)>1$, so $\Sigma\subseteq\cP_\omega$. A pair outside $\cP_\omega$ has $\lambda',\mu'\ge0$, by the halvings; if also $\lambda'+a\mu'<b'$, raising $\lambda'$ to $b'-a\mu'$ gives a point of $\Sigma$, where some rule has $\val_\omega>1$, and as values are nonincreasing the pair would lie in $\cP_\omega$. Hence $\beta_\omega(a)\ge b'$. By continuity of $\beta_\omega$ choose $a_1<a$ and $b_1$ with $(2f-1)+af<b_1<\beta_\omega(a_1)$, and apply Theorem~\ref{thm:frontier-typed}: for large $n$, $\floor{n^a}\ge n^{a_1}$, and a smaller $c$ covers the other $n$, as $\Ob\ge1$. Finally $b_1+1>2f+af=f(a+2)$.
\end{proof}

\begin{corollary}\label{cor:cover}
Let $a,b'>0$ and $\Sigma=\{(\lambda',\mu'):\lambda',\mu'\ge0,\ \lambda'+a\mu'=b'\}$, and let $\bar V>1$ and $\bar T>0$. Suppose that $[0,b'/a]$ is cut into finitely many intervals, each with a majority composition or an insurance rule and symmetric distributions $\varphi,\psi$ with $V^\circ\ge\bar V$ and $T_0\le\bar T$, where $V^\circ$ is computed with the vector $L^{\mathrm{lo}}$ whose entry $L^{\mathrm{lo}}_b$ is the smaller of the values of $\xi_b^{\lambda'}\theta_b^{\mu'}$ at the two points of $\Sigma$ whose $\mu'$ are the ends of the interval. Then there are $b,c>0$ with $b>b'$ and $\Ob(n,\floor{n^a})\ge c\,n^b$ for all $n\ge1$.
\end{corollary}

\begin{proof}
On $\Sigma$, $\ln L_b=(b'-a\mu')\ln\xi_b+\mu'\ln\theta_b$ is affine in $\mu'$, so $L\ge L^{\mathrm{lo}}$ entrywise on the part of $\Sigma$ over each interval; mirror blocks have equal shares, so $L^{\mathrm{lo}}_{\sigma b}=L^{\mathrm{lo}}_b$. Choose $\omega$ with $6\omega\le e^{-\bar T}$, $2\omega\bar T\le1$ and $e^{-\omega\bar T^2/2}\bar V>1$. By Lemma~\ref{lem:closure} and the monotonicity in Lemma~\ref{lem:values}, every point of $\Sigma$ has a rule with $\val_\omega\ge V_\omega(L^{\mathrm{lo}})\ge e^{-\omega\bar T^2/2}\bar V>1$, so $\Sigma\subseteq\cP_\omega$. As $\cP_\omega$ is open and $\Sigma$ is compact, some $\eps$-neighbourhood of $\Sigma$ lies in $\cP_\omega$. Let $0<\delta<\min\{\eps,a\eps,b'\}$. Every point of $\Sigma_\delta=\{(\lambda',\mu'):\lambda',\mu'\ge0,\ \lambda'+a\mu'=b'+\delta\}$ is within $\eps$ of $\Sigma$: lower $\lambda'$ by $\delta$ if $\lambda'\ge\delta$, and otherwise lower $\mu'$ by $\delta/a$, which is possible as then $a\mu'>b'>\delta$. So $\Sigma_\delta\subseteq\cP_\omega$. A pair outside $\cP_\omega$ has $\lambda',\mu'\ge0$, by the halvings; if also $\lambda'+a\mu'<b'+\delta$, it lies below the point $(b'+\delta-a\mu',\mu')$ of $\Sigma_\delta$, and as values are nonincreasing it would lie in $\cP_\omega$. Hence $\beta_\omega(a)\ge b'+\delta$. By continuity of $\beta_\omega$ choose $a_1<a$ with $\beta_\omega(a_1)>b'+\delta/2$, take $b$ strictly between $b'$ and $\beta_\omega(a_1)$, and apply Theorem~\ref{thm:frontier-typed}: for large $n$, $\floor{n^a}\ge n^{a_1}$, and a smaller $c$ covers the other $n$.
\end{proof}

\paragraph{The certificate for Theorem~\ref{thm:modes}.} Take $a=\fadapta$ and $b'=(2+a)\,\fadapt-1=\fadaptb$, so $b'/a=5410331/7282500=\fadaptend\ldots$. The interval $[0,b'/a]$ is cut into $\fadaptstretches$ intervals, each with an insurance rule. All shares $\xi_M,\xi_A,\xi_B,\xi_C$ and $\theta_M,\theta_A,\theta_B,\theta_C$ are positive multiples of $10^{-5}$, and every rule is legal: in exact arithmetic, $\xi_W\ge0.04499$ and $R_{ABC}\ge0.18571$ on every interval. Each interval carries symmetric distributions whose masses are multiples of $10^{-7}$. For an insurance rule write $\varphi_i$ and $\varphi'_i$ for the masses of $\varphi$ on the x-leaves after $F^+_i$ and after $F^-_i$; then $\psi$ follows by symmetry, and
\[
V^\circ=L_M(\varphi_1+\varphi_3)+2\Big(L_A\sqrt{\varphi_1(\varphi'_2+\varphi'_4)}+L_B\sqrt{\varphi_3\varphi'_2}+L_C\sqrt{\varphi_3\varphi'_4}+\sum_{i=1}^4L_{F_i}\sqrt{\varphi_i\varphi'_i}\Big).
\]
In interval arithmetic every interval has $V^\circ(L^{\mathrm{lo}})>\fobVbar$ (the smallest value is $\fobmin\ldots$) and $T_0<\fobTbar$ (the largest is $\fobTmax\ldots$). Two programs that share no code certify this, both with the last interval ending at $b'/a$ itself, where $\lambda'=0$, and they agree on both extremes to $30$ digits; the second derives the leaf sets from the layout of the board. Then $\omega=\fobomega$ has $6\omega\le e^{-2.5}$, $5\,\omega\le1$ and $e^{-3.125\,\omega}\cdot1.00002>1$, so Corollary~\ref{cor:cover} applies. The cover ($\fadaptstretches$ intervals, each with its shares and distribution, in exact decimals) is in the \ancfiles, together with a third program that checks every condition of this paragraph and gives the same extremes.

\paragraph{Majority trees alone.} At $f=\fmaj$, so $\pi=(\fmajlam,\fmaj)$, take $\xi_M=\theta_M=\fmajxiM$, $\xi_W=\fmajxiW$ and $\theta_W=\fmajthW$, so that $\xi_M+2\xi_W=1$ and $\theta_M+\theta_W=1$. Then $L_M=\fmajxiM^{\fmajsum}=\fmajpM\ldots$, $L_W=\fmajxiW^{\fmajlam}\,\fmajthW^{\fmaj}=\fmajpW\ldots$, and
\[
H(L_M,L_W)=\frac{L_M}2+\sqrt{\frac{L_M^2}4+L_W^2}=\fmajval\ldots>1 .
\]
By hand, \fmajhand. Two independent evaluations in interval arithmetic give $H(L_M,L_W)\in[\fmajlo,\fmajhi]$. So $(2f-1,f)\in\cP_H$ at $f=\fmaj$, and Corollary~\ref{cor:majority-modes} gives $\Ob(n,\floor{n^a})\ge c\,n^b$ with $(1+b)/(2+a)>\fmaj$ for majority trees alone, without a computer search. Here $t^*=0.634923\ldots$ and $T_0=0.5533\ldots$: in mode R the pointer goes right after $M$ with probability $t^*$, and $M$ is played in the mode of the side that follows. The balance of $H$, the supremum of the $f$ with $(2f-1,f)\in\cP_H$, is about $0.551194$, at $\xi_M=\theta_M\approx0.2689$; this estimate is not used.

\begin{proof}\textbf{of Theorem~\ref{thm:modes}}
By the certificate, Corollary~\ref{cor:cover} applies to $a=\fadapta$, $b'=\fadaptb$, so $\Ob(n,\floor{n^a})\ge c\,n^b$ for all $n\ge1$ with $b>b'$, and $(1+b)/(2+a)>(1+b')/(2+a)=\fadapt$. Finally $S\ge\Ob$ by Lemma~\ref{lem:O-le-S}.
\end{proof}

The pointers of Corollary~\ref{cor:majority-modes} use the same family of trees as the bound of \citet{dagan2025} (majority composition), with other shares and with $M$ played in the mode of the side that follows. Numerical optimization suggests that, in the limit $\omega\to0$, insurance rules pass the test of Corollary~\ref{cor:cover} up to about $f\approx0.55483$; this estimate is not used.

\subsection{Pruning, the potential lemma, and Theorem~\ref{thm:oblivious}}\label{app:oblivious-proof}

\begin{lemma}[pruning]\label{lem:prune}
Let $G$ be an oblivious pointer with budget $m$ and count $C\ge1$. There are $\hat\sigma>0$ and an oblivious pointer $G^*$, obtained from $G$ by deleting requests, such that, given the cells of $G^*$ requested so far, each request of $G^*$ has probability at least $\hat\sigma$ that all later requests of $G^*$ lie right of it, and probability at least $\hat\sigma$ that they all lie left of it; and $\hat\sigma\,\E N^*\ge C/(4\log_2(4m))$, where $N^*$ is the number of requests of $G^*$.
\end{lemma}

\begin{proof}
Let $K=\ceil{\log_2(2m/C)}$. Since $1\le C\le m$, as each $\eps_i\le1$, we have $1\le K\le\log_2(4m)$. The requests with $\eps_i\le2^{-K}$ contribute at most $m\,2^{-K}\le C/2$ to the count. The others fall into the levels $2^{-k-1}<\eps_i\le2^{-k}$, $k=0,\dots,K-1$, so some level $k^*$ has $2^{-k^*}\E N_{k^*}\ge C/(2K)$, where $N_k$ is the number of requests at level $k$. Put $\hat\sigma=2^{-k^*-1}$ and delete every request with $\eps_i\le\hat\sigma$. Whether request $i$ is deleted is a function of $H_i$, so $G^*$ is an oblivious pointer. Fix a kept request and the history $h^*$ of $G^*$ up to it. The event that $G^*$ has this history is the disjoint union of events $\{H_i=h\}$ over the histories $h$ of $G$ that end with a kept request and whose kept requests form $h^*$. On each of them the probability that all later requests of $G$ lie right of $k_i$ is at least $\eps_i>\hat\sigma$, and the later requests of $G^*$ are among them; averaging over the union gives the first bound, and the second is the same. Finally $N^*\ge N_{k^*}$, so $\hat\sigma\,\E N^*\ge2^{-k^*-1}\E N_{k^*}\ge C/(4K)$.
\end{proof}

For the potential lemma fix $T$ and a distribution $Q$ on $[\frac14,\frac34]^T$; the adversary draws $q\sim Q$ and then $y_t\sim\mathrm{Bernoulli}(q_t)$, independently given $q$. Put $v=\frac3{16}\le q_t(1-q_t)$, $e_t(p)=-r_t(p)=\sum_{s\le t,\,p_s=p}(p-y_s)$, $\sg(z)=1$ for $z\ge0$ and $\sg(z)=-1$ for $z<0$, and
\[
a_t(p)=\Prob\big(\sg(p-q_s)=\sg(p-q_t)\ \text{for all}\ s>t\ \big|\ q_{1:t}\big).
\]

\begin{lemma}[potential]\label{lem:potential}
Suppose that $a_t(p)\ge\eps$ for all $t\in[T]$ and $p\in[0,1]$, almost surely, where $\eps\in(0,1]$. Let $\Delta\in(0,\frac14]$, $K=\floor{\Delta^{-2}}$ and $\kappa_t(p)=\#\{s\le t:p_s=p,\ |p-q_s|\le\Delta\}$. Call round $t$ \emph{good} unless $|p_t-q_t|\le\Delta$ and $\kappa_{t-1}(p_t)\ge K$. Then every forecaster has $\E\,\CE_T\ge\frac{\eps\Delta v}{28}\,\E[\#\text{good rounds}]$.
\end{lemma}

\begin{proof}
The potential is that of \citet[Lemma~B.1 of the first arXiv version]{dagan2025}; the only change is that the near-hit counter is capped at $K$, where they bound it by a crowding hypothesis. Let $h(x)=\Delta x^2/2$ for $|x|\le1/\Delta$ and $h(x)=|x|-1/(2\Delta)$ otherwise; $h$ is convex and $C^1$, $|h'|\le1$, and $h(x)\le|x|$. For $0\le k\le K$ put
\[
R_b(x,a)=\max\{(a-\tfrac\eps3)x,\ \tfrac\eps3x\},\qquad R_v(x,k)=\tfrac{\eps}{12}\big(h(x)+k\Delta^2|x|\big),\qquad R=R_b+R_v .
\]
For $a\ge\frac{2\eps}3$, $x\mapsto R_b(x,a)$ is convex with subgradients in $[\frac\eps3,a-\frac\eps3]$, and $x\mapsto R_v(x,k)$ is convex with subgradients in $[-\frac\eps6,\frac\eps6]$ since $k\Delta^2\le1$; so $x\mapsto R(x,a,k)$ is convex and all its subgradients are at least $\frac\eps6$. Let $\sg_t(p)=\sg(p-q_t)$, $\bar\kappa_t(p)=\min\{\kappa_t(p),K\}$, and
\[
\Psi_t(p)=R\big(\sg_t(p)e_t(p),a_t(p),\bar\kappa_t(p)\big),\qquad \Phi_t(p)=R\big(\sg_t(p)e_{t-1}(p),a_t(p),\bar\kappa_{t-1}(p)\big).
\]
Both vanish when the residual is $0$, so only the finitely many values ever forecast contribute.

\emph{Step 1: a round.} Condition on $q$ and on everything before round $t$, including $p_t=p$. Then $x=\sg_t(p)e_{t-1}(p)$, $a=a_t(p)\ge\eps$ and $k=\bar\kappa_{t-1}(p)$ are fixed, and $Z=\sg_t(p)(p-y_t)$ has $|Z|\le1$, $\E Z=|p-q_t|=:\mu$ and $\E Z^2\ge\mathrm{Var}(y_t)\ge v$. The new cap $k'\ge k$ satisfies $R(\cdot,a,k')=R(\cdot,a,k)+\frac\eps{12}\Delta^2(k'-k)|\cdot|$. By convexity, $\E R(x+Z,a,k')-R(x,a,k)\ge g\mu\ge\frac\eps6\mu$, with $g\ge\frac\eps6$ a subgradient. If $\mu>\Delta$, the gain exceeds $\frac{\eps\Delta}6\ge\frac{\eps\Delta v}{24}$. If $\mu\le\Delta$ and $|x|\le1/\Delta-1$, then $h$ is quadratic on $[x-1,x+1]$, so $\E h(x+Z)=h(x)+h'(x)\mu+\frac\Delta2\E Z^2$; the other parts are convex, and the gain is at least $\frac{\eps}{12}\cdot\frac\Delta2v=\frac{\eps\Delta v}{24}$. If $\mu\le\Delta$, $|x|>1/\Delta-1$ and $\kappa_{t-1}(p)\le K-1$, then $k'=k+1$ and the gain is at least $\frac\eps{12}\Delta^2\E|x+Z|\ge\frac\eps{12}\Delta^2(\frac1\Delta-2)\ge\frac{\eps\Delta}{24}\ge\frac{\eps\Delta v}{24}$, using $\Delta\le\frac14$. Hence $\E[\Psi_t(p_t)\mid q,\text{past}]-\Phi_t(p_t)\ge\frac{\eps\Delta v}{24}\ind\{t\text{ good}\}$, and $\Psi_t(p)=\Phi_t(p)$ for $p\ne p_t$.

\emph{Step 2: between rounds.} Fix $p$ and $t<T$, and let $x=\sg_t(p)e_t(p)$, $a=a_t(p)$, $a'=a_{t+1}(p)$, $k=\bar\kappa_t(p)$ and $\iota=\sg_{t+1}(p)\sg_t(p)$. Then $\Psi_t(p)=R(x,a,k)$ and $\Phi_{t+1}(p)=R(\iota x,a',k)$. Given $q_{1:t}$, the outcomes and the forecaster's coins up to time $t$ are independent of $q_{t+1:T}$, so we may average over $q_{t+1}$ given $q_{1:t}$. $R_v$ is even in $x$. The event $\{\sg_s(p)=\sg_t(p)\ \forall s>t\}$ equals $\{\iota=1\}\cap\{\sg_s(p)=\sg_{t+1}(p)\ \forall s>t+1\}$, so $\E[\ind\{\iota=1\}a'\mid q_{1:t}]=a$. If $x\ge0$, then $R_b(x,a')\ge(a'-\frac\eps3)x$ and $R_b(-x,a')\ge-\frac\eps3x$, so $\E R_b(\iota x,a')\ge(\E[\ind\{\iota=1\}a']-\frac\eps3)x=R_b(x,a)$. If $x<0$, then $R_b(\iota x,a')\ge\frac\eps3\iota x\ge\frac\eps3x=R_b(x,a)$. So $\E[\Phi_{t+1}(p)\mid q_{1:t},\text{past}]\ge\Psi_t(p)$.

\emph{Step 3: the end.} Since $a_T=1$, $\Psi_T(p)\le|x|+\frac\eps{12}(|x|+|x|)\le\frac76|e_T(p)|$. Telescoping, with $\Phi_1\equiv0$, gives $\E\,\CE_T\ge\frac67\E\sum_p\Psi_T(p)\ge\frac67\cdot\frac{\eps\Delta v}{24}\E[\#\text{good rounds}]$.
\end{proof}

\begin{proof}\textbf{of Theorem~\ref{thm:oblivious}}
We show that if $\Ob(n,\floor{n^a})\ge c\,n^b$ for all $n\ge1$, with $a,b,c>0$, then there is $c'>0$ such that for every $T\ge16$ some oblivious adversary forces every forecaster to $\E\,\CE_T\ge c'\,T^{(1+b)/(2+a)}/(1+\ln T)$. With Theorem~\ref{thm:modes}, whose exponent exceeds $\fadapt$, this gives the theorem for large $T$.

\emph{Small $T$.} Against fair coins, in the last round $\E\big[|r_{T-1}(p_T)+y_T-p_T|\,\big|\,\text{past},p_T\big]\ge\frac12$ and the other residuals do not change, so $\E\,\CE_T\ge\frac12$ for every $T\ge1$. It therefore suffices to treat large $T$.

\emph{Construction.} For $T\ge16$ let $n$ be the largest integer with $16n^2\floor{n^a}\le T$, let $m=\floor{n^a}$ and $\ell=\floor{T/m}\ge16n^2$. Take an oblivious pointer $G$ on $n$ cells with budget $m$ whose count $C$ is at least $\max\{1,\frac c2n^b\}$ (one request alone has count $1$), and let $G^*$ and $\hat\sigma$ be given by Lemma~\ref{lem:prune}. The adversary runs $G^*$ with its own coins, obtaining cells $k_1,\dots,k_{N^*}$ with $N^*\le m$; in rounds $(j-1)\ell+1,\dots,j\ell$ it sets $q_t=\frac14+\frac{k_j}{2n}$, and in the remaining rounds, the \emph{filler}, it repeats the last value ($q_t=\frac14$ if $N^*=0$; no cell has this value). This uses only the adversary's coins, so the adversary is oblivious, and $q_t\in[\frac14,\frac34]$.

\emph{Hypothesis of Lemma~\ref{lem:potential} with $\eps=\hat\sigma$.} Let round $t$ lie in the block of the $j$-th request. Then $q_{1:t}$ reveals $k_1,\dots,k_j$ and nothing else. Once the filler has started, its first round reveals it: all $m$ blocks are over, or the value is $\frac14$, or it is the value of the block before, and cells are never repeated. The future is then constant and $a_t(p)=1$. If $p<q_t$, the side of $p$ cannot change if all later requests of $G^*$ lie right of $k_j$, since then every later value, the rest of the block and the filler included, is at least $q_t>p$. If $p\ge q_t$, it cannot change if all later requests lie left of $k_j$, since then every later value is at most $q_t\le p$ (recall $\sg(0)=1$). By Lemma~\ref{lem:prune}, given the cells requested so far, both events have probability at least $\hat\sigma$.

\emph{Good rounds.} Let $\Delta=\min\{1/(4n+1),\ell^{-1/2}\}\le\frac14$, so that $K=\floor{\Delta^{-2}}\ge\ell$. Two cell values differ by at least $\frac1{2n}>2\Delta$, so each $p$ is within $\Delta$ of at most one of them, and in the first $N^*\ell$ rounds the near rounds at $p$ all lie in the block of that cell. So if $|p_t-q_t|\le\Delta$, the earlier near rounds at $p_t$ lie in the current block and $\kappa_{t-1}(p_t)\le\ell-1\le K-1$; if $|p_t-q_t|>\Delta$, the round is good by definition. So all these rounds are good.

\emph{Conclusion.} By Lemmas~\ref{lem:potential} and~\ref{lem:prune},
\[
\E\,\CE_T\ \ge\ \frac{\hat\sigma\Delta v}{28}\,\ell\,\E N^*\ \ge\ \frac{v\,\Delta\ell}{28}\cdot\frac{C}{4\log_2(4m)}\ \ge\ c''\,\frac{n^{1+b}}{1+\ln n},
\]
since $\Delta\ell=\min\{\ell/(4n+1),\sqrt\ell\}\ge3n$, $C\ge\frac c2n^b$ and $\log_2(4m)\le2+a\log_2n$. By maximality of $n$, $T<16(n+1)^{2+a}$, so $n\ge\frac12(T/16)^{1/(2+a)}$; as $n\le T$, $\E\,\CE_T\ge c'\,T^{(1+b)/(2+a)}/(1+\ln T)$.
\end{proof}

\section{Proofs for Sections~\ref{sec:model} and~\ref{sec:limits}}\label{app:limits}

\subsection{Facts about the game}\label{app:game-facts}

A \emph{board} is $s\in\{-1,0,+1\}^n$; $|s|$ is its number of signs, and $v\le s$ means that $v$ is $s$ with some cells emptied. For an empty cell $j$ of $s$, $E_j(s)$ is the set of cells holding a minus left of $j$ or a plus right of $j$, and $s^{j,D,\sigma}$ is the board after erasing $D\subseteq E_j(s)$ and writing $\sigma$ at $j$. Put $U_0(s)=|s|$ and, for $h\ge1$,
\[
U_h(s)=\max\Big\{|s|,\ \max_{j\ \text{empty}}\ \min_{D\subseteq E_j(s),\,\sigma}\ U_{h-1}\big(s^{j,D,\sigma}\big)\Big\},
\]
the inner maximum being omitted on a full board. $U_h(s)$ is the number of signs the pointer can force from $s$ with $h$ requests left, and $S(n,m)=U_m(\emptyset)$.

\begin{lemma}\label{lem:erase}
For every $h\ge0$: (a) $U_{h+1}\ge U_h$ pointwise; (b) if $v\le s$, then $U_h(v)\le U_h(s)$.
\end{lemma}

\begin{proof}
(a) On a full board both sides equal $|s|$. Otherwise $U_1\ge|s|=U_0$, and the recursion is monotone in $U_{h-1}$, so induction applies. (b) Induction on $h$; the case $h=0$ is $|v|\le|s|$. Let $h\ge1$. If $v$ is full then $v=s$. Otherwise $|v|\le|s|\le U_h(s)$, and it remains to bound the inner minimum for each $j$ with $v_j=0$. If $s_j=0$, let $(D,\sigma)$ attain the minimum at $(s,j)$ and put $D'=D\cap\{i:v_i\ne0\}\subseteq E_j(v)$; then $v^{j,D',\sigma}\le s^{j,D,\sigma}$, so $U_{h-1}(v^{j,D',\sigma})\le U_{h-1}(s^{j,D,\sigma})\le U_h(s)$. If $s_j\ne0$, erase nothing and write $\sigma=s_j$; the resulting board is $\le s$, so its value is at most $U_{h-1}(s)\le U_h(s)$ by induction and (a).
\end{proof}

\paragraph{Proof of (F1)--(F3).} (F3): since $s^{j,E_j(s),\sigma}\le s^{j,D,\sigma}$, Lemma~\ref{lem:erase}(b) shows that the minimum over $D$ is attained at $D=E_j(s)$. Under full erasure a request at $j$ leaves no minus left of $j$ and no plus right of $j$, so by induction every plus lies left of every minus. A plus at $x$ is erased exactly by the first later request left of $x$, and $x$ cannot be requested while it is occupied; minuses are symmetric. So the sign written at request $u$ is on the board after request $u'$ if and only if every request in between lies on its safe side. (F1): monotonicity in $m$ is Lemma~\ref{lem:erase}(a). For $n$, an empty extra cell does not change which signs of the original cells are eligible for erasure, so the pointer can play an optimal strategy on the first $n$ cells. (F2): one request leaves one sign; each request writes one sign; and against the labeler that erases fully and writes $-$ in odd cells and $+$ in even cells, a request at $2i$ erases a minus at $2i-1$ and a request at $2i-1$ erases a plus at $2i$, so each pair $\{2i-1,2i\}$ holds at most one sign. In particular $S(n,m)\le\min\{m,\ceil{n/2}\}$, and $S(n,m)\ge1$ for $n,m\ge1$.

Under full erasure we write $s^{j,\sigma}$ for $s^{j,E_j(s),\sigma}$, so that
\[
U_h(s)=\max\big\{|s|,\ \max_j\min_\sigma U_{h-1}(s^{j,\sigma})\big\}.
\] By Lemma~\ref{lem:erase}, from any board the pointer can force $S(n,h)$ signs within $h$ requests.

\subsection{The reductions never meet}\label{app:never-meet}

We use only (F1), (F2), the zigzag bound $S(n,n)>\sqrt{2n}-1$ for $n\ge7$ (Theorem~\ref{thm:zigzag}) and Theorem~\ref{thm:labeler}, with exponents $\bar\alpha=0.015$ and $\bar\beta=0.935$; $\sigma_c=\bar\beta/(2-2\bar\alpha)$.

\begin{lemma}[many requests]\label{lem:restart-cap}
Let $\sigma'=\min\{\sigma^\ast,\sigma_c\}$ and $\delta'=\min\{\delta^+,2\sigma_c\}$. Every attainable pair with $a\ge1$ satisfies $b\le\min\{1,a\delta^+,\bar\alpha+\bar\beta a\}$ and
\[
\frac{1+b}{2+a}\ \le\ \frac{2\delta'}{2\delta'+1}\ \le\ \frac{4\sigma'}{4\sigma'+1}\ \le\ \frac{1}{2-\sigma^\ast}-g_R(\sigma').
\]
\end{lemma}

\begin{proof}
Let $m=\floor{n^{a}}\ge n$. By (F1) and (F2), $c\,n^{b}\le S(n,m)\le\min\{n,S(m,m)\}$, and $S(m,m)\le C_\eps m^{\delta^++\eps}$ for every $\eps>0$; by Theorem~\ref{thm:labeler}, $S(n,m)\le K\,n^{\bar\alpha}m^{\bar\beta}\le K\,n^{\bar\alpha+\bar\beta a}$. Hence $b\le1$, $b\le a(\delta^++\eps)$ for every $\eps>0$, and $b\le\bar\alpha+\bar\beta a$. For $\delta\ge\frac12$ the function $h(a)=(1+\min\{1,a\delta\})/(2+a)$ is nondecreasing on $[1,1/\delta]$, where its derivative has the sign of $2\delta-1$, and decreasing on $[1/\delta,\infty)$, where it equals $2/(2+a)$. So $h\le h(1/\delta)=2\delta/(2\delta+1)$, and with $\delta^+\ge\frac12$ this gives $\frac{1+b}{2+a}\le\frac{2\delta^+}{2\delta^++1}$. Likewise $k(a)=(1+\min\{1,\bar\alpha+\bar\beta a\})/(2+a)$ is nondecreasing where $\bar\alpha+\bar\beta a\le1$, since there its derivative has the sign of $2\bar\beta-1-\bar\alpha>0$, and equals $2/(2+a)$ after; so $\frac{1+b}{2+a}\le k\big(\frac{1-\bar\alpha}{\bar\beta}\big)=\frac{2\bar\beta}{2\bar\beta+1-\bar\alpha}=\frac{4\sigma_c}{4\sigma_c+1}$. Since $x\mapsto2x/(2x+1)$ increases, the smaller of the two bounds is $2\delta'/(2\delta'+1)$, and $\delta'\le\min\{2\sigma^\ast,2\sigma_c\}=2\sigma'$ because $\delta^+\le2\sigma^\ast$. The last inequality is the identity $\frac{1}{2-x}-\frac{4x}{4x+1}=\frac{(1-2x)^2}{(2-x)(4x+1)}=g_R(x)$ at $x=\sigma'$, with $\sigma'\le\sigma^\ast$.
\end{proof}

\begin{lemma}[few requests]\label{lem:lopsided}
Every attainable pair with $a\le1$ satisfies $\frac{1+b}{2+a}\le\frac{1}{2-\sigma^\ast}-g_L(\sigma^\ast)$.
\end{lemma}

\begin{proof}
Let $\sigma>\sigma^\ast$. Since $m=\floor{n^{a}}\le n$, the bound $S(n,m)\le C(nm)^\sigma$ gives $c\,n^{b}\le C n^{\sigma(1+a)}$, so $b\le\sigma(1+a)$. Also $b\le a$ by (F2), and $b\le\bar\alpha+\bar\beta a$ by Theorem~\ref{thm:labeler}. Hence $(1+b)/(2+a)\le v(\sigma)$, where
\[
v(\sigma)=\max_{0<a\le1}\frac{1+\min\{a,\ \bar\alpha+\bar\beta a,\ \sigma(1+a)\}}{2+a}
\]
is continuous and nondecreasing in $\sigma$; letting $\sigma\downarrow\sigma^\ast$ gives $(1+b)/(2+a)\le v(\sigma^\ast)$. To compute $v(\sigma)$ for $\frac14\le\sigma\le\frac{\bar\alpha+\bar\beta}2$, put $a_1=\bar\alpha/(1-\bar\beta)$ and $a_2=(\sigma-\bar\alpha)/(\bar\beta-\sigma)$. Because $\sigma\ge\frac14>\bar\alpha/(1-\bar\beta+\bar\alpha)=0.1875$, $a_1\le a_2$, and the minimum equals $a$ on $[0,a_1]$, $\bar\alpha+\bar\beta a$ on $[a_1,a_2]$ and $\sigma(1+a)$ on $[a_2,1]$; moreover $a_2\le1$ exactly when $\sigma\le\frac{\bar\alpha+\bar\beta}2$. On these three pieces $(1+b)/(2+a)$ is monotone, with derivatives of the signs of $1$, $2\bar\beta-1-\bar\alpha>0$ and $\sigma-1<0$. So the maximum is attained at $a_2$, and
\[
v(\sigma)=\frac{1+\bar\alpha+\bar\beta a_2}{2+a_2}=\frac{\bar\beta-\sigma+\sigma(\bar\beta-\bar\alpha)}{2\bar\beta-\bar\alpha-\sigma}=\frac{1}{2-\sigma}-g_L(\sigma).
\]
\end{proof}

\begin{proof}\textbf{of Theorem~\ref{thm:never-meet}}
Every attainable pair has $a\ge1$ or $a\le1$, so the two lemmas give the first inequality. For the number, $\sigma^\ast\in[\frac14,\frac{\bar\alpha+\bar\beta}2]$ and $\frac{\bar\alpha+\bar\beta}2=0.475$. The function $g_R$ decreases on $[0,\frac12]$, since its numerator decreases there and its denominator $-4\sigma^2+7\sigma+2$ increases for $\sigma<\frac78$; as $\sigma'=\min\{\sigma^\ast,\sigma_c\}\le\sigma_c<\frac12$, $g_R(\sigma')\ge g_R(\sigma_c)$. Also $g_L$ increases on $[\frac14,0.475]$: the second term of $g_L$ has derivative $\kappa/(D-\sigma)^2$ with $D=2\bar\beta-\bar\alpha$ and $\kappa=\bar\beta-(1+\bar\alpha-\bar\beta)D=0.7866$, and $1/(2-\sigma)^2>\kappa/(D-\sigma)^2$ amounts to $\sigma<(D-2\sqrt\kappa)/(1-\sqrt\kappa)=0.717\ldots$. Hence the minimum is at least $\min\{g_L(\frac14),\,g_R(\sigma_c)\}=\min\{0.00133\ldots,\ 0.000582799\ldots\}\ge5.8\cdot10^{-4}$.
\end{proof}

\paragraph{With the bound of \citet{dai2026}.} Apart from the bound $S(n,m)\le K\,n^{\bar\alpha}m^{\bar\beta}$ itself, the proofs use the pair $(\bar\alpha,\bar\beta)$ only through $0<\bar\alpha<\bar\beta$, $\bar\alpha+\bar\beta<1$, $\frac14>\bar\alpha/(1-\bar\beta+\bar\alpha)$, $2\bar\beta-1-\bar\alpha>0$, $0<\kappa<1$ and $\frac{\bar\alpha+\bar\beta}2<(D-2\sqrt\kappa)/(1-\sqrt\kappa)$. The pair $(\alpha,\beta)$ of Theorem~\ref{thm:DF} has these properties too: $\alpha/(1-\beta+\alpha)=0.1625\ldots$, $2\beta-1-\alpha=0.9066\ldots$, and with $D$ and $\kappa$ formed from $(\alpha,\beta)$, $\kappa=0.86061\ldots$ and $(D-2\sqrt\kappa)/(1-\sqrt\kappa)=0.709\ldots>\frac{\alpha+\beta}2=0.48285\ldots$. Here $\sigma_c=\beta/(2-2\alpha)=0.48271\ldots$, and $\sigma_c<\frac12$ because $\alpha+\beta<1$. So Theorem~\ref{thm:never-meet} also holds with $g_L$ and $\sigma_c$ written for $(\alpha,\beta)$ and with the bound $\min\{g_L(\frac14),\,g_R(\sigma_c)\}=\min\{0.001149\ldots,\ 0.000268\ldots\}\ge2.6\cdot10^{-4}$; this version uses Theorem~\ref{thm:DF} and not Theorem~\ref{thm:labeler}.

\begin{remark}[sharpness]
Lemma~\ref{lem:lopsided}, and Lemma~\ref{lem:restart-cap} for $\sigma^\ast\le\sigma_c$, are sharp given the facts used. For $\frac14\le\sigma\le\sigma_c=0.47461\ldots$, the profiles $\min\{n,\,m,\,n^{\bar\alpha}m^{\bar\beta},\,(nm)^{\sigma}\}$ and $\min\{n,\,m^{2\sigma},\,n^{\bar\alpha}m^{\bar\beta}\}$, each raised to at least $\min\{n,m,2\sqrt{\min(n,m)}\}$ and rounded down, are monotone, are at most $\min\{n,m\}$, satisfy the zigzag bound and the bound of Theorem~\ref{thm:labeler} with $K=2$, have $\sigma^\ast=\sigma$, and have $\Eup-\Elow$ equal to $g_L(\sigma)$ and $g_R(\sigma)$ respectively, so the gap of their maximum is the smaller of the two; capping them at $\ceil{n/2}$, as in (F2), changes none of these exponents. At $\sigma=\sigma_c$ the gap is $g_R(\sigma_c)=0.0005827\ldots$, so the bound $\min\{g_L(\frac14),g_R(\sigma_c)\}$ in the proof of Theorem~\ref{thm:never-meet} is the best that these facts can give (with Theorem~\ref{thm:DF} in place of Theorem~\ref{thm:labeler}: $2.687\ldots\cdot10^{-4}$, at $\sigma^\ast=0.48271\ldots$). With Theorem~\ref{thm:diag}, $\sigma^*\ge0.28495$, and the gap is at least $0.00207$ whenever $\sigma^*\le0.452$.
\end{remark}

\paragraph{More requests than cells.} Let $(a,b)$ be attainable with $a\ge1$ and $(1+b)/(2+a)>E_0>\frac12$. Since $b\le1$, $a<2(1-E_0)/E_0$. By (F1), $S(m,m)\ge S(n,m)\ge c\,n^{b}$ for $m=\floor{n^{a}}$; for $\floor{n^{a}}\le m<\floor{(n+1)^{a}}$, monotonicity and $m<(2n)^{a}$ give $S(m,m)\ge c\,2^{-b}m^{b/a}$. So $S(m,m)\ge c'm^{b/a}$ for all $m\ge1$, with $b/a>E_0+(2E_0-1)/a>E_0/(2(1-E_0))$. This is $0.5962$ for $E_0=0.54389$, $0.6054$ for $E_0=0.5477$ and $\fadaptdiag$ for $E_0=\fadapt$.

\subsection{The zigzag pointer and its sharpness}\label{app:zigzag}

\begin{proof}\textbf{of Theorem~\ref{thm:zigzag}:} the zigzag stops within $\tau_k$ requests.
Assume full erasure and $n=2k+1$. A \emph{request time} is the moment after the erasure of a request and before its sign is written. Let $a,b$ be the numbers of pluses and minuses then, $p_1<\dots<p_a$ the pluses and $q_1>\dots>q_b$ the minuses. Give each sign a \emph{mark}, the number of signs of the other type on the board just after it was written; $\beta_i$ is the mark of $p_i$ and $\alpha_j$ that of $q_j$.

\emph{Claim 1 (positions).} At each request time the requested cell is $k+1+a-b$, $p_i=k+i-\beta_i$ and $q_j=k+2-j+\alpha_j$. Induct on requests; the first request is $k+1$ with $a=b=0$. Suppose a plus is written at $x=k+1+a-b$. It has rank $a+1$ and mark $b$, so the formula for $p_{a+1}$ holds. Let $x'$ be the next request. The cells strictly between $x$ and $x'$ hold signs, and no plus lies right of $x$, so they hold the $\sigma=x'-x-1$ lowest minuses. These are erased and nothing else is. The new counts are $a+1$ and $b-\sigma$, and $x'=x+1+\sigma=k+1+(a+1)-(b-\sigma)$; ranks of the remaining signs do not change. A minus is the mirror case.

\emph{Claim 2 (the next request exists).} Let a plus be written at $x$, giving $a$ pluses and $b$ minuses with $a+b\le k$. Then $x=k+a-b$, and $n-x=k+1-a+b$ cells lie right of $x$, exactly $b$ of them holding minuses, so $k+1-a\ge1$ of them are empty. A minus is the mirror case.

\emph{Claim 3 (order).} At each request time $\beta_1\ge\dots\ge\beta_a\ge b$ and $\alpha_1\ge\dots\ge\alpha_b\ge a$. Indeed $p_i<p_{i+1}$ gives $\beta_{i+1}\le\beta_i$, and $p_a=k+a-\beta_a$ lies left of the requested cell $k+1+a-b$, so $\beta_a\ge b$; minuses are symmetric.

\emph{Claim 4 (erased signs).} If a plus is written at a request time with counts $(a,b)$, the next request erases exactly the minuses with $\alpha_j=a$. By Claim~1 the minus $q_j$ sits at $x+1+(b-j)$ if and only if $\alpha_j=a$; by Claim~3 these are the last entries, so those minuses fill $x+1,\dots,x+\sigma$, and the next minus lies beyond $x+\sigma+1$.

\emph{The diagram.} At a request time put $\Lambda=\{(i,y):1\le i\le a,\ 1\le y\le\beta_i\}\cup\{(x,j):1\le j\le b,\ 1\le x\le\alpha_j\}\subset\mathbb Z_{\ge1}^2$.

\emph{Claim 5 (growth).} $\Lambda=\emptyset$ at the first request time, and from one request time to the next $\Lambda$ loses no cell and gains exactly as many cells as the later request erases. Take the case of a plus: the counts go from $(a,b)$ to $(a+1,b-\sigma)$, $\beta$ gains the entry $b$, and $\alpha$ loses its last $\sigma$ entries, all equal to $a$. The cells leaving the second set are $(x,j)$ with $b-\sigma<j\le b$ and $x\le a$; they lie in the first set because $\beta_x\ge b\ge j$. The first set gains $(a+1,y)$ for $y\le b$; for $y\le b-\sigma$ this cell was in the second set, since $\alpha_y\ge a+1$, and for $b-\sigma<y\le b$ it is new. So $\Lambda$ gains $\sigma$ cells.

\emph{Claim 6 (size).} Every cell of $\Lambda$ has coordinate sum at most $k$: for $(i,y)$ with $y\le\beta_i$, just after $p_i$ was written the board held $i$ pluses and $\beta_i$ minuses, and the pointer did not stop, so $i+\beta_i\le k$. The second set is symmetric.

\emph{Count.} By Claim~6, $|\Lambda|\le k(k-1)/2$. By Claim~5, after $r$ requests the board holds $r-|\Lambda|$ signs, with $\Lambda$ taken at the $r$-th request time. If the pointer has not stopped, $r-|\Lambda|\le k$, so $r\le k(k+1)/2$. By Claim~2 the pointer can always continue, so it stops with $k+1$ signs after at most $\tau_k$ requests.
\end{proof}

Hence $S(2k+1,m)=k+1$ for $m\ge \tau_k$, by (F2). An even board contains an odd board with one cell fewer, so $S(n,m)=\ceil{n/2}$ for $m\ge \tau_{\floor{(n-1)/2}}$. For $n\ge7$ let $k=\floor{(\sqrt{8n-7}-1)/2}\ge3$; then $\tau_k\le n$ and $2k+1\le \tau_k$, so $S(n,n)\ge k+1=\floor{(\sqrt{8n-7}+1)/2}>\sqrt{2n}-1$.

For the matching bound we use three facts about labelers. Write $U^{[n]}_h$ when the number of cells matters; a board on $n$ cells is also a board on the first $n$ of $n+2$ cells.

\begin{lemma}[shift]\label{lem:shift}
Moving one plus one cell right into an empty cell, or one minus one cell left into an empty cell, does not increase $U_h$, for every $h\ge0$.
\end{lemma}

\begin{proof}
Induct on $h$, for both moves and all boards at once; $h=0$ is clear. Let $s$ have a plus at $p$ and an empty cell $p+1$, and let $s'$ be $s$ with that plus at $p+1$. Take a request $j$ on $s'$. If $j<p$, the moved plus is erased on both boards and $s'^{\,j,\sigma}=s^{j,\sigma}$. If $j>p+1$, the plus stays on both boards and $s'^{\,j,\sigma}$ is $s^{j,\sigma}$ with the same plus moved, so the induction hypothesis applies. If $j=p$, compare with the request $p+1$ on $s$: $s'^{\,p,+}$ is $s^{p+1,+}$ with the plus at $p+1$ removed (Lemma~\ref{lem:erase}), and $s'^{\,p,-}$ is $s^{p+1,-}$ with the plus at $p$ removed and the minus at $p+1$ moved to $p$ (Lemma~\ref{lem:erase} and the induction hypothesis). In each case $\min_\sigma U_{h-1}(s'^{\,j,\sigma})\le U_h(s)$. The minus move is the mirror case.
\end{proof}

\begin{lemma}[threshold]\label{lem:threshold}
Let $s$ have every plus left of every minus, with top plus $p$ (or $0$) and bottom minus $q$ (or $n+1$), and fix an integer $\vartheta$ with $p\le\vartheta<q$. Let $y^+$ be the least empty cell above $\vartheta$ and $y^-$ the greatest empty cell at most $\vartheta$. Then for $h\ge1$, with a term dropped when its cell does not exist,
\[
U_h(s)\le\max\{|s|,\ U_{h-1}(s^{y^+,+}),\ U_{h-1}(s^{y^-,-})\}.
\]
\end{lemma}

\begin{proof}
Let the labeler write $-$ at requests $j\le\vartheta$ and $+$ at requests $j>\vartheta$. Take an empty $j>y^+$. The cells in $(\vartheta,y^+)$ hold minuses and no plus lies above $\vartheta$, so $s^{y^+,+}$ consists of the pluses of $s$, a plus at $y^+$, and the minuses of $s$ above $y^+$. Removing its minuses below $j$ empties the cells $y^++1,\dots,j$, and moving the plus from $y^+$ to $j$ one cell at a time gives $s^{j,+}$. Lemmas~\ref{lem:erase} and~\ref{lem:shift} give $U_{h-1}(s^{j,+})\le U_{h-1}(s^{y^+,+})$. Requests below $y^-$ are the mirror case.
\end{proof}

\begin{lemma}[two extra cells]\label{lem:two-cells}
For every board $v$ on $n$ cells and every $h\ge0$: (a) $U^{[n+2]}_h(v)\le1+U^{[n]}_h(v)$, and (b) $U^{[n+2]}_h(v\cup\{-\text{ at }n+1\})\le1+U^{[n]}_h(v)$.
\end{lemma}

\begin{proof}
Induct on $h$ for (a) and (b) together; for $h=0$ both sides count signs. Let $P$ be the set of pluses of $v$. In both statements, answer a request $j\le n$ with the sign that is optimal on $n$ cells; the new board has the same shape with $v^{j,\sigma}$ in place of $v$, and the induction hypothesis bounds its value by $1+U^{[n]}_{h-1}(v^{j,\sigma})\le1+U^{[n]}_h(v)$. A request at $n+2$ erases every minus; answer it with a plus. Every later request erases that plus, so the value is at most $\max\{|P|+1,U^{[n+2]}_{h-1}(P)\}\le1+U^{[n]}_{h-1}(P)$ by (a). In (a) a request at $n+1$ also erases every minus; answer it with a minus, and (b) bounds the value by $1+U^{[n]}_{h-1}(P)$. Finally $U^{[n]}_{h-1}(P)\le U^{[n]}_h(v)$ by Lemma~\ref{lem:erase}.
\end{proof}

\begin{proof}\textbf{of Theorem~\ref{thm:zigzag}:} $S(n,\tau_k-1)=k$.
Let $k=\floor{(n-1)/2}$. For $k=0$ the claim is $S(n,0)=0$. For $k\ge1$ the zigzag at $k-1$ gives $S(n,\tau_k-1)\ge k$, since $\tau_k-1\ge \tau_{k-1}$. For the upper bound induct on $k$; for $k\le1$, $\tau_k-1=k$ requests leave at most $k$ signs. Let $k\ge2$. For a board $s$ let $W(s)$ be the least $h$ with $U_h(s)\ge k+1$; it is finite since $U_h(s)\ge S(n,h)$. Let $A_j$ consist of pluses in the $j$ cells $n-k,\dots,n-k+j-1$, $0\le j\le k-1$. We show $W(A_0)\ge \tau_k$.

\emph{The ladder.} Apply Lemma~\ref{lem:threshold} to $A_j$, $1\le j\le k-2$, with $\vartheta$ its top plus: the two boards are $A_{j+1}$ and the board $X$ with a single minus at $n-k-1$. For $A_0$ take $\vartheta=n-k-1$: the two boards are $A_1$ and $X$. The mirror image of $A_1$ is a single minus at $k+1$; for even $n$ this is $X$, and for odd $n$ it is $X$ with the minus one cell further right, so $U_h(X)\le U_h(A_1)$ by Lemma~\ref{lem:shift}. Apply Lemma~\ref{lem:threshold} at $h=W(A_j)$, where the term $|A_j|=j\le k$ is not the maximum. Hence $W(A_0)\ge1+W(A_1)$ and $W(A_j)\ge1+\min\{W(A_{j+1}),W(A_1)\}$ for $1\le j\le k-2$.

\emph{The top.} Let $A'=A_{k-1}\cup\{+\text{ at }n\}$ and $B=A_{k-1}\cup\{-\text{ at }n-1\}$. Lemma~\ref{lem:threshold} for $A_{k-1}$ with $\vartheta=n-1$ gives the boards $A'$ and $B$, and for $A'$ with $\vartheta=n$ it gives only $B$. On $B$ the empty cells are $n$ and $1,\dots,n-k-1$. The request $n$, answered with a plus, gives $A'$. A request $j\le n-k-1$ erases every plus and leaves a single sign at $j$ and the minus at $n-1$; choose the sign at $j$ that minimizes $U^{[n-2]}_{h-1}$ of the board with that single sign. That minimum is at most $U^{[n-2]}_h(\emptyset)=S(n-2,h)$, and by Lemma~\ref{lem:two-cells}(b) the new board has value at most $1+S(n-2,h)$. So $U_h(A')\le\max\{k,U_{h-1}(B)\}$ and $U_h(B)\le\max\{k,U_{h-1}(A'),1+S(n-2,h)\}$. By the induction hypothesis $S(n-2,h)\le k-1$ for $h\le \tau_{k-1}-1$, and induction on $h$ gives $U_h(B)\le k$ for $h\le \tau_{k-1}-1$ and $U_h(A')\le k$ for $h\le \tau_{k-1}$. Hence $U_h(A_{k-1})\le k$ for $h\le \tau_{k-1}$, that is, $W(A_{k-1})\ge \tau_{k-1}+1$.

\emph{The order.} If for some $2\le i\le k-1$ the least of $W(A_1),\dots,W(A_i)$ were attained at some $j<i$, the ladder inequality would give $W(A_j)\ge1+W(A_j)$. So $W(A_1)>\dots>W(A_{k-1})$, and $W(A_0)\ge1+W(A_1)\ge1+(k-2)+\tau_{k-1}+1=\tau_k$.
\end{proof}

\subsection{Majority compositions and the diagonal}\label{app:diag}

A \emph{strategy of type $(n,m,s)$} stops within $m$ requests on an empty board of $n$ cells with at least $s$ signs against every labeler with full erasure; one exists exactly when $S(n,m)\ge s$. To \emph{play} an empty block is to run such a strategy inside it: a request inside the block erases, within the block, what full erasure on the block alone prescribes. A played block is a \emph{plus block} if at least half of its signs are pluses, and a \emph{minus block} otherwise; its majority sign occurs at least $\ceil{s/2}$ times.

\begin{lemma}[zigzag over blocks]\label{lem:zigzag-blocks}
If $S(n_0,m_0)\ge s_0$, then $S\big((2K+1)n_0,\,\tau_Km_0\big)\ge K\ceil{s_0/2}+s_0$ for every $K\ge0$.
\end{lemma}

\begin{proof}
Split the board into $2K+1$ blocks of $n_0$ cells and run the zigzag on blocks: play the middle block; after a plus block play the nearest empty block to its right, after a minus block the nearest empty block to its left; stop when $K+1$ blocks hold signs. The first request of a play erases every minus to its left and every plus to its right, and the later requests of that play change nothing outside the block. If a plus block $B$ has just been played, the next play lies right of $B$, and its first request erases the minuses of $B$ and every sign in the blocks it jumps over; from then on $B$ holds only its pluses, at least $\ceil{s_0/2}$ of them, until a later play to its left empties it. A minus block is symmetric. So after the first request of each play every other non-empty block holds one sign type, plus blocks lie left of minus blocks, and the blocks evolve as the cells do under the zigzag with $k=K$. Hence there are at most $\tau_K$ plays; at the end the last block holds at least $s_0$ signs and $K$ others at least $\ceil{s_0/2}$ each.
\end{proof}

Together with Lemma~\ref{lem:majority-rule}, this gives the binomial family: $S\big(\binom dk2^{d-k},\binom dk\big)\ge\binom dk2^{-k}$ for $0\le k\le d$. For $0<k<d$ use Lemma~\ref{lem:majority-rule} with a middle block of type $(d-1,k-1)$ and side blocks of type $(d-1,k)$: the cells number $\binom{d-1}{k-1}2^{d-k}+2\binom{d-1}{k}2^{d-1-k}=\binom dk2^{d-k}$, the requests $\binom dk$, and the signs at least $\frac12\binom{d-1}{k-1}2^{1-k}+\binom{d-1}k2^{-k}=\binom dk2^{-k}$.

\begin{proof}\textbf{of Proposition~\ref{prop:majority-limit}}
\emph{The limit.} Induct on the derivation; the base case is $2\le2n^\lambda$, and monotonicity keeps the inequality. For majority composition,
\[
\ceil{s_1/2}+s_2+1\le\tfrac12(s_1+1)+(s_2+1)\le n_1^{\lambda}m_1^{\mu}+2n_2^{\lambda}m_2^{\mu}\le2(n_1+2n_2)^{\lambda}(m_1+m_2)^{\mu},
\]
by H\"older's inequality with exponents $\lambda,\mu,\mu$ (which sum to $1$) for the triples $(n_1,m_1,\frac15)$ and $(2n_2,m_2,\frac45)$, because $5^{-\mu}=\frac12$ and $2^{\lambda}(\frac45)^{\mu}=1$. For a zigzag of blocks, $K\ceil{s_0/2}+s_0+1\le(\frac K2+1)(s_0+1)\le(\frac K2+1)2n_0^\lambda m_0^\mu$, and $\frac K2+1\le(2K+1)^{\lambda}\tau_K^{\mu}$: for $K\ge4$ the right side is at least $(2K)^\lambda(K^2/2)^\mu=2^{\lambda-\mu}K>0.81K$, and for $K=1,2,3$ it is $1.56,2.27,3.02$ against $1.5,2,2.5$.

\emph{The attained bound.} For $r\ge1$ let $C=\binom{5r}{r}$. The binomial family with $(d,k)=(5r,r)$ gives a block of type $(16^rC,\,C,\,C/2^r)$; Lemma~\ref{lem:zigzag-blocks} with $K=4\cdot16^r$ uses $(8\cdot16^r+1)16^rC\le N:=9\cdot256^rC$ cells and $(8\cdot256^r+2\cdot16^r+1)C\le N$ requests and keeps at least $2\cdot8^rC$ signs. The largest of the $5r+1$ terms of $(\frac15+\frac45)^{5r}$ is $C(256/3125)^r$, so $(3125/256)^r/(5r+1)\le C\le(3125/256)^r$. Hence $N\le9\cdot3125^r$ and $S(N,N)\ge2(3125/32)^r/(5r+1)=2(3125^r)^\gamma/(5r+1)$. For $n\ge28125$ take the largest $r$ with $9\cdot3125^r\le n$; then $3125^r>n/28125$, $5r+1\le\log_5n$ and $28125^\gamma<342$.
\end{proof}

\begin{lemma}[threshold blocks]\label{lem:threshold-blocks}
If $S(n_1,m_1)\ge s_1$, $S(n_2,m_2)\ge s_2$ and $S(n_3,m_3)\ge s_3$, then for every integer $0\le z\le s_2$,
\[
S\big(n_1+4n_2+2n_3,\ m_1+2m_2+m_3\big)\ \ge\ s_3+\min\big\{\ceil{s_1/2}+z+1,\ 2(s_2-z)\big\}.
\]
\end{lemma}

\begin{proof}
Use seven blocks $W^-,A^-,B^-,M,B^+,A^+,W^+$ of sizes $n_3,n_2,n_2,n_1,n_2,n_2,n_3$. Play $M$; suppose it is a plus block with $x\ge\ceil{s_1/2}$ pluses (a minus block is the mirror case, played on the left). Requests right of $M$ never erase a plus of $M$. Play $A^+$; it ends with $x_1$ pluses and $y_1$ minuses, $x_1+y_1\ge s_2$. If $x_1>z$, play $W^+$: the pluses of $M$ and $A^+$ stay, giving at least $x+z+1+s_3$ signs. If $x_1\le z$, then $y_1\ge s_2-z$; play $B^+$, which lies left of $A^+$ and right of $M$, so the minuses of $A^+$ and the pluses of $M$ stay. If $B^+$ ends with $x_2>z$ pluses, play $W^+$: at least $x+z+1+s_3$ signs. Otherwise it has at least $s_2-z$ minuses; play $W^-$, and the minuses of $B^+$ and $A^+$ stay: at least $2(s_2-z)+s_3$ signs. Each block is empty when its play starts, and every line uses at most $m_1+2m_2+m_3$ requests.
\end{proof}

\begin{proof}\textbf{of Theorem~\ref{thm:diag}}
In this proof $a=1-2b$. Put $w_1=3^{-1/b}$, $w_2=8\cdot6^{-1/b}$, $w_3=4\cdot2^{-1/b}$, $\Gamma=w_1+w_2+w_3>1$, $\omega_i=w_i/\Gamma$ and $\omega=\min_i\omega_i$. Since $w_1^b=\frac13$, $w_2^b=\frac23\,4^{-a}2^{-b}$ and $w_3^b=2^{-a}$,
\[
\tfrac13\,\omega_1^{1-b}+\tfrac23\,4^{-a}2^{-b}\,\omega_2^{1-b}+2^{-a}\,\omega_3^{1-b}=\sum_iw_i^{\,b}(w_i/\Gamma)^{1-b}=\Gamma^{b}>1. \tag{$\ast$}
\]
Write $\Pi(n,m)=n^{a}m^{b}$; on $n\le m\le n^2$, $\Pi(n,m)\le n$. Fix $K_0=32/\omega$, an integer $N_1\ge\max\{16/\omega,\ 4/(\omega(1-\Gamma^{-b})),\ 2\sqrt{K_0}\}$ and $c=1/N_1$. We show $S(n,m)\ge c\,\Pi(n,m)$ for $n\le m\le n^2$ by induction on $n$. For $n\le N_1$, $S(n,m)\ge1\ge cn\ge c\,\Pi(n,m)$. Let $n>N_1$.

If $m>n^2/K_0$, put $k=\floor{n/\sqrt{K_0}}$. Then $k\ge2$, $2k+1\le n$ (as $\sqrt{K_0}>9$) and $\tau_k\le k^2\le n^2/K_0<m$, so Theorem~\ref{thm:zigzag} gives $S(n,m)\ge k+1>n/\sqrt{K_0}\ge cn\ge c\,\Pi(n,m)$.

If $n\le m\le n^2/K_0$, put $n_1=\floor{\omega_1n}$, $m_1=\floor{\omega_1m}$, $n_2=\floor{\omega_2n/4}$, $m_2=\floor{\omega_2m/2}$, $n_3=\floor{\omega_3n/2}$, $m_3=\floor{\omega_3m}$. Then $n_1+4n_2+2n_3\le n$ and $m_1+2m_2+m_3\le m$. Since $\omega n>16$, $n_1\ge\omega_1n/2$, $n_2\ge\omega_2n/8$ and $n_3\ge\omega_3n/4$, all at least $2$. Each pair $(n_i,m_i)$ has $n_i<n$ and $n_i\le m_i\le n_i^2$: the first inequality because $m\ge n$, the second from $m\le\omega n^2/32$, which gives $m_1\le\omega_1^2n^2/4\le n_1^2$, $m_2\le\omega_2^2n^2/64\le n_2^2$ and $m_3\le\omega_3^2n^2/16\le n_3^2$. Put $\epsilon=4/(\omega n)\le\min\{\frac14,1-\Gamma^{-b}\}$; each of the six integers is at least $1-\epsilon$ times the number inside its floor, since that number is at least $\omega n/4$. As $a+b<1$, with $\Pi=\Pi(n,m)$,
\[
\begin{gathered}\Pi(n_1,m_1)\ge(1-\epsilon)\omega_1^{1-b}\Pi,\qquad\Pi(n_2,m_2)\ge(1-\epsilon)4^{-a}2^{-b}\omega_2^{1-b}\Pi,\\ \Pi(n_3,m_3)\ge(1-\epsilon)2^{-a}\omega_3^{1-b}\Pi,\end{gathered}
\]
so by $(\ast)$, $\frac13\Pi(n_1,m_1)+\frac23\Pi(n_2,m_2)+\Pi(n_3,m_3)\ge(1-\epsilon)\Gamma^b\Pi\ge\Pi$. By induction $s_i=\ceil{c\,\Pi(n_i,m_i)}$ are lower bounds for $S(n_i,m_i)$. Also $\Pi(n_1,m_1)\le\omega_1^{1-b}\Pi$, $\omega_1^{1-b}=3w_1\Gamma^{b-1}$ and $4^{-a}2^{-b}\omega_2^{1-b}=\frac32w_2\Gamma^{b-1}$, so $\Pi(n_1,m_1)/\Pi(n_2,m_2)\le2w_1/((1-\epsilon)w_2)=2^{1/b}/(4(1-\epsilon))\le2^{5/2}/3<2$. Hence $s_1\le2s_2$ and $X=\ceil{s_1/2}\le s_2$. With $z=\floor{(2s_2-X-1)/3}$ we have $0\le z\le s_2$, $X+z+1\ge\frac13(2s_2+2X)$ and $2(s_2-z)\ge\frac13(2s_2+2X+2)$. Lemma~\ref{lem:threshold-blocks} and monotonicity give
\[
\begin{aligned}S(n,m)&\ge s_3+\tfrac13(2s_2+2X)\ge s_3+\tfrac13s_1+\tfrac23s_2\\ &\ge c\big(\Pi(n_3,m_3)+\tfrac13\Pi(n_1,m_1)+\tfrac23\Pi(n_2,m_2)\big)\ge c\,\Pi(n,m).\end{aligned}
\]
The function $\Gamma$ increases with $b$, and $\Gamma(0.4301)=1.000145\ldots>1$; on the diagonal $S(n,n)\ge c\,n^{1-b}=c\,n^{0.5699}$. At $b=\mu$, $\Gamma(\mu)=\frac{13}5\,5^{-\log_23}+\frac45>1$ because $5^{\log_23}<13$, which follows from $3^{22}<2^{35}$ and $13^{22}>5^{35}$; so $1-b>\gamma$ is possible, and $S(n,m)\le Cn^\lambda m^\mu$ fails.
\end{proof}

\subsection{The labeler side}\label{app:labelers}

The labeler \emph{holds $(x,y)$ from $s$ for $h$ requests} if it can answer the next $h$ requests, with full erasure, so that $s$ and every later board have at most $x$ pluses and at most $y$ minuses; it holds $(x,y)$ on $n$ cells for $m$ requests if it does so from the empty board with $h=m$. $M(n,m)$, the largest number of signs of one type that the pointer can force within $m$ requests, is the least $\kappa$ for which the labeler holds $(\kappa,\kappa)$ on $n$ cells for $m$ requests. Then $\ceil{S/2}\le M\le S$, since a labeler that holds $(\kappa,\kappa)$ allows at most $2\kappa$ signs, and an optimal labeler holds $(S,S)$.

\begin{lemma}\label{lem:pairs-monotone}
If the labeler holds $(x,y)$ from $s$ for $h$ requests and $v\le s$, then it holds $(x,y)$ from $v$ for every $h'\le h$ requests.
\end{lemma}

\begin{proof}
Allow arbitrary erasure sets as in Lemma~\ref{lem:erase}. Call a board $0$-safe if it has at most $x$ pluses and $y$ minuses, and $h$-safe if it is $0$-safe and every request has an answer $(D,\sigma)$ leading to an $(h-1)$-safe board; by induction $h$-safe boards are $(h-1)$-safe. If $v\le s$ and $s$ is $h$-safe, take a request $j$ with $v_j=0$. If $s_j=0$, answer $(D\cap\{i:v_i\ne0\},\sigma)$, where $(D,\sigma)$ is a safe answer at $(s,j)$; the new board is $\le s^{j,D,\sigma}$. If $s_j\ne0$, erase nothing and write $s_j$; the new board is $\le s$. Induction on $h$ shows that $v$ is $h$-safe. Full erasure leads to a board $\le$ the board left by any other erasure, so safe answers can be taken with full erasure.
\end{proof}

\begin{lemma}[blocks]\label{lem:blocks}
Split $n=n_1+\dots+n_k$ cells into consecutive blocks, and let the labeler hold $(x_i,y_i)$ on $n_i$ cells for $m$ requests. Then $S(n,m)\le\max_{c}\big[\sum_{i<c}x_i+x_c+y_c+\sum_{i>c}y_i\big]$. In particular $S(kn,m)\le(k+1)M(n,m)$ for $k\ge1$.
\end{lemma}

\begin{proof}
Let $u_i$ be the number of requests made so far in block $i$. The labeler keeps the invariant that it holds $(x_i,y_i)$ from the signs now in block $i$ for $m-u_i$ requests. A request in block $i$ acts inside it as full erasure on the block alone, and the labeler answers so as to keep the invariant there; in every other block the request only removes signs, and Lemma~\ref{lem:pairs-monotone} keeps the invariant. Every plus lies left of every minus; let $c$ be the block of the leftmost minus ($c=k$ if there is none). Blocks before $c$ hold no minus and blocks after $c$ no plus. For the last claim hold $(M,M)$ in each of $k$ blocks of $n$ cells.
\end{proof}

\begin{proposition}[simple labelers]\label{prop:simple-labelers}
Let $n\ge6$ and $m\ge n$. Each of three deterministic labelers $\ell$ allows the pointer at least $\ceil{n/2}-1$ signs within $m$ requests: (i) a labeler whose answer depends only on the requested cell; (ii) a labeler whose answer depends only on the two counts on the board after the erasure; (iii) the labeler built in the proof of Theorem~\ref{thm:zigzag} (the bound $S(n,\tau_k-1)=k$), continued in any way.
\end{proposition}

\begin{proof}
It suffices to reach the bound within $n$ requests. (i) Let $P$ be the set of cells answered with a plus. The cells of $P$, requested in increasing order, keep their pluses, and the other cells, requested in decreasing order, keep their minuses; one of the two sets has at least $\ceil{n/2}$ cells. (ii) While the gap between the top plus and the bottom minus is nonempty, a request in it erases nothing, and the pointer knows the next sign in advance: if it is a plus it requests the leftmost cell of the gap, otherwise the rightmost. The gap loses one cell per request, so the pointer keeps all of its first $n$ signs. (iii) With $k=\floor{(n-1)/2}$, that labeler answers the request $n-k$ on the empty board with a plus, the request $n-k+j$ on $A_j$ with a plus for $1\le j\le k-2$, and the request $n$ on $A_{k-1}$ with a plus. These $k$ requests leave $k=\ceil{n/2}-1$ signs.
\end{proof}

The \emph{balance bound} (B) asserts that there are $\eta,c_0\ge0$ and $C_0>0$ with $M(n,m)\le\eta S(n,m)+c_0\sqrt m$ whenever $n\ge C_0\sqrt m$.

\begin{proposition}\label{prop:balance}
(a) If (B) holds with $\eta<1$, then $\eta\ge\frac12$, and for every integer $k\ge2$ with $(k+1)\eta<k$ and $a_k=\log_k((k+1)\eta)\in(0,1)$ there is $C_k$ with $S(n,m)\le C_kn^{a_k}m^{(1-a_k)/2}$ for all $n,m\ge1$; so $S(n,n)\le C_kn^{(1+a_k)/2}$, and for $\frac12<d\le1$ the diagonal exponent is below $d$ as soon as $\eta<\sup_{k\ge2}k^{2d-1}/(k+1)$; this supremum is $0.77883\ldots$ for $d=\dstar$ (at $k=14$) and $0.72246\ldots$ for $d=0.95$ (at $k=9$).
(b) If $S(n,n)\ge c\,n^{d}$ for all $n$, with $c>0$ and $\frac12<d\le1$, then (B) fails for every $\eta<\sup_{k\ge2}k^{2d-1}/(k+1)$, whatever $c_0$ and $C_0$ are.
\end{proposition}

\begin{proof}
(a) For $n\ge2^m-1$ the pointer bisects the gap between the stacks: each request is at a middle cell of the gap, erases nothing, and leaves at least $\floor{(g-1)/2}$ of its $g$ cells on the safe side of the new sign. So $S(n,m)=m$ and $M\ge\ceil{m/2}$ there, and (B) at $n=2^m$ for large $m$ forces $\eta\ge\frac12$. Hence $(k+1)\eta\ge\frac32$. For $n'\ge C_0\sqrt m$, Lemma~\ref{lem:blocks} and (B) give $S(kn',m)+c_1\le(k+1)\eta\,(S(n',m)+c_1)$ with $c_1=(k+1)c_0\sqrt m/((k+1)\eta-1)$. Put $n_0=\ceil{C_0\sqrt m}$, so $c_1\le c_2n_0$ for a constant $c_2$. For $n\ge n_0$ take $j\ge0$ least with $n\le k^jn_0$; then $k^j\le kn/n_0$ and $((k+1)\eta)^j=(k^j)^{a_k}$, so $S(n,m)\le S(k^jn_0,m)\le((k+1)\eta)^j(1+c_2)n_0\le k^{a_k}(1+c_2)n^{a_k}n_0^{1-a_k}$. For $n<n_0$, $S(n,m)\le n\le n^{a_k}n_0^{1-a_k}$. Since $n_0\le(C_0+1)\sqrt m$, both cases give the bound. The diagonal exponent $(1+a_k)/2$ is below $d$ exactly when $\eta<k^{2d-1}/(k+1)$.

(b) Fix $\eta$ below the supremum, $c_0$, $C_0$, and $k\ge2$, $\eps>0$ with $(1-\eps)k^{2d-1}/(k+1)\ge\eta+\eps$. Let $K\ge\max\{1,C_0\}$ be fixed below. For large $m$ put $n_0=\ceil{K\sqrt m}$, let $J$ be the largest integer with $k^Jn_0\le m$, and $n_i=k^in_0$. Then $k^J\le\sqrt m/K$ and $n_J>m/k$, so
\[
\prod_{i<J}\frac{S(n_{i+1},m)}{S(n_i,m)}=\frac{S(n_J,m)}{S(n_0,m)}\ge\frac{S(n_J,n_J)}{n_0}\ge\frac{c\,k^{-d}m^{d}}{2K\sqrt m}\ge\frac{c\,k^{-d}}{2K}\big(Kk^{J}\big)^{2d-1}.
\]
The $J$-th root of the right side tends to $k^{2d-1}$, so for large $m$ some $i<J$ has $S(kn_i,m)\ge(1-\eps)k^{2d-1}S(n_i,m)$, and Lemma~\ref{lem:blocks} gives $M(n_i,m)\ge S(kn_i,m)/(k+1)\ge(\eta+\eps)S(n_i,m)$. Theorem~\ref{thm:diag} applies at $(n_0,m)$, since $n_0\le m\le n_0^2$, so $S(n_i,m)\ge S(n_0,m)\ge c'K^{1-2b}\sqrt m$ with $1-2b>0$. Choosing $K$ with $\eps c'K^{1-2b}>c_0$ gives $M(n_i,m)>\eta S(n_i,m)+c_0\sqrt m$ at $n_i\ge C_0\sqrt m$.
\end{proof}

\section{The labeler of Theorem~\ref{thm:labeler}}\label{app:labeler}

In this appendix $\alpha=0.015$ and $\beta=0.935$; they are not the constants of Theorem~\ref{thm:DF}. Signs are $\sigma\in\{+1,-1\}$, and every copy of the labeler erases every sign it may erase, as in (F3). The labeler extends that of \citet[Section~4]{dai2026}.

\subsection{The labeler}

Fix $\mu\ge1$ and $Z>0$. There are two \emph{cases}, $c\in\{\mathrm{i},\mathrm{ii}\}$. Case $c$ has an integer $p_c\ge1$, breakpoints $0=z_{c,0}<z_{c,1}<\dots<z_{c,p_c}=Z$, curve nodes $r_{c,k}\in(0,1]$ for $0\le k\le p_c$ with $r_{c,p_c}=1$, an index $\hat k_c\in\{1,\dots,p_c\}$ with $\hat z_c=z_{c,\hat k_c}$ and $\hat\rho_c=r_{c,\hat k_c}/\hat z_c$, \emph{curve triples} $(\kappa^0_{c,k},A^0_{c,k},B^0_{c,k})$ for $0\le k\le p_c$, and \emph{wedge triples} $(\kappa^1_{c,k},A^1_{c,k},B^1_{c,k})$ for $0\le k\le\hat k_c$. Let $r^*_c$ and $\kappa^0_c,A^0_c,B^0_c$ interpolate their nodes linearly on $[0,Z]$, put $r^*_c(z)=z/Z$ for $z>Z$, and let $\kappa^1_c,A^1_c,B^1_c$ interpolate their nodes linearly on $[0,\hat z_c]$. A \emph{bias} is a real number $b$.

The labeler $\mathcal L(I,b)$ on a dyadic interval $I$ of $n$ cells, a \emph{copy}, writes $+$ if $b\ge0$ and $-$ if $b<0$ when $n=1$. A copy on $n\ge2$ cells passes each request it answers to exactly one copy it started, which answers it too; the one-cell copy at the end of this chain writes the sign. When $n\ge2$ the copy runs epochs $e=1,2,\dots$, and epoch $e$ is $\mathcal E(I,b,\tau_e)$, where $\tau_e$ is the number of requests that $\mathcal L(I,b)$ answered before epoch $e$. Let $I_L$ and $I_R$ be the left and right halves of $I$. In an epoch, the half that receives the first request of the epoch is $I_F$, the other half is $I_S$, and $\sigma_F=+1$ if $I_F=I_L$ and $\sigma_F=-1$ if $I_F=I_R$.

\emph{Phase 1 of $\mathcal E(I,b,\tau)$.} Fresh copies $\mathcal L(I_F,b+\sigma_F\ln\mu)$ and $\mathcal L(I_S,b)$, the \emph{phase-1 copies}, each started at the first request it answers, answer requests in their halves. Let $t_F,t_S$ be the numbers of requests they have answered, $t_h=\max\{t_F,t_S\}$ and $t_l=\min\{t_F,t_S\}$; when $t_h\ge1$ the \emph{state} is $(z,r)=(\tau/t_h,\,t_l/t_h)$. Consider a request of phase~1 in a half $J$, with the counts and the state taken before it. If the count of $J$ is strictly smaller than that of the other half, let $c=\mathrm{i}$ if $J=I_S$ and $c=\mathrm{ii}$ if $J=I_F$. If then $(t_l+1)/t_h\ge r^*_c(z)$, the \emph{trigger} fires: phase~1 ends, no phase-1 copy answers this request, and this \emph{trigger request} is the first request of phase~2, with \emph{case} $c$ and \emph{trigger state} $(z,r)$. Otherwise the phase-1 copy on $J$ answers the request, which is a \emph{light step}. Every other request, the first of an epoch included, is answered by the phase-1 copy on its half and is a \emph{heavy step}. For $z>Z$ the test fails, since $r^*_c(z)=z/Z>1\ge(t_l+1)/t_h$; so the trigger fires only with $z\le Z$.

\emph{Phase 2.} Let $c$, $t_h$, $t_l$ and $(z,r)$ be those of the trigger. The \emph{light half} $I_l$ is the half of the trigger request, the \emph{heavy half} $I_h$ is the other, and $\sigma_l=+1$ if $I_l=I_L$ and $\sigma_l=-1$ if $I_l=I_R$. If $r>r^*_c(z)$, $z\le\hat z_c$ and $\hat\rho_cz>r^*_c(z)$, put $\theta=\min\{1,(r-r^*_c(z))/(\hat\rho_cz-r^*_c(z))\}$; otherwise $\theta=0$. The \emph{triple} of the trigger is
\[
(\kappa,A,B)=(1-\theta)\bigl(\kappa^0_c(z),A^0_c(z),B^0_c(z)\bigr)+\theta\bigl(\kappa^1_c(z),A^1_c(z),B^1_c(z)\bigr),
\]
without the second term if $\theta=0$. Fresh copies $\mathcal L(I_h,b+\sigma_l\ln A)$ and $\mathcal L(I_l,b+\sigma_l\ln B)$, the \emph{phase-2 copies}, each started at the first request it answers, answer the requests in their halves among the next $L=\max\{1,\floor{\kappa t_h}\}$ requests that $\mathcal L(I,b)$ answers, the first of which is the trigger request. Then the epoch ends.

For the game on $n$ cells the labeler is $\mathcal L([N],0)$ with $N=2^{\ceil{\log_2n}}$, and the pointer requests only the first $n$ cells.

The labeler of \citet{dai2026} is close to the case $\mu=1$ with one curve $r^*(z)=\max\{\rho,z/\delta\}$, constant $\kappa$ and bias factor, the test made after the light step, and one fresh copy on all of $I$ in phase~2. Here no copy starts a copy on its own interval. A heavy step moves the state along a ray through the origin, so for $z<\hat z_c$ it may enter the \emph{wedge} $r^*_c(z)<r<\hat\rho_cz$; a light step never ends there (Lemma~\ref{lem:lab-states}), and $\theta$ measures the position of a trigger state in the wedge.

\subsection{Conditions and certificate}

Let $q=1/(1-\beta)$, $H(x,y)=(x^q+y^q)^{1/q}$ for $x,y\ge0$, $F\ge1$ and $\eta=(Z+4)/F$. Each case has a \emph{pattern} $(c_H,c_L,c_{Hd},c_{Li})$, equal to $(\mu,1,1/\mu,1)$ in case i and to $(1,1/\mu,1,\mu)$ in case ii, and we put
\[
f_c(z,r)=\frac{K_pz^\beta+c_H+c_Lr^\beta}{(z+1+r)^\beta},\qquad g_c(z,r)=\frac{K_pz^\beta+c_{Hd}+c_{Li}r^\beta}{(z+1+r)^\beta}.
\]
The \emph{envelope} of case $c$ is $\bar R_c(z)=\max\{r^*_c(z),\hat\rho_cz\}$ for $0\le z\le\hat z_c$ and $\bar R_c(z)=r^*_c(z)$ for $z>\hat z_c$.
\begin{itemize}
\item[(N1)] $0<\alpha\le\beta<1$, $Z>0$, $F\ge1$, $0<K_p<1$, $K_p<K_t<D\le2^\alpha$ and $1\le\mu\le2^\alpha$;
\item[(N2)] for each case, the breakpoints, the curve nodes and $\hat k_c$ are as above, every node $\kappa^0_{c,k}$ and $\kappa^1_{c,k}$ lies in $[(Z+3)/F,1)$, every node $A^0_{c,k}$ and $A^1_{c,k}$ is at least $D$, and every node $B^0_{c,k}$ and $B^1_{c,k}$ is positive;
\item[(R1)] $r_{c,k}\hat z_c\le r_{c,\hat k_c}z_{c,k}$ for each case and $1\le k<\hat k_c$;
\item[(R2)] $r_{c,k}z_{c,k+1}\ge r_{c,k+1}z_{c,k}$ for each case and $\hat k_c\le k<p_c$;
\item[(C1)] $H(K_t,1/\mu)\le D$ and $H(K_p,\mu)\le D$;
\item[(C2f)] for each case, $f_c(z,r)\le D$ for $0\le z\le Z$ and $0\le r\le r^*_c(z)$;
\item[(C2g)] for each case, $g_c(z,r)\le D$ for $0\le z\le Z$ and $0\le r\le\min\{1,\bar R_c(z)\}$;
\item[(C2t)] for each case, $f_c(z,r)\le D$ and $g_c(z,r)\le D$ for $z\ge Z$ and $0\le r\le1$;
\item[(S0)] for each case, every $z\in[0,Z]$ and every $r$ with $\max\{0,r^*_c(z)-\eta\}\le r\le r^*_c(z)$, with $(\kappa,A,B)=(\kappa^0_c(z),A^0_c(z),B^0_c(z))$ and $W=z+1+r+\kappa$:
\begin{itemize}
\item[(a)] $K_pz^\beta+c_H+\kappa^\beta/A\le(1-1/F)K_pW^\beta$;
\item[(b)] $K_pz^\beta+c_{Li}r^\beta+B\kappa^\beta\le(1-1/F)K_pW^\beta$;
\item[(c1)] $K_pz^\beta+c_H+c_Lr^\beta+\kappa^\beta/B\le(1-1/F)K_tW^\beta$;
\item[(c2)] $K_pz^\beta+c_H+H(1/A,1/B)\kappa^\beta\le(1-1/F)K_tW^\beta$;
\item[(b2)] $K_pz^\beta+c_{Li}r^\beta+H(A,B)\kappa^\beta\le(1-1/F)K_tW^\beta$;
\item[(d)] $f_c(z,r)^q+A^{-q}+B^{-q}\le D^q$;
\end{itemize}
\item[(S1)] for each case, every $z\in[0,\hat z_c]$ with $\hat\rho_cz\ge r^*_c(z)$ and every $\theta\in[0,1]$, with $r=r^*_c(z)+\theta(\hat\rho_cz-r^*_c(z))$, $(\kappa,A,B)=(1-\theta)(\kappa^0_c(z),A^0_c(z),B^0_c(z))+\theta(\kappa^1_c(z),A^1_c(z),B^1_c(z))$ and $W=z+1+r+\kappa$: (a), (b), (c2) and (b2) of (S0) hold for these values, and
\begin{itemize}
\item[(d$'$)] $\bigl((K_pz^\beta+c_H)/(z+1+r)^\beta\bigr)^q+A^{-q}+B^{-q}\le D^q$.
\end{itemize}
\end{itemize}
Four elementary facts are used. (H) For $x_i,X_i\ge0$, $x_1X_1^\beta+x_2X_2^\beta\le H(x_1,x_2)(X_1+X_2)^\beta$ and $x_1X_1^\beta+x_2X_2^\beta+x_3X_3^\beta\le(x_1^q+x_2^q+x_3^q)^{1/q}(X_1+X_2+X_3)^\beta$, by H\"older's inequality with exponents $q$ and $1/\beta$. (X) A request in $I_L$ erases every $+$ in $I_R$, and a request in $I_R$ erases every $-$ in $I_L$, since every cell of $I_R$ lies right of every cell of $I_L$. (P) For each case, $\bar R_c(z)/z$ is nonincreasing on $(0,\infty)$; hence, for $0<\lambda<1$, $z\ge0$ and $r\ge0$, $r<\bar R_c(z)$ implies $\lambda r<\bar R_c(\lambda z)$. (P$'$) For each case, $\bar R_c(z)\ge z/Z$ for $z>0$, $0<r^*_c\le1$ on $[0,Z]$, and $r^*_c\le\bar R_c$.

\emph{Proof of (P) and (P$'$).} Drop the index $c$. On $(0,z_1]$, $r^*(z)/z=r_0/z+(r_1-r_0)/z_1$ is nonincreasing because $r_0>0$, and $z_1\le\hat z$, so $\bar R(z)/z=\max\{r^*(z)/z,\hat\rho\}$ is nonincreasing there. On $[z_1,\hat z]$, (R1) and $r_{\hat k}=\hat\rho\hat z$ give $r_k\le\hat\rho z_k$ at the nodes, so $r^*(z)\le\hat\rho z$ by linearity and $\bar R(z)/z=\hat\rho$. On $[z_k,z_{k+1}]$ with $\hat k\le k<p$, $\bar R=r^*=a+b'z$ with $a=(r_kz_{k+1}-r_{k+1}z_k)/(z_{k+1}-z_k)\ge0$ by (R2), so $\bar R(z)/z=a/z+b'$ is nonincreasing. On $[Z,\infty)$, $\bar R(z)/z=1/Z$. These intervals cover $(0,\infty)$ and consecutive ones share an endpoint, so $\bar R(z)/z$ is nonincreasing on $(0,\infty)$. For $z>0$ then $\lambda r<\lambda\bar R(z)=\lambda z\,\bar R(z)/z\le\lambda z\,\bar R(\lambda z)/(\lambda z)=\bar R(\lambda z)$, and for $z=0$, $\lambda r\le r<\bar R(0)$. For (P$'$): $\bar R(z)/z$ is nonincreasing and equals $1/Z$ on $[Z,\infty)$; the curve nodes lie in $(0,1]$ and $r^*$ is linear between them; the last part is the definition of $\bar R$.

\begin{proposition}\label{prop:labeler-cert}
Let $K_p=0.8434$, $K_t=0.9116$, $D=1.010451$, $\mu=1.00455$, $F=10^{10}$ and $Z=14$, so that $\eta=1.8\cdot10^{-9}$. With the constants $\alpha,\beta$ of this appendix and the nodes of Tables~\ref{tab:labeler} and~\ref{tab:labeler-ii} ($p_{\mathrm i}=72$, $\hat k_{\mathrm i}=33$, $\hat z_{\mathrm i}=0.346$, $\hat\rho_{\mathrm i}=0.12$; $p_{\mathrm{ii}}=68$, $\hat k_{\mathrm{ii}}=31$, $\hat z_{\mathrm{ii}}=0.294$, $\hat\rho_{\mathrm{ii}}=0.11$), all the conditions above hold.
\end{proposition}

(N1), (N2), (R1) and (R2) are exact rational comparisons, except $D\le2^\alpha$ and $\mu\le2^\alpha$, which, like (C1), are checked in ball arithmetic. Two independent programs check the other conditions. The first checks (S0) by bisection in $z$: on a $z$-interval inside a piece, $r^*_c$, $\kappa^0_c$, $A^0_c$ and $B^0_c$ are linear and are enclosed by their values at the ends, and $r$ by an interval that covers $[\max\{0,r^*_c-\eta\},r^*_c]$. It checks (S1) by bisection in $(z,\theta)$ on $[z_{c,k},z_{c,k+1}]\times[0,1]$ for $k<\hat k_c$; there $r$ and the blended triple are bilinear and are enclosed by their corner values, a box is discarded only if $\hat\rho_cz<r^*_c(z)$ at both ends of its $z$-interval, and $r$ is enlarged where this difference changes sign. It checks (C2f) and (C2g) by bisection in $(z,r)$, discarding a box only if it misses the domain, and (C2t) by bisection on $[Z,20]\times[0,1]$, while for $z\ge20$ both functions are at most $K_p+2\mu\,20^{-\beta}<D$. Powers of intervals that contain $0$ are bounded by monotonicity. A second program, written from the definitions and the tables alone, uses its own enclosures: (S1) on the exact part of each piece where $\hat\rho_cz\ge r^*_c(z)$, (C2f) and (C2g) in variables $(z,t)$ with $r$ equal to $t$ times the upper limit of $r$, so that no box is discarded, and (C2t) through the bound $K_p+(x+y)/(Z+1)^\beta$, where $x,y$ are the two pattern entries of the function. The first uses ball arithmetic at $160$ bits ($155{,}414$ boxes in case i and $24{,}972$ in case ii), the second interval arithmetic at $200$ bits ($150{,}202$ boxes), and both certify every condition. The second program and the nodes of the tables, in machine-readable form, are in the \ancfiles. The second rejects $10$ of $13$ perturbed tuples (for example $\mu=1$, which fails (C1)); the other $3$ pass, among them case ii with its wedge triples replaced by the curve triples, while the same replacement in case i is rejected. A floating-point scan puts the smallest slack of (C2f), (C2g), (S0) and (S1) at $1.3\cdot10^{-3}$ in logarithm; $D\le2^\alpha$ and the first part of (C1) hold with slack $4.4\cdot10^{-7}$ and $7.7\cdot10^{-6}$ in logarithm, by the choice of $D$ and $K_t$.

\begin{table}[p]
\centering\fontsize{7}{8.2}\selectfont
\setlength{\tabcolsep}{5pt}
\renewcommand{\arraystretch}{0.85}
\begin{tabular}{@{}r|ll|lll|lll@{}}
\toprule
$k$ & $z_{\mathrm{i},k}$ & $r_{\mathrm{i},k}$ & $\kappa^0_{\mathrm{i},k}$ & $A^0_{\mathrm{i},k}$ & $B^0_{\mathrm{i},k}$ & $\kappa^1_{\mathrm{i},k}$ & $A^1_{\mathrm{i},k}$ & $B^1_{\mathrm{i},k}$\\
\midrule
0 & 0 & 0.000000001 & 0.42659 & 2.74418 & 2.57611 & 0.42659 & 2.74419 & 2.57611\\
1 & 0.01 & 0.000000001 & 0.43595 & 2.70550 & 2.53568 & 0.44033 & 2.68421 & 2.51201\\
2 & 0.02 & 0.000000001 & 0.44690 & 2.66215 & 2.48946 & 0.45629 & 2.61991 & 2.44194\\
3 & 0.03 & 0.000000001 & 0.45883 & 2.61731 & 2.44104 & 0.47423 & 2.55346 & 2.36835\\
4 & 0.04 & 0.000000001 & 0.47161 & 2.57135 & 2.39094 & 0.49451 & 2.48479 & 2.29080\\
5 & 0.05 & 0.000000001 & 0.48573 & 2.52453 & 2.33924 & 0.51779 & 2.41336 & 2.20798\\
6 & 0.06 & 0.000000001 & 0.50116 & 2.47527 & 2.28249 & 0.54514 & 2.33807 & 2.11738\\
7 & 0.07 & 0.000000001 & 0.51716 & 2.42770 & 2.23011 & 0.57839 & 2.25695 & 2.01385\\
8 & 0.08 & 0.000000001 & 0.53568 & 2.37755 & 2.17186 & 0.62183 & 2.16608 & 1.88393\\
9 & 0.09 & 0.000000001 & 0.55512 & 2.32502 & 2.10931 & 0.68245 & 2.05434 & 1.65816\\
10 & 0.1 & 0.000000001 & 0.57924 & 2.27157 & 2.04330 & 0.71036 & 2.01777 & 1.52006\\
11 & 0.11 & 0.000000001 & 0.60596 & 2.21438 & 1.96908 & 0.71036 & 2.01698 & 1.51720\\
12 & 0.115 & 0.000000001 & 0.62105 & 2.18418 & 1.92775 & 0.71032 & 2.01665 & 1.51581\\
13 & 0.12 & 0.000000001 & 0.63793 & 2.15267 & 1.88224 & 0.71026 & 2.01635 & 1.51443\\
14 & 0.125 & 0.000000001 & 0.65662 & 2.11929 & 1.83054 & 0.71018 & 2.01608 & 1.51307\\
15 & 0.13 & 0.000000001 & 0.67826 & 2.08372 & 1.76880 & 0.71008 & 2.01585 & 1.51173\\
16 & 0.135 & 0.000000001 & 0.70328 & 2.04496 & 1.68753 & 0.70996 & 2.01565 & 1.51041\\
17 & 0.14 & 0.000000001 & 0.73239 & 2.00408 & 1.55388 & 0.70981 & 2.01549 & 1.50910\\
18 & 0.15 & 0.001242 & 0.74263 & 1.98856 & 1.50698 & 0.70948 & 2.01523 & 1.50653\\
19 & 0.16 & 0.002894 & 0.74076 & 1.98952 & 1.51174 & 0.70907 & 2.01509 & 1.50401\\
20 & 0.17 & 0.004656 & 0.73864 & 1.99080 & 1.51684 & 0.70860 & 2.01504 & 1.50154\\
21 & 0.18 & 0.006493 & 0.73632 & 1.99231 & 1.52220 & 0.70808 & 2.01508 & 1.49912\\
22 & 0.19 & 0.008389 & 0.73385 & 1.99402 & 1.52781 & 0.70750 & 2.01521 & 1.49674\\
23 & 0.2 & 0.010333 & 0.73125 & 1.99589 & 1.53363 & 0.70687 & 2.01542 & 1.49440\\
24 & 0.21 & 0.012316 & 0.72854 & 1.99792 & 1.53966 & 0.70620 & 2.01570 & 1.49210\\
25 & 0.22 & 0.014335 & 0.72573 & 2.00008 & 1.54588 & 0.70548 & 2.01605 & 1.48983\\
26 & 0.23 & 0.016383 & 0.72283 & 2.00236 & 1.55228 & 0.70473 & 2.01646 & 1.48759\\
27 & 0.24 & 0.018458 & 0.71987 & 2.00476 & 1.55887 & 0.70394 & 2.01693 & 1.48538\\
28 & 0.25 & 0.020556 & 0.71683 & 2.00726 & 1.56564 & 0.70311 & 2.01747 & 1.48319\\
29 & 0.26 & 0.022676 & 0.71374 & 2.00986 & 1.57258 & 0.70225 & 2.01805 & 1.48103\\
30 & 0.28 & 0.026968 & 0.70741 & 2.01530 & 1.58697 & 0.70044 & 2.01937 & 1.47678\\
31 & 0.3 & 0.031321 & 0.70091 & 2.02105 & 1.60204 & 0.69852 & 2.02087 & 1.47261\\
32 & 0.32 & 0.035724 & 0.69428 & 2.02706 & 1.61778 & 0.69650 & 2.02254 & 1.46850\\
33 & 0.346 & 0.04152 & 0.68549 & 2.03525 & 1.63933 & 0.69376 & 2.02492 & 1.46326\\
34 & 0.38 & 0.0456 & 0.68100 & 2.03969 & 1.65028 &  &  & \\
35 & 0.42 & 0.0504 & 0.67552 & 2.04531 & 1.66363 &  &  & \\
36 & 0.46 & 0.0552 & 0.66987 & 2.05128 & 1.67746 &  &  & \\
37 & 0.5 & 0.06 & 0.66412 & 2.05756 & 1.69178 &  &  & \\
38 & 0.55 & 0.066 & 0.65721 & 2.06499 & 1.70989 &  &  & \\
39 & 0.6 & 0.072 & 0.64940 & 2.07421 & 1.72966 &  &  & \\
40 & 0.65 & 0.078 & 0.64197 & 2.08289 & 1.74971 &  &  & \\
41 & 0.7 & 0.084 & 0.63454 & 2.09169 & 1.77051 &  &  & \\
42 & 0.8 & 0.096 & 0.61982 & 2.10937 & 1.81427 &  &  & \\
43 & 0.9 & 0.108 & 0.60552 & 2.12644 & 1.86072 &  &  & \\
44 & 0.948 & 0.11376 & 0.56610 & 2.20594 & 1.93942 &  &  & \\
45 & 1 & 0.115993 & 0.56513 & 2.21115 & 1.93757 &  &  & \\
46 & 1.05 & 0.11819 & 0.56220 & 2.21987 & 1.93899 &  &  & \\
47 & 1.1 & 0.120398 & 0.55917 & 2.22886 & 1.94062 &  &  & \\
48 & 1.15 & 0.122614 & 0.55616 & 2.23786 & 1.94226 &  &  & \\
49 & 1.2 & 0.124841 & 0.55307 & 2.24712 & 1.94408 &  &  & \\
50 & 1.25 & 0.127076 & 0.55000 & 2.25639 & 1.94590 &  &  & \\
51 & 1.3 & 0.129321 & 0.54688 & 2.26582 & 1.94783 &  &  & \\
52 & 1.35 & 0.131575 & 0.54376 & 2.27535 & 1.94981 &  &  & \\
53 & 1.45 & 0.136108 & 0.53755 & 2.29458 & 1.95383 &  &  & \\
54 & 1.55 & 0.140675 & 0.53133 & 2.31411 & 1.95797 &  &  & \\
55 & 1.65 & 0.145274 & 0.52516 & 2.33386 & 1.96216 &  &  & \\
56 & 1.75 & 0.149904 & 0.51893 & 2.35403 & 1.96658 &  &  & \\
57 & 1.85 & 0.154564 & 0.51297 & 2.37405 & 1.97064 &  &  & \\
58 & 1.95 & 0.159251 & 0.50698 & 2.39437 & 1.97482 &  &  & \\
59 & 2.1 & 0.166332 & 0.49814 & 2.42519 & 1.98104 &  &  & \\
60 & 2.25 & 0.173471 & 0.48947 & 2.45641 & 1.98717 &  &  & \\
61 & 2.4 & 0.180657 & 0.48106 & 2.48772 & 1.99295 &  &  & \\
62 & 2.6 & 0.190318 & 0.47010 & 2.53009 & 2.00047 &  &  & \\
63 & 2.8 & 0.2 & 0.46010 & 2.57075 & 2.00600 &  &  & \\
64 & 3.5 & 0.25 & 0.36768 & 2.79208 & 2.18797 &  &  & \\
65 & 4.2 & 0.3 & 0.33775 & 2.89930 & 2.24359 &  &  & \\
66 & 5.6 & 0.4 & 0.27447 & 2.49650 & 2.34337 &  &  & \\
67 & 7 & 0.5 & 0.22067 & 2.60000 & 2.43774 &  &  & \\
68 & 8.4 & 0.6 & 0.17368 & 2.60000 & 2.53112 &  &  & \\
69 & 9.8 & 0.7 & 0.13198 & 2.00000 & 2.62834 &  &  & \\
70 & 11.2 & 0.8 & 0.09471 & 2.00000 & 2.73592 &  &  & \\
71 & 12.6 & 0.9 & 0.06144 & 2.00000 & 2.86562 &  &  & \\
72 & 14 & 1 & 0.03221 & 2.00000 & 3.00000 &  &  & \\
\bottomrule
\end{tabular}
\caption{Nodes of case i in Proposition~\ref{prop:labeler-cert} (exact decimals; $p_{\mathrm{i}}=72$, $\hat k_{\mathrm{i}}=33$; wedge triples for $k\le\hat k_{\mathrm{i}}$ only).}
\label{tab:labeler}
\end{table}
\begin{table}[p]
\centering\fontsize{7}{8.2}\selectfont
\setlength{\tabcolsep}{5pt}
\renewcommand{\arraystretch}{0.85}
\begin{tabular}{@{}r|ll|lll|lll@{}}
\toprule
$k$ & $z_{\mathrm{ii},k}$ & $r_{\mathrm{ii},k}$ & $\kappa^0_{\mathrm{ii},k}$ & $A^0_{\mathrm{ii},k}$ & $B^0_{\mathrm{ii},k}$ & $\kappa^1_{\mathrm{ii},k}$ & $A^1_{\mathrm{ii},k}$ & $B^1_{\mathrm{ii},k}$\\
\midrule
0 & 0 & 0.000000001 & 0.43575 & 2.69684 & 2.52215 & 0.43575 & 2.69683 & 2.52215\\
1 & 0.01 & 0.000000001 & 0.44566 & 2.65785 & 2.48113 & 0.45011 & 2.63754 & 2.45823\\
2 & 0.02 & 0.000000001 & 0.45738 & 2.61385 & 2.43369 & 0.46700 & 2.57335 & 2.38747\\
3 & 0.03 & 0.000000001 & 0.47026 & 2.56807 & 2.38368 & 0.48615 & 2.50657 & 2.31238\\
4 & 0.04 & 0.000000001 & 0.48415 & 2.52094 & 2.33154 & 0.50807 & 2.43702 & 2.23222\\
5 & 0.05 & 0.000000001 & 0.49964 & 2.47269 & 2.27725 & 0.53364 & 2.36389 & 2.14498\\
6 & 0.06 & 0.000000001 & 0.51656 & 2.42198 & 2.21813 & 0.56444 & 2.28560 & 2.04653\\
7 & 0.07 & 0.000000001 & 0.53518 & 2.37193 & 2.16058 & 0.60354 & 2.19898 & 1.92687\\
8 & 0.08 & 0.000000001 & 0.55620 & 2.31817 & 2.09246 & 0.65529 & 2.09516 & 1.74684\\
9 & 0.09 & 0.000000001 & 0.58010 & 2.26311 & 2.02659 & 0.70191 & 2.02759 & 1.52644\\
10 & 0.095 & 0.000000001 & 0.59353 & 2.23398 & 1.98845 & 0.70208 & 2.02698 & 1.52491\\
11 & 0.1 & 0.000000001 & 0.60804 & 2.20371 & 1.94735 & 0.70222 & 2.02641 & 1.52341\\
12 & 0.105 & 0.000000001 & 0.62418 & 2.17213 & 1.90224 & 0.70234 & 2.02589 & 1.52193\\
13 & 0.11 & 0.000000001 & 0.64240 & 2.13890 & 1.85130 & 0.70243 & 2.02541 & 1.52047\\
14 & 0.115 & 0.000000001 & 0.66280 & 2.10328 & 1.79100 & 0.70249 & 2.02496 & 1.51903\\
15 & 0.12 & 0.000000001 & 0.68697 & 2.06486 & 1.71316 & 0.70254 & 2.02456 & 1.51762\\
16 & 0.13 & 0.000369 & 0.73023 & 2.00133 & 1.51211 & 0.70256 & 2.02386 & 1.51484\\
17 & 0.14 & 0.001895 & 0.72879 & 2.00178 & 1.51648 & 0.70250 & 2.02328 & 1.51213\\
18 & 0.15 & 0.003578 & 0.72701 & 2.00266 & 1.52131 & 0.70237 & 2.02282 & 1.50948\\
19 & 0.16 & 0.005352 & 0.72500 & 2.00383 & 1.52644 & 0.70217 & 2.02248 & 1.50689\\
20 & 0.17 & 0.007194 & 0.72282 & 2.00523 & 1.53183 & 0.70190 & 2.02223 & 1.50436\\
21 & 0.18 & 0.009066 & 0.72053 & 2.00678 & 1.53736 & 0.70158 & 2.02207 & 1.50187\\
22 & 0.19 & 0.010971 & 0.71814 & 2.00848 & 1.54305 & 0.70121 & 2.02200 & 1.49942\\
23 & 0.2 & 0.012913 & 0.71564 & 2.01033 & 1.54893 & 0.70078 & 2.02202 & 1.49702\\
24 & 0.21 & 0.014888 & 0.71305 & 2.01232 & 1.55501 & 0.70031 & 2.02210 & 1.49465\\
25 & 0.22 & 0.016892 & 0.71036 & 2.01443 & 1.56128 & 0.69980 & 2.02226 & 1.49232\\
26 & 0.23 & 0.018922 & 0.70813 & 2.01585 & 1.56737 & 0.69924 & 2.02248 & 1.49003\\
27 & 0.24 & 0.020975 & 0.70478 & 2.01899 & 1.57435 & 0.69865 & 2.02277 & 1.48776\\
28 & 0.25 & 0.023049 & 0.70189 & 2.02143 & 1.58115 & 0.69802 & 2.02311 & 1.48552\\
29 & 0.26 & 0.025141 & 0.69895 & 2.02395 & 1.58812 & 0.69735 & 2.02351 & 1.48331\\
30 & 0.28 & 0.029374 & 0.69292 & 2.02924 & 1.60257 & 0.69593 & 2.02446 & 1.47896\\
31 & 0.294 & 0.03234 & 0.68866 & 2.03307 & 1.61293 & 0.69487 & 2.02524 & 1.47597\\
32 & 0.38 & 0.0418 & 0.67958 & 2.04170 & 1.63495 &  &  & \\
33 & 0.42 & 0.0462 & 0.67495 & 2.04648 & 1.64584 &  &  & \\
34 & 0.46 & 0.0506 & 0.67015 & 2.05163 & 1.65710 &  &  & \\
35 & 0.5 & 0.055 & 0.66521 & 2.05709 & 1.66874 &  &  & \\
36 & 0.55 & 0.0605 & 0.65889 & 2.06429 & 1.68381 &  &  & \\
37 & 0.6 & 0.066 & 0.65247 & 2.07181 & 1.69943 &  &  & \\
38 & 0.65 & 0.0715 & 0.64687 & 2.07793 & 1.71448 &  &  & \\
39 & 0.7 & 0.077 & 0.63944 & 2.08759 & 1.73232 &  &  & \\
40 & 0.8 & 0.088 & 0.62636 & 2.10398 & 1.76741 &  &  & \\
41 & 0.9 & 0.099 & 0.61342 & 2.12061 & 1.80468 &  &  & \\
42 & 1 & 0.11 & 0.60074 & 2.13707 & 1.84409 &  &  & \\
43 & 1.096 & 0.12056 & 0.54955 & 2.23879 & 1.94887 &  &  & \\
44 & 1.15 & 0.122951 & 0.54876 & 2.24776 & 1.94940 &  &  & \\
45 & 1.2 & 0.125193 & 0.54576 & 2.25694 & 1.95108 &  &  & \\
46 & 1.25 & 0.127445 & 0.54271 & 2.26630 & 1.95289 &  &  & \\
47 & 1.3 & 0.129705 & 0.53967 & 2.27569 & 1.95470 &  &  & \\
48 & 1.35 & 0.131974 & 0.53662 & 2.28518 & 1.95657 &  &  & \\
49 & 1.45 & 0.136539 & 0.53049 & 2.30449 & 1.96050 &  &  & \\
50 & 1.55 & 0.141137 & 0.52437 & 2.32407 & 1.96452 &  &  & \\
51 & 1.65 & 0.145767 & 0.51828 & 2.34390 & 1.96860 &  &  & \\
52 & 1.75 & 0.150428 & 0.51227 & 2.36381 & 1.97263 &  &  & \\
53 & 1.85 & 0.155118 & 0.50624 & 2.38425 & 1.97687 &  &  & \\
54 & 1.95 & 0.159835 & 0.50033 & 2.40465 & 1.98095 &  &  & \\
55 & 2.1 & 0.166961 & 0.49160 & 2.43562 & 1.98702 &  &  & \\
56 & 2.25 & 0.174146 & 0.48300 & 2.46707 & 1.99306 &  &  & \\
57 & 2.4 & 0.181377 & 0.47467 & 2.49858 & 1.99873 &  &  & \\
58 & 2.6 & 0.191098 & 0.46381 & 2.54127 & 2.00610 &  &  & \\
59 & 2.8 & 0.2 & 0.46267 & 2.55072 & 1.98922 &  &  & \\
60 & 3.5 & 0.25 & 0.36006 & 2.82496 & 2.19365 &  &  & \\
61 & 4.2 & 0.3 & 0.33242 & 2.75970 & 2.25011 &  &  & \\
62 & 5.6 & 0.4 & 0.26928 & 2.54721 & 2.35030 &  &  & \\
63 & 7 & 0.5 & 0.21553 & 2.60000 & 2.44548 &  &  & \\
64 & 8.4 & 0.6 & 0.16857 & 3.00000 & 2.54019 &  &  & \\
65 & 9.8 & 0.7 & 0.12692 & 3.00000 & 2.63950 &  &  & \\
66 & 11.2 & 0.8 & 0.08973 & 2.00000 & 2.75061 &  &  & \\
67 & 12.6 & 0.9 & 0.05663 & 2.00000 & 2.88706 &  &  & \\
68 & 14 & 1 & 0.02773 & 2.00000 & 3.00000 &  &  & \\
\bottomrule
\end{tabular}
\caption{Nodes of case ii in Proposition~\ref{prop:labeler-cert} (exact decimals; $p_{\mathrm{ii}}=68$, $\hat k_{\mathrm{ii}}=31$; wedge triples for $k\le\hat k_{\mathrm{ii}}$ only).}
\label{tab:labeler-ii}
\end{table}
\subsection{Proof of Theorem~\ref{thm:labeler}}

Assume the conditions above. For a copy $X$, the \emph{signs of $X$} are the signs on the board written by $X$ or by copies it started, directly or not, and $t(X)$ is the number of requests $X$ has answered. The answers of a copy depend only on the requests it answers, and requests answered by other copies can only erase its signs. For $X=\mathcal L(I,b)$ with $n\ge2$, a sign of $X$ is \emph{persistent} if it is a $+$ in $I_L$ or a $-$ in $I_R$. So $\sigma_F$ is the type persistent in $I_F$ and $\sigma_l$ the type persistent in $I_l$, and by (X) a request in one half erases, in the other half, every sign of the type persistent in the half of the request. Let $\bar A$ be the largest of $A,1/A,B,1/B$ over all nodes $A^0_{c,k},A^1_{c,k},B^0_{c,k},B^1_{c,k}$ of both cases. Linear interpolation and the blend with a weight $\theta\in[0,1]$ give values between the smallest and the largest node of the same kind over both triples, so by (N2) at every trigger $1/\bar A\le A\le\bar A$, $1/\bar A\le B\le\bar A$, $A\ge D$, $B>0$ and $(Z+3)/F\le\kappa<1$. Put $\gamma=\log_2\bar A$ and $C=2^\alpha F^{1+\gamma}/K_p$, and for $X=\mathcal L(I,b)$ on $n$ cells let $u_\sigma=Ce^{b\sigma}(n/2)^\alpha$, so that $Ce^{b\sigma}n^\alpha=2^\alpha u_\sigma$.

\begin{lemma}[bias drift]\label{lem:lab-drift}
If $X=\mathcal L(I,b)$ on $n$ cells has answered $t\ge1$ requests and has written a $\sigma$-sign, then $e^{b\sigma}\ge t^{-\gamma}n^{-\alpha}$.
\end{lemma}

\begin{proof}
A one-cell copy $Y$ with bias $b_Y$ wrote the sign, and $b_Y\sigma\ge0$. In the chain of copies $X=X_0,X_1,\dots,X_k=Y$, where $X_i$ started $X_{i+1}$, every step goes to a copy on a half, so $k=\log_2n$. A step to a phase-1 copy changes the bias by $0$ or $\pm\ln\mu$, and a step to a phase-2 copy by $\pm\ln A$ or $\pm\ln B$, at most $\ln\bar A$ in absolute value. If $X'$ is a phase-2 copy of an epoch of $X''$, then $X''$ answered at least $t_h$ requests of that epoch before phase~2, where $t_h\ge1$ because the trigger request falls in a half with a strictly smaller count, and $X'$ answers at most $L\le\max\{1,\kappa t_h\}\le t_h$ requests, as $\kappa<1$; so $t(X'')\ge t_h+t(X')\ge2t(X')$ at all times. A phase-1 copy answers at most as many requests as its parent. Take the counts when $Y$ wrote the sign. Every copy of the chain answered that request, so if $k_2$ steps of the chain go to phase-2 copies, then $1\le t(Y)\le2^{-k_2}t(X)\le2^{-k_2}t$ and $k_2\le\log_2t$. The other steps, at most $\log_2n$ of them, change the bias by at most $\ln\mu\le\alpha\ln2$ each, by (N1). Hence $b\sigma\ge b_Y\sigma-\alpha\ln n-\gamma\ln t\ge-\alpha\ln n-\gamma\ln t$.
\end{proof}

\begin{lemma}[short executions]\label{lem:lab-short}
If $X=\mathcal L(I,b)$ on $n$ cells has answered $t\le F$ requests, it holds at most $Ce^{b\sigma}n^\alpha t^\beta$ signs $\sigma$, and at most $u_\sigma K_pt^\beta$ if $n\ge2$.
\end{lemma}

\begin{proof}
If $X$ holds no $\sigma$-sign there is nothing to prove. Otherwise $t\ge1$, and it holds at most $t$ of them, one per request. For $n\ge2$, Lemma~\ref{lem:lab-drift} gives $u_\sigma K_pt^\beta\ge Ct^{-\gamma}n^{-\alpha}(n/2)^\alpha K_pt^\beta=F^{1+\gamma}t^{\beta-\gamma}\ge t$, because $t^{1+\gamma-\beta}\le F^{1+\gamma}$ for $1\le t\le F$; the first bound follows since $Ce^{b\sigma}n^\alpha t^\beta=2^\alpha u_\sigma t^\beta$ and $K_p<1\le2^\alpha$. For $n=1$, $X$ holds at most one sign, its type has $b\sigma\ge0$, and $Ce^{b\sigma}t^\beta\ge C\ge1$.
\end{proof}

\begin{lemma}[first visits]\label{lem:lab-first}
Consider an epoch of $X=\mathcal L(I,b)$ with $n\ge2$, and call the signs of $X$ written before the epoch \emph{old}. After the first request of the epoch, every old sign of type $\sigma_F$ on the board is persistent. Once both halves have received a request of the epoch, every old sign on the board is persistent.
\end{lemma}

\begin{proof}
By (X), the first request of the epoch, in $I_F$, erases every sign of type $\sigma_F$ in $I_S$, and a request in $I_S$ erases every sign of type $-\sigma_F$ in $I_F$. Old signs are not written again.
\end{proof}

\begin{lemma}[phase-1 states]\label{lem:lab-states}
Consider an epoch of a copy on $n\ge2$ cells. A state is \emph{tied} if $t_F=t_S$ and \emph{untied} otherwise; in an untied state the \emph{current case} is i if $t_F>t_S$ and ii if $t_F<t_S$, $I_h$ is the half with the larger count and $I_l$ the other.
\begin{itemize}
\item[(a)] After each request that a phase-1 copy answers: if the state is untied with current case $c$, then $r<\bar R_c(z)$; if it is tied, then $z>Z$.
\item[(b)] After a light step that leaves an untied state with current case $c$, $r<r^*_c(z)$. Hence, if the state after a request that a phase-1 copy answers is untied with current case $c$ and $r\ge r^*_c(z)$, that request was a heavy step in $I_h$.
\item[(c)] At a trigger with case $c$ and trigger state $(z,r)$, the state is untied with current case $c$, the trigger request is in $I_l$, $z\le Z$, and $r^*_c(z)-1/t_h\le r<\bar R_c(z)$.
\item[(d)] If the trigger state has $r>r^*_c(z)$, then $z<\hat z_c$, $r<\hat\rho_cz$, $0<\theta<1$ (so the minimum in the definition of $\theta$ never acts), $r=r^*_c(z)+\theta(\hat\rho_cz-r^*_c(z))$, and the last request that the copy answered before the trigger request was a heavy step in $I_h$.
\end{itemize}
\end{lemma}

\begin{proof}
For (a) and the first sentence of (b) we induct over the requests of phase~1 that a phase-1 copy answers; for a step from a state with heavier count $t_h$ let $\lambda=t_h/(t_h+1)$. The first request of the epoch is a heavy step, after which $t_F=1$, $t_S=0$, the current case is i and $r=0<r^*_{\mathrm i}(z)\le\bar R_{\mathrm i}(z)$; here $r^*_{\mathrm i}(z)>0$ by (P$'$) for $z\le Z$, and $r^*_{\mathrm i}(z)=z/Z>0$ for $z>Z$. A heavy step from an untied state with current case $c$ and $r<\bar R_c(z)$ goes to a half whose count is at least the other's, so it is in $I_h$; $t_h$ grows by one and $\tau$, $t_l$ do not change, so the new state $(\lambda z,\lambda r)$ is untied with the same current case and $\lambda r<\bar R_c(\lambda z)$ by (P). A light step from an untied state with current case $c$ is in $I_l$, which is $I_S$ in case i and $I_F$ in case ii, so it is tested with the curve of $c$; it did not fire, so $(t_l+1)/t_h<r^*_c(z)$, and $\tau$, $t_h$ do not change since $t_l+1\le t_h$. If $t_l+1<t_h$, the new state $(z,(t_l+1)/t_h)$ is untied with the same current case and has $r<r^*_c(z)\le\bar R_c(z)$; if $t_l+1=t_h$, it is tied with $1=r<r^*_c(z)$, so $z>Z$, because $r^*_c\le1$ on $[0,Z]$ by (P$'$). From a tied state, where $z>Z$ by induction, no half has a strictly smaller count, so the request is a heavy step; the new state $(\lambda z,\lambda)$ is untied, with current case i if the step is in $I_F$ and ii if it is in $I_S$, and $\bar R_c(\lambda z)\ge\lambda z/Z>\lambda$ by (P$'$). For the second sentence of (b): the request was not a light step, so it was a heavy step, in a half whose count was at least the other's; afterwards that half has the strictly larger count, so it is $I_h$.

(c) The trigger request goes to a half with a strictly smaller count, so the state is untied and the request is in $I_l$, and, as for a light step, the case of the test is the current case. The trigger request is not the first of the epoch, so the trigger state is the state after a request that a phase-1 copy answered, and (a) gives $r<\bar R_c(z)$. The test gives $r+1/t_h\ge r^*_c(z)$, and the trigger fires only with $z\le Z$.

(d) From $r^*_c(z)<r<\bar R_c(z)$ and the definition of $\bar R_c$, $z\le\hat z_c$ and $r<\hat\rho_cz$; at $z=\hat z_c$, $\hat\rho_cz=r_{c,\hat k_c}=r^*_c(z)$, so $z<\hat z_c$. The quotient $(r-r^*_c(z))/(\hat\rho_cz-r^*_c(z))$ lies strictly between $0$ and $1$, so it is $\theta$. The last statement is (b) for the last request that the copy answered before the trigger request.
\end{proof}

\begin{lemma}[late phase-2 requests]\label{lem:lab-late}
Let $X$ be a copy on $n\ge2$ cells whose request number $t>F$ belongs to phase~2 of an epoch, and let $c$, $(z,r)$, $t_h$, $\theta$ and $(\kappa,A,B)$ be those of the trigger of that epoch. Then (a) $\kappa t_h\ge1$, so $L=\floor{\kappa t_h}$ and $\kappa t_h-1<L\le\kappa t_h<t_h$; (b) $1/t_h<\eta$; (c) if $r\le r^*_c(z)$, then $\theta=0$ and $(z,r)$ lies in the domain of (S0), with the triple of (S0); if $r>r^*_c(z)$, then $(z,\theta)$ lies in the domain of (S1), with the $r$ and the triple of (S1).
\end{lemma}

\begin{proof}
By Lemma~\ref{lem:lab-states}(c), $z\le Z$ and $t_l\le t_h-1$, so $\tau=zt_h\le Zt_h$ and, as phase~2 has at most $L$ requests, $t\le\tau+t_h+t_l+L\le(Z+2)t_h-1+L$. (a) If $\kappa t_h<1$, then $L=1$ and $t\le(Z+2)t_h$, so $t_h>F/(Z+2)$ and $\kappa t_h>\kappa F/(Z+2)\ge(Z+3)/(Z+2)>1$, because $\kappa\ge(Z+3)/F$; a contradiction. So $L=\floor{\kappa t_h}\le\kappa t_h<t_h$, as $\kappa<1$. (b) By (a), $t<(Z+3)t_h$, so $1/t_h<(Z+3)/t<(Z+3)/F<\eta$. (c) If $r\le r^*_c(z)$, then $\theta=0$ by definition and the triple is the curve triple at $z$; Lemma~\ref{lem:lab-states}(c) and (b) give $r\ge r^*_c(z)-1/t_h>r^*_c(z)-\eta$, and $r\ge0$, $0\le z\le Z$. If $r>r^*_c(z)$, Lemma~\ref{lem:lab-states}(d) gives $z<\hat z_c$, $\hat\rho_cz>r^*_c(z)$, $0<\theta<1$ and $r=r^*_c(z)+\theta(\hat\rho_cz-r^*_c(z))$, and the triple is the blend with weight $\theta$.
\end{proof}

\begin{lemma}[main claim]\label{lem:lab-main}
Every copy $X=\mathcal L(I,b)$ on $n=2^k$ cells holds at most $Ce^{b\sigma}n^\alpha t(X)^\beta$ signs $\sigma$, for $\sigma=\pm1$, at all times.
\end{lemma}

\begin{proof}
Between two requests answered by $X$ its signs can only be erased, so it suffices to prove the bound right after each request answered by $X$, with the erasures done. We induct on $k$. For $n=1$ the cell holds at most one sign, of a type with $b\sigma\ge0$, and $Ce^{b\sigma}t^\beta\ge C\ge1$. Let $n\ge2$ and assume the claim for $n/2$ cells. If $t=t(X)\le F$, use Lemma~\ref{lem:lab-short}. Let $t>F$; request number $t$ belongs to an epoch $\mathcal E(I,b,\tau)$ with $\tau<t$. Write $u$ for $u_\sigma$ of the sign type being counted. It suffices to show that $X$ holds at most $uDt^\beta$ signs $\sigma$, since $uDt^\beta\le2^\alpha ut^\beta=Ce^{b\sigma}n^\alpha t^\beta$ by (N1).

\emph{The copies that $X$ starts} work on halves of $I$, so by the claim for $n/2$, at all times the phase-1 copy on $I_F$ holds at most $u\mu^{\sigma\sigma_F}t_F^\beta$ signs $\sigma$, the phase-1 copy on $I_S$ at most $ut_S^\beta$, and the phase-2 copies on $I_h$ and $I_l$, after $s_h$ and $s_l$ requests, at most $uA^{\sigma\sigma_l}s_h^\beta$ and $uB^{\sigma\sigma_l}s_l^\beta$; a copy that has not started holds none.

\emph{The pattern.} In an untied state of phase~1 with current case $c$, or at the trigger state of a trigger with case $c$, let $\sigma_h=-\sigma_l$ be the type persistent in $I_h$. With the pattern of case $c$, the phase-1 copy on $I_h$ holds at most $u\,c_Ht_h^\beta$ signs $\sigma_h$ and $u\,c_{Hd}t_h^\beta$ signs $\sigma_l$, and the phase-1 copy on $I_l$ at most $u\,c_Lt_l^\beta$ signs $\sigma_h$ and $u\,c_{Li}t_l^\beta$ signs $\sigma_l$: in case i, $I_h=I_F$ and $\sigma_h=\sigma_F$, and the factors are $\mu,1/\mu$ on $I_h$ and $1,1$ on $I_l$; in case ii, $I_l=I_F$ and $\sigma_l=\sigma_F$, and they are $1,1$ on $I_h$ and $1/\mu,\mu$ on $I_l$. At a trigger, $I_l$ is the half of the trigger request by Lemma~\ref{lem:lab-states}(c), so $\sigma_l$ is that of phase~2.

\emph{Epoch-start invariant.} At the start of every epoch of $X$ with parameter $\tau$, $X$ holds at most $u_\sigma K_p\tau^\beta$ persistent signs $\sigma$ and at most $u_\sigma K_t\tau^\beta$ signs $\sigma$, for each $\sigma$. This holds for the first epoch, where $\tau=0$; for a later epoch with $\tau\le F$ by Lemma~\ref{lem:lab-short} and $K_p<K_t$; and for a later epoch with $\tau>F$ by the end-of-epoch computation below for the previous epoch, which uses the invariant for that epoch, the claim for $n/2$, Lemmas~\ref{lem:lab-first}--\ref{lem:lab-late} and the conditions, but not the bound $uDt^\beta$ for $X$. Since no copy starts a copy on its own interval, no induction on $t$ is needed.

In the epoch of request $t$, call the signs of $X$ written before the epoch \emph{old}; by the invariant at most $uK_p\tau^\beta$ of them of type $\sigma$ are persistent, and at most $uK_t\tau^\beta$ are of type $\sigma$.
\begin{enumerate}
\item \emph{Phase 1, only $I_F$ visited.} Then $t_F=t-\tau\ge1$, $t_S=0$, and by Lemma~\ref{lem:lab-first} every old sign of type $\sigma_F$ on the board is persistent. So $X$ holds at most $u(K_p\tau^\beta+\mu t_F^\beta)\le uH(K_p,\mu)t^\beta\le uDt^\beta$ signs $\sigma_F$ and at most $u(K_t\tau^\beta+\mu^{-1}t_F^\beta)\le uH(K_t,1/\mu)t^\beta\le uDt^\beta$ signs $-\sigma_F$, by (H) and (C1).
\item \emph{Phase 1, a phase-1 copy answers request $t$, both halves visited.} By Lemma~\ref{lem:lab-first} every old sign on the board is persistent, so there are at most $uK_p\tau^\beta$ of each type, and $t=\tau+t_h+t_l=t_h(z+1+r)$. If the state is tied, then $z>Z$ by Lemma~\ref{lem:lab-states}(a), $r=1$ and $t_F=t_S=t_h$, and $X$ holds at most $u(K_p\tau^\beta+\mu t_h^\beta+t_h^\beta)=uf_{\mathrm i}(z,1)t^\beta$ signs $\sigma_F$ and at most $u(K_p\tau^\beta+\mu^{-1}t_h^\beta+t_h^\beta)=ug_{\mathrm i}(z,1)t^\beta$ signs $-\sigma_F$, both at most $uDt^\beta$ by (C2t). If it is untied with current case $c$, the pattern gives at most $uf_c(z,r)t^\beta$ signs $\sigma_h$ and $ug_c(z,r)t^\beta$ signs $\sigma_l$. For $z>Z$, (C2t) bounds both by $uDt^\beta$. For $z\le Z$, Lemma~\ref{lem:lab-states}(a) gives $r<\bar R_c(z)$, and $r\le1$, so $g_c(z,r)\le D$ by (C2g); if $r\le r^*_c(z)$, then $f_c(z,r)\le D$ by (C2f). If $r>r^*_c(z)$, request $t$ was a heavy step in $I_h$ by Lemma~\ref{lem:lab-states}(b), and by (X) it erased every sign $\sigma_h$ in $I_l$; the signs $\sigma_h$ left are old persistent ones or signs of the phase-1 copy on $I_h$, at most
\begin{align*}
u(K_p\tau^\beta+c_Ht_h^\beta)&=ut_h^\beta(K_pz^\beta+c_H)\le ut_h^\beta f_c(z,r^*_c(z))(z+1+r^*_c(z))^\beta\\
&\le uDt_h^\beta(z+1+r)^\beta=uDt^\beta,
\end{align*}
by (C2f) at $(z,r^*_c(z))$ and $r^*_c(z)<r$.
\item \emph{Phase 2.} Let $c$, $(z,r)$, $t_h$, $t_l$, $\theta$ and $(\kappa,A,B)$ be those of the trigger, let $s_h$ and $s_l$ be the numbers of requests that the phase-2 copies on $I_h$ and $I_l$ have answered after request $t$, and let $s=(s_h+s_l)/t_h$. The trigger request is in $I_l$, so $s_l\ge1$, and $t=t_h(V+s)$ with $V=z+1+r$; by Lemma~\ref{lem:lab-late}(a), $0<s\le\kappa$. After the trigger request both halves have received requests of the epoch (if $t_l=0$, then $I_h=I_F$ and $I_l=I_S$), so every old sign on the board is persistent by Lemma~\ref{lem:lab-first}; the phase-1 copies answer no request in phase~2.

\emph{Signs $\sigma_h$.} There are at most $uK_p\tau^\beta$ old ones, $u\,c_Ht_h^\beta$ of the phase-1 copy on $I_h$, $uA^{-1}s_h^\beta$ and $uB^{-1}s_l^\beta$ of the phase-2 copies, as $\sigma_h\sigma_l=-1$, and, if $r\le r^*_c(z)$, $u\,c_Lt_l^\beta$ of the phase-1 copy on $I_l$. If $r>r^*_c(z)$ that copy holds none: by Lemma~\ref{lem:lab-states}(d) the last request before the trigger request was a heavy step in $I_h$, which by (X) erased every sign $\sigma_h$ in $I_l$, and the phase-1 copy on $I_l$ answered no request after it. With $\tilde f=f_c(z,r)$ if $r\le r^*_c(z)$ and $\tilde f=(K_pz^\beta+c_H)/V^\beta$ otherwise, the count is at most
\[
ut_h^\beta\Bigl[\tilde fV^\beta+\frac1A\Bigl(\frac{s_h}{t_h}\Bigr)^\beta+\frac1B\Bigl(\frac{s_l}{t_h}\Bigr)^\beta\Bigr]\le ut_h^\beta\bigl(\tilde f^q+A^{-q}+B^{-q}\bigr)^{1/q}(V+s)^\beta\le uDt^\beta,
\]
by (H) with three terms and by (d) of (S0) or (d$'$) of (S1), which apply by Lemma~\ref{lem:lab-late}(c).

\emph{Signs $\sigma_l$.} The trigger request, in $I_l$, erased by (X) every sign $\sigma_l$ in $I_h$, old ones and those of the phase-1 copy on $I_h$. The old signs $\sigma_l$ left lie in $I_l$ and are persistent, at most $uK_p\tau^\beta$ of them; the phase-1 copy on $I_l$ holds at most $u\,c_{Li}t_l^\beta$, and the phase-2 copies at most $uAs_h^\beta$ and $uBs_l^\beta$. By (H) the count is at most $ut_h^\beta[K_pz^\beta+c_{Li}r^\beta+H(A,B)s^\beta]$. Let $\psi(x)=D(V+x)^\beta-H(A,B)x^\beta$ for $x\ge0$. For $x>0$, $\psi'(x)=\beta[D(V+x)^{\beta-1}-H(A,B)x^{\beta-1}]<0$, since $(V+x)^{\beta-1}<x^{\beta-1}$ and $D\le A\le H(A,B)$; so $\psi(s)\ge\psi(\kappa)$. By (b2) of (S0) or (S1) and $(1-1/F)K_t<D$,
\[
K_pz^\beta+c_{Li}r^\beta\le(1-1/F)K_tW^\beta-H(A,B)\kappa^\beta\le D(V+\kappa)^\beta-H(A,B)\kappa^\beta=\psi(\kappa)\le\psi(s),
\]
so the count is at most $uDt_h^\beta(V+s)^\beta=uDt^\beta$.
\end{enumerate}

\emph{End of an epoch.} Suppose the epoch ends and the next epoch has parameter $\tau'>F$. Then $\tau'=\tau+t_h+t_l+L$, and request number $\tau'$, the last of the epoch, belongs to phase~2, so Lemma~\ref{lem:lab-late} applies with $t=\tau'$; by its part (a), $t_hW-1<\tau'\le t_hW$ with $W=z+1+r+\kappa$. So $t_hW>F$ and $\tau'^\beta\ge(t_hW)^\beta(1-1/(t_hW))^\beta\ge(t_hW)^\beta(1-1/(t_hW))\ge(1-1/F)(t_hW)^\beta$. At the end $s_h+s_l=L\le\kappa t_h$ and $s_l\ge1$; below, (a), (b), (b2), (c1) and (c2) are those of (S0) or (S1), which apply by Lemma~\ref{lem:lab-late}(c). \emph{Persistent signs $\sigma_h$} lie in $I_h$: at most $uK_p\tau^\beta$ old ones, $u\,c_Ht_h^\beta$ of the phase-1 copy and $uA^{-1}(\kappa t_h)^\beta$ of the phase-2 copy on $I_h$, in total at most $ut_h^\beta(1-1/F)K_pW^\beta\le uK_p\tau'^\beta$ by (a). \emph{Persistent signs $\sigma_l$} lie in $I_l$: at most $uK_p\tau^\beta+u\,c_{Li}t_l^\beta+uB(\kappa t_h)^\beta\le uK_p\tau'^\beta$ by (b). \emph{All signs $\sigma_l$}: by the count of item~3 with $s=L/t_h\le\kappa$, at most $ut_h^\beta[K_pz^\beta+c_{Li}r^\beta+H(A,B)\kappa^\beta]\le uK_t\tau'^\beta$ by (b2). \emph{All signs $\sigma_h$}: at most $uK_p\tau^\beta$ old ones, $u\,c_Ht_h^\beta$ of the phase-1 copy on $I_h$, and $u(A^{-1}s_h^\beta+B^{-1}s_l^\beta)\le uH(1/A,1/B)(\kappa t_h)^\beta$ of the phase-2 copies, by (H). If a request of phase~2 was in $I_h$, it erased by (X) every sign $\sigma_h$ of the phase-1 copy on $I_l$, which answered no request in phase~2, and (c2) bounds the total by $uK_t\tau'^\beta$. Otherwise $s_h=0$, the phase-2 copy on $I_l$ holds at most $uB^{-1}(\kappa t_h)^\beta$ signs $\sigma_h$, and the phase-1 copy on $I_l$ holds at most $u\,c_Lt_l^\beta$ of them if $r\le r^*_c(z)$, when (c1) bounds the total by $uK_t\tau'^\beta$, and none if $r>r^*_c(z)$, as in item~3, when (c2) does, because $1/B\le H(1/A,1/B)$. This proves the invariant, and with it the claim.
\end{proof}

\begin{proof}\textbf{of Theorem~\ref{thm:labeler}}
By Proposition~\ref{prop:labeler-cert} the conditions hold. For $n=2^k$, the copy $\mathcal L([n],0)$ holds at most $Cn^\alpha t^\beta$ signs of each type after $t\le m$ requests (Lemma~\ref{lem:lab-main}), so $S(n,m)\le2Cn^\alpha m^\beta$. For other $n$, the labeler plays on $N=2^{\ceil{\log_2n}}<2n$ cells and the pointer uses only the first $n$; the erasure rule restricted to these cells is that of the game on $n$ cells, so $S(n,m)\le2^{1+\alpha}Cn^\alpha m^\beta$. For $m=0$ both sides are $0$. With the nodes of Tables~\ref{tab:labeler} and~\ref{tab:labeler-ii}, $\bar A=3$, attained at the last node $B^0_{c,p_c}$ of each case, so $\gamma=\log_23=1.58496\ldots$, $C=2^{0.015}\cdot10^{10(1+\gamma)}/0.8434=8.474\ldots\cdot10^{25}$ and $2^{1+\alpha}C=1.712\ldots\cdot10^{26}$.
\end{proof}

\end{document}